\documentclass[letterpaper]{article} 
\PassOptionsToPackage{dvipsnames}{xcolor}
\usepackage{aaai2027}
\nocopyright
\usepackage[hyphens]{url}  
\usepackage{graphicx} 
\usepackage{natbib}  
\usepackage{caption} 
\usepackage{amsmath}
\usepackage{amssymb}
\usepackage{amsthm}
\usepackage{algorithm}
\usepackage{algorithmic}

\usepackage{newfloat}
\usepackage{listings}
\DeclareCaptionStyle{ruled}{labelfont=normalfont,labelsep=colon,strut=off} 
\floatstyle{ruled}
\newfloat{listing}{tb}{lst}{}
\floatname{listing}{Listing}

\usepackage{booktabs}
\theoremstyle{plain}
\newtheorem{theorem}{Theorem}
\newtheorem{lemma}[theorem]{Lemma}
\newtheorem{corollary}[theorem]{Corollary}
\newtheorem{proposition}[theorem]{Proposition}
\theoremstyle{definition}
\newtheorem{assumption}[theorem]{Assumption}

\theoremstyle{remark}

\DeclareMathOperator*{\E}{\mathbb E}
\newcommand{\Prob}{\mathbb P}

\title{High-Probability Global Convergence of Stochastic PPO-Clip \\ with Regularized Policy Objectives}
\author{
    Qiming Dai\textsuperscript{\rm 1},
    Yin Liu\textsuperscript{\rm 2}\corresponding,
    Zaiwen Wen\textsuperscript{\rm 2}
}
\affiliations{
    \textsuperscript{\rm 1}School of Mathematical Sciences, Peking University, Beijing 100871, China \\
    \textsuperscript{\rm 2}Beijing International Center for Mathematical Research, 
    Peking University, Beijing 100871, China\\
    qmdai25@stu.pku.edu.cn, yinliu@pku.edu.cn, wenzw@pku.edu.cn
}

\begin{document}
\maketitle

\begin{abstract}
    PPO-Clip is one of the most widely used policy optimization algorithms in reinforcement learning.
    However, its theoretical behavior remains insufficiently understood in stochastic settings.
    To address this gap, we study stochastic PPO-Clip in discounted finite MDPs with tabular softmax policies and regularized policy objectives.
    Although simplified, this setting preserves the main analytical difficulties of PPO-Clip and permits a precise characterization of its optimization geometry.
    In particular, within a suitable interior region, the forward KL regularized objective is locally smooth and satisfies a Polyak-\L{}ojasiewicz (PL) inequality.
    In the deterministic setting, these properties can be exploited because the iterates can be shown to remain in such a region.
    Establishing the same pathwise containment in the stochastic setting is substantially more delicate and requires careful treatment of sampling errors and data reuse.
    We combine this local geometry with a pathwise ascent analysis to prove high-probability last-iterate bounds for stochastic PPO-Clip, with an explicit error neighborhood determined by bias and accumulated stochastic errors.
    The analysis further extends to a class of coercive \(f\)-divergences satisfying suitable regularity and curvature conditions.
    Numerical experiments are also conducted to support the theoretical findings.

\end{abstract}

\section{Introduction}

Proximal Policy Optimization with likelihood-ratio clipping (PPO-Clip) \citep{schulman2017ppo} is one of the most widely used policy optimization algorithms in reinforcement learning (RL) and plays a central role in large-scale alignment tasks \citep{ziegler2019fine,ouyang2022training,shao2024deepseekmath,yu2025dapo}.
At each outer iteration, the algorithm fixes a behavior policy and performs multiple inner updates using data-dependent gradient estimates of a clipped surrogate objective.
Despite its empirical success, the theoretical understanding of stochastic PPO-Clip remains incomplete due to three coupled difficulties.
First, for the forward KL regularization studied here, the available smoothness and PL properties are only local. As the policy approaches the simplex boundary, some action probabilities can vanish and the geometric constants may deteriorate \citep{agarwal2021theory,Zhang2019GlobalCO,liu2025non}.
Second, when trajectory samples are reused across multiple inner updates, the iterates become statistically dependent on the fixed data used to construct the update directions.
Third, an estimated advantage determines both the update magnitude and the clipping-branch selection through its sign.
The resulting update directions generally violate the standard conditionally unbiased stochastic gradient model.

Existing convergence analyses of PPO-Clip have considered several update models and policy parameterizations.
\citet{huang2024ppoclip} established global convergence for a PPO-Clip variant under direct tabular and neural parameterizations via a hinge-loss interpretation.
\citet{jin2024stationary} studied a two-scale PPO-Clip process with periodic old-policy updates under Markovian sampling and advantage-estimation bias, proving convergence to stationary points up to bias-dependent residuals.
Through alternative geometric formulations, \citet{lascu2025ppo} proposed Fisher-Rao PPO and established monotonic policy improvement with sublinear convergence in the tabular setting.
Regularization relative to a fixed reference policy provides another approach to stabilizing policy updates, with general \(f\)-divergences offering flexible regularization geometries \citep{go2023aligning,wang2024beyond}.
Under this general regularization framework, \citet{liu2025non} established global convergence for deterministic updates. Separately, \citet{doering2026approximate} studied unregularized stochastic PPO with random reshuffling through approximate ascent arguments, obtaining expected stationarity bounds.
In the stochastic setting, \citet{ding2025twophase} proved global convergence under unbiased gradient estimates for stochastic softmax policy gradient with entropy regularization, which is equivalent to reverse KL toward a uniform reference policy.
Taken together, none of these establish convergence results for stochastic algorithms that jointly handle clipped updates, repeated sample reuse, advantage-estimation errors, and the local geometry induced by the regularization.
To address this gap, we study stochastic PPO-Clip in discounted finite Markov decision processes (MDPs) with tabular softmax policies and forward KL regularization relative to a full-support reference policy.
The deterministic analysis of \citet{liu2025non} relies on monotonic ascent to keep the iterates inside the local PL region.
Such monotonicity is generally unavailable in stochastic settings, and our analysis establishes pathwise containment by explicitly controlling the accumulated stochastic errors.
The main contributions are summarized as follows.
\begin{itemize}
	\item We develop a unified convergence framework for stochastic PPO-Clip under the localized forward KL geometry, establishing finite-horizon high-probability last-iterate bounds to an optimality neighborhood determined by bias and accumulated stochastic errors.     
	\item For repeated data reuse, we verify this unified framework under complete random-reshuffling passes and derive convergence bounds that explicitly handle the dependence induced by sample reuse.   
	\item For fresh sampling, we establish convergence guarantees for both independent and shared advantage estimates.
	Using bounded unbiased geometric-horizon (GH) estimates, we further derive sample complexity bounds and high-probability convergence to global optimality under increasing sample sizes.
	\item We extend the analysis to a class of coercive \(f\)-divergence regularizers and present numerical experiments validating the stochastic error mechanisms in our theory.
\end{itemize}

\section{Problem Formulation and Properties}
\label{sec:problem-geometry}
Consider a finite discounted MDP \((\mathcal S,\mathcal A,P,r,\gamma,u)\), where \(P\) is the transition kernel, \(u\) is the initial state distribution, and \(\gamma\in(0,1)\).
Let \(d:=|\mathcal S||\mathcal A|\) denote the dimension of the tabular logit vector.
The following assumptions are standard in analyses of tabular softmax policy gradients \citep{mei2020global,agarwal2021theory,ding2025twophase}.

\begin{assumption}
	\label{as:basic-mdp}
	There exist constants \(\bar r,c_u,c_{\rm ref}>0\) such that, for every \((s,a)\in\mathcal S\times\mathcal A\), \(|r(s,a)|\le\bar r\), \(u(s)\ge c_u\), and \(\pi_{\rm ref}(a |  s)\ge c_{\rm ref}\).
\end{assumption}

We parameterize policies by the tabular softmax model \(\pi_\theta(a\mid s) := \exp(\theta_{s,a})/\sum_{a'\in\mathcal A}\exp(\theta_{s,a'})\) for \(\theta\in\mathbb R^d\).
For an initial state distribution \(\rho\), let \(\E_{\rho,\pi}\) denote expectation over trajectories generated from \(s_0\sim\rho\) under policy \(\pi\).  Define the normalized discounted state occupancy and the corresponding occupancy operator by
\begin{align*}
	d_\rho^\pi(s)        & := (1-\gamma)\sum_{t\ge0}\gamma^t \Prob_\pi(s_t=s\mid s_0\sim\rho), \\
	\E_{\rho,\pi}^{\gamma}[f] & := \frac{1}{1-\gamma}\E_{s\sim d_\rho^\pi,\, a\sim\pi(\cdot\mid s)}[f(s,a)].
\end{align*}
Given a regularization weight \(\lambda>0\) and a fixed full support reference policy \(\pi_{\rm ref}\), write \(q_s:=\pi_{\rm ref}(\cdot |  s)\) and define the statewise forward KL divergence by \(D_F^\pi(s) := D_{\rm KL}(q_s\,\|\,\pi(\cdot | s))\).
The regularized objective function studied in this paper is
\begin{align*}
	\widetilde V_\lambda^{\pi_\theta}(u) := \E_{u,\pi_\theta} \Big[ \sum_{t\ge0}\gamma^t \left( r(s_t,a_t)-\lambda D_F^{\pi_\theta}(s_t) \right) \Big].
\end{align*}

\subsection{Stochastic PPO-Clip algorithm}
\label{subsec:ppo-clip-structure}

Algorithm~\ref{alg:stochastic-ppo-clip} presents the stochastic PPO-Clip framework.
The method has an outer loop and an inner loop.
\begin{algorithm}[hbt]
	\caption{Stochastic PPO-Clip}
	\label{alg:stochastic-ppo-clip}
	\begin{algorithmic}[1]
		\REQUIRE Initial parameter \(\theta_{1,0}\), outer horizon \(T\), inner lengths \(\{K_n\}\), step sizes \(\{\eta_{n,k}\}\), and clipping parameters \((\varepsilon_\ell,\varepsilon_h)\)
		\FOR{\(n=1,\ldots,T\)}
		\STATE Set \(\bar\theta_n\gets\theta_{n,0}\)
		\FOR{\(k=0,\ldots,K_n-1\)}
		\STATE Construct the generalized gradient estimate \(\widehat g_{n,k}\) of \(\mathcal L_n\) according to the sampling scheme
		\STATE Update \(\theta_{n,k+1} \gets \theta_{n,k}+\eta_{n,k}\widehat g_{n,k}\)
		\ENDFOR
		\STATE Set \(\theta_{n+1,0}\gets\theta_{n,K_n}\)
		\ENDFOR
	\end{algorithmic}
\end{algorithm}
At outer iteration \(n\), let \(\bar\theta_n:=\theta_{n,0}\).
Define \(\pi_n:=\pi_{\bar\theta_n}\).
The population frozen surrogate is defined by
\begin{equation}
	\mathcal L_n(\theta):=\E_{u,\pi_n}^{\gamma} \left[\ell_\varepsilon \left(R_n(\theta;s,a),A_n(s,a)\right)-\lambda D_F^{\pi_\theta}(s)\right].
	\label{eq:population-frozen-surrogate}
\end{equation}
Here \(R_n(\theta;s,a):=\pi_\theta(a | s)/\pi_n(a | s)\) is the likelihood ratio and \(A_n(s,a):=\widetilde Q_\lambda^{\pi_n}(s,a)-\widetilde V_\lambda^{\pi_n}(s)\) is the regularized advantage induced by the stage reward \(r(s,a)-\lambda D_F^{\pi_n}(s)\).
For clipping parameters \(0<\varepsilon_\ell<1\) and \(\varepsilon_h>0\), define
\begin{align*}
	& \operatorname{clip}(R;1-\varepsilon_\ell,1+\varepsilon_h)  :=\min\{1+\varepsilon_h,\max\{1-\varepsilon_\ell,R\}\}, \\
	& \ell_\varepsilon(R,A)                                      :=\min\{RA,\operatorname{clip}(R;1-\varepsilon_\ell,1+\varepsilon_h)A\}.
\end{align*}
The clipping operator limits large likelihood-ratio changes without an explicit trust-region constraint, while the forward KL term regularizes the policy toward \(\pi_{\rm ref}\).
Both \(\pi_n\) and \(A_n\) remain fixed throughout the inner iterations.
At inner iteration \(k\), \(\widehat g_{n,k}\) is a data-dependent generalized gradient estimate of \(\mathcal L_n\).
Its construction is specified separately for each sampling scheme.

Section~\ref{sec:unified-framework} provides a unified convergence framework for sampling schemes whose estimation errors satisfy the stated conditions.
Section~\ref{sec:sampling-instances} then applies this framework to two examples, random reshuffling and fresh sampling.
The former reuses fixed samples across complete passes, while the latter draws new samples at each inner step.

\subsection{Geometric properties of the regularized objective}
\label{subsec:deterministic-geometry}

The forward KL regularized objective is a special case of the \(f\)-divergence formulation in \citep{liu2025non}, and the following results summarize its geometric properties. 
Define \(\widetilde V(\theta):=\widetilde V_\lambda^{\pi_\theta}(u)\), \(\widetilde V^\star := \sup_{\theta\in\mathbb R^d}\widetilde V(\theta)\) and \(\Delta(\theta) := \widetilde V^\star-\widetilde V(\theta)\). The proposition below ensures \(\widetilde V^\star\) is attained by an interior policy.

\begin{proposition}	\label{prop:fkl-optimum-exists}
	Under Assumption~\ref{as:basic-mdp}, the forward KL regularized problem admits a globally optimal policy \(\pi^\star\) with \(\min_{s,a}\pi^\star(a |  s)>0\).
\end{proposition}

Let \(\psi_\theta(s,a):=\nabla_\theta\log\pi_\theta(a |  s)\) denote the score function.
For \(c>0\), define the corresponding interior region by
\(
	\mathcal X(c) := \big\{ \theta \, | \, \min_{s,a}\pi_\theta(a |  s)\ge c \big\}.
\)
The following theorem establishes a local PL inequality on this uniformly interior policy region.

\begin{theorem}
	\label{thm:fkl-policy-gradient-geometry}
	Under Assumption~\ref{as:basic-mdp}, the regularized policy gradient is given by
	\begin{equation}
		\begin{aligned}
			\nabla\widetilde V(\theta) & = \E_{u,\pi_\theta}^{\gamma} \Big[ \Big( \widetilde Q_\lambda^{\pi_\theta}(s,a)-\widetilde V_\lambda^{\pi_\theta}(s) \\[-2pt]
			                           & \qquad {} + \lambda {\pi_{\rm ref}(a |  s)} /{\pi_\theta(a |  s)} \Big) \psi_\theta(s,a) \Big].
		\end{aligned}
		\label{eq:main-pg-identity}
	\end{equation}
	For every \(c>0\), there exist finite constants \(G(c)\) and \(L(c)\) such that \(\|\nabla\widetilde V(\theta)\|\le G(c)\) and \(\widetilde V\) is \(L(c)\)-smooth on \(\mathcal X(c)\). 
	On the same region, it holds
	\begin{equation}
		\begin{aligned}
			\|\nabla\widetilde V(\theta)\|^2 & \ge 2(1-\gamma)\lambda  c_uc_{\rm ref}                                                                  \\
			                                 & ( \min_{s,a}\pi_\theta(a |  s))^2  \big\| {d_u^{\pi^\star}} /{u} \big\|_\infty^{-1} \Delta(\theta).
		\end{aligned}
		\label{eq:main-nonuniform-pl}
	\end{equation}
\end{theorem}

Since the constants in Theorem~\ref{thm:fkl-policy-gradient-geometry} can deteriorate near the simplex boundary, we use forward KL coercivity to ensure uniform interiority on superlevel sets. Let \(\theta_1:=\theta_{1,0}\), fix \(\delta>0\), define the superlevel set \(\mathcal R_\delta := \{\theta | \widetilde V(\theta)\ge\widetilde V(\theta_1)-\delta\}\) and Euclidean ball \(\mathcal B(x,r):=\{y\in\mathbb R^d | \|y-x\|\le r\}\). In the following corollary, we establish uniform regularity constants on \(\mathcal R_\delta\).

\begin{corollary}
	\label{cor:fkl-superlevel-regularity}
	Under Assumption~\ref{as:basic-mdp}, for every \(\theta\in\mathcal R_\delta\) and \((s,a)\in\mathcal S\times\mathcal A\), we have
	\(D_F^{\pi_\theta}(s)\le\bar D_\delta\), \(\pi_\theta(a | s)\ge\underline p_\delta\), \(|\widetilde Q_\lambda^{\pi_\theta}(s,a)-\widetilde V_\lambda^{\pi_\theta}(s)|\le\bar A_\delta\), and \(\|\nabla\widetilde V(\theta)\|\le G_\delta\).
	For any such \(\theta\), \(\widetilde V\) is also \(L_\delta\)-smooth on \(\mathcal B(\theta,\rho_\delta)\) and satisfies the local PL inequality \(\|\nabla\widetilde V(\theta)\|^2 \ge \mu_\delta\Delta(\theta)\) with
	\begin{equation}
		\mu_\delta := 2(1-\gamma)\lambda c_uc_{\rm ref} \underline p_\delta^2 \left\| {d_u^{\pi^\star}} / {u} \right\|_\infty^{-1}, \label{eq:superlevel-pl-constant}
	\end{equation}
	where \(\bar D_\delta,\underline p_\delta,\bar A_\delta,G_\delta,L_\delta,\rho_\delta>0\) are finite constants depending only on the problem parameters and \(\mathcal R_\delta\).
\end{corollary}

Explicitly, one may take \(\bar D_\delta = [\bar r/(1-\gamma)-\widetilde V(\theta_1)+\delta]/(\lambda c_u)\) and \(\underline p_\delta = \exp[-(\bar D_\delta+\log|\mathcal A|)/c_{\rm ref}]\).
While \(\mu_\delta\) and \(\underline p_\delta\) can be exponentially small in \(1/\lambda\), the smoothness constant \(L_\delta\) can be bounded using \(\bar D_\delta\) and the uniformly bounded logit derivatives of forward KL, without dependence on \(\underline p_\delta\).
Section~\ref{sec:unified-framework} establishes conditions that keep the inner iterates in \(\mathcal B(\bar\theta_n,\rho_\delta)\) and the outer iterates in \(\mathcal R_\delta\), ensuring that these localized constants apply along the trajectory.

\section{Unified Convergence Framework}\label{sec:unified-framework}

As mentioned in the introduction, stochastic updates do not ensure monotonic ascent and may push iterates outside the local region where the smoothness and PL properties of Section~\ref{sec:problem-geometry} hold. To handle this issue, in this section we establish general conditions on the stochastic PPO-clip updates that ensure the trajectory stays in the desired region.

Let \(\mathcal H_n\) denote the \(\sigma\)-algebra generated by the history available at the start of outer iteration \(n\).
Recall \(\bar\theta_n=\theta_{n,0}\), define \(\bar g_n:=\nabla\widetilde V(\bar\theta_n)\), \(\Delta_n:=\Delta(\bar\theta_n)\), and the total step size \(S_n:=\sum_{k=0}^{K_n-1}\eta_{n,k}\).
Before the first exit from \(\mathcal B(\bar\theta_n,\rho_\delta)\), suppose the stochastic update direction can be decomposed as
\begin{equation}
	\begin{aligned}
		\widehat g_{n,k} & =\bar g_n+b_{n,k}+w_{n,k}, \\
		\text{with}\quad \|b_{n,k}\| & \le \Lambda_\delta\|\theta_{n,k}-\bar\theta_n\|+a_n.
	\end{aligned}
	\label{eq:unified-decomposition}
\end{equation}
Here \(b_{n,k}\) represents the inner-loop drift and bias, while \(w_{n,k}\) denotes the remaining stochastic fluctuation.
\(\Lambda_\delta\ge0\) is a local constant, and \(a_n\ge0\) is an \(\mathcal H_n\)-measurable bound on predictable errors at \(\bar\theta_n\), such as advantage-estimation bias or empirical-center error.

To track whether the inner iterates remain inside \(\mathcal B(\bar\theta_n,\rho_\delta)\), define the exit index 
\[\kappa_n:=\inf\{1\le m\le K_n | \|\theta_{n,m}-\bar\theta_n\|>\rho_\delta\}\] 
with \(\inf\emptyset:=K_n+1\). Set \(\bar\kappa_n:=\min\{\kappa_n,K_n\}\), and let \(w_{n,k}^{\kappa}:=\mathbb I\{k<\kappa_n\}w_{n,k}\) be the truncated noise, where \(\mathbb I\) denotes the indicator function. Define the weighted partial sums
\begin{equation}
	\begin{aligned}
		\mathsf U_n & :=\max_{0\le m\le K_n}\Big \|\sum_{k=0}^{m-1}\eta_{n,k}w_{n,k}^{\kappa}\Big \|, \\
		\mathsf V_n & :=\Big \|\sum_{k=0}^{K_n-1}\eta_{n,k}w_{n,k}\Big \|.
	\end{aligned}
	\label{eq:unified-maximal-accumulation}
\end{equation}
\(\mathsf U_n\) is the largest accumulated noise before exit, \(\mathsf V_n\) measures the total noise at the end of the inner loop.
Given \(\mathcal H_n\)-measurable bounds \(\bar U_n,\bar V_n\ge0\), we define the event 
\[\mathcal E_n:=\{\mathsf U_n\le\bar U_n,\ \kappa_n=K_n+1\Rightarrow\mathsf V_n\le\bar V_n.\}\] 
With \(C_\delta>0\) given in Lemma~\ref{lem:unified-outer-progress}, define the error budget
\begin{equation}
	W_n:=C_\delta\left(S_na_n^2+S_n\bar U_n^2+{\bar V_n^2}/{S_n}\right), \label{eq:unified-error-budget}
\end{equation}
Separating \(\bar U_n\) and \(\bar V_n\) provides flexibility for analyzing different sampling schemes.

We first establish a one-step progress bound that keeps the inner iterates inside \(\mathcal B(\bar\theta_n,\rho_\delta)\), and then apply the local PL inequality to obtain finite-horizon convergence.
\begin{lemma}
	\label{lem:unified-outer-progress}
	Set \(C_\delta:=4(2\Lambda_\delta+1)^2(1+L_\delta)\) and \(S_\delta^\circ:=[4(L_\delta+2\Lambda_\delta+1)]^{-1}\).
	Fix an outer iteration \(n\) with \(\bar\theta_n\in\mathcal R_\delta\), and suppose \eqref{eq:unified-decomposition} holds for all \(k<\bar\kappa_n\).
	If
	\begin{equation}
		S_n\le S_\delta^\circ, \qquad S_n(G_\delta+a_n)+\bar U_n\le\rho_\delta/2, \label{eq:unified-local-conditions}
	\end{equation}
	then on \(\mathcal E_n\), all inner iterates stay in \(\mathcal B(\bar\theta_n,\rho_\delta)\) and
	\begin{equation}
		\Delta_{n+1} \le \Delta_n-\frac{S_n}{4}\|\bar g_n\|^2+W_n. \label{eq:unified-outer-progress}
	\end{equation}
\end{lemma}

\begin{theorem}
	\label{thm:unified-convergence}
	For a finite horizon \(T\), set \(q_n:=\mu_\delta S_n/4\), and let \(\mathcal G_T\) be the event that \(\mathcal E_n\) holds whenever \(\bar\theta_n\in\mathcal R_\delta\) for \(1\le n\le T\).
	Suppose that whenever \(\bar\theta_n\in\mathcal R_\delta\) for \(1\le n\le T\), the conditions of Lemma~\ref{lem:unified-outer-progress} hold together with \(0<q_n\le1\) and \(W_n\le q_n(\Delta_1+\delta)\).
	Then on \(\mathcal G_T\), all outer iterates remain in \(\mathcal R_\delta\) and satisfy
	\begin{equation}
		\Delta_{n+1}\le(1-q_n)\Delta_n+W_n. \label{eq:unified-pl-recursion}
	\end{equation}
	For any \(0<\epsilon<\Delta_1\), if \(\max_{1\le n\le T} W_n/q_n\le\epsilon/2\) and \(\sum_{n=1}^Tq_n\ge\log(2\Delta_1/\epsilon)\), then \(\Delta_{T+1}\le\epsilon\).
	Thus these bounds hold with probability at least \(1-\alpha\) whenever \(\Prob(\mathcal G_T)\ge1-\alpha\).
\end{theorem}

Lemma~\ref{lem:unified-outer-progress} is proved by analyzing the inner loop up to \(\kappa_n\).
The bound \(\mathsf U_n\le\bar U_n\) first rules out an exit from \(\mathcal B(\bar\theta_n,\rho_\delta)\), and local smoothness at the endpoint then uses \(\mathsf V_n\le\bar V_n\) to yield \eqref{eq:unified-outer-progress}.
Combining \eqref{eq:unified-outer-progress} with the local PL inequality in Corollary~\ref{cor:fkl-superlevel-regularity} gives \eqref{eq:unified-pl-recursion}, while \(W_n\le q_n(\Delta_1+\delta)\) preserves \(\bar\theta_n\in\mathcal R_\delta\) by induction on \(n\).
Full proofs appear in Appendix~\ref{app:unified-framework-proof}.

When the step sizes are nonsummable and the ratio \(W_n/q_n\) vanishes, the recursion \eqref{eq:unified-pl-recursion} yields exact convergence to global optimality.

\begin{corollary}
	\label{cor:unified-asymptotic}
	Suppose \eqref{eq:unified-pl-recursion} holds with \(0<q_n\leq1\) for all \(n\ge1\), \(\sum_{n=1}^\infty q_n=\infty\), and \(W_n/q_n\to0\).
	Then \(\Delta_n\to0\).
\end{corollary}

In particular, the two asymptotic conditions hold whenever \(\sum_n S_n=\infty\), \(a_n\to0\), \(\bar U_n\to0\), and \(\bar V_n/S_n\to0\).
In Section~\ref{sec:sampling-instances}, we show how to construct a single high-probability event on which \eqref{eq:unified-pl-recursion} holds for all \(n\ge1\).

\paragraph{Extension to coercive \(f\)-divergences.}
The analysis in this section relies on forward KL only through the local constants \((G_\delta,L_\delta,\rho_\delta,\mu_\delta)\) on \(\mathcal R_\delta\).
More generally, consider \(D_f(p\|q_s):=\sum_a q_s(a)f(p(a)/q_s(a))\), where \(f\in C^2((0,\infty))\) satisfies \(f(1)=f'(1)=0\) and \(f\ge0\).
The following proposition gives sufficient conditions under which our convergence guarantees extend to \(D_f\).

\begin{proposition} \label{prop:f-divergence-extension}
	Suppose \(\lim_{x\to0^+}f(x)=\infty\), \(D_f(\cdot\|q_s)\) is \(\sigma_f\)-strongly convex on the policy simplex for some \(\sigma_f>0\), and a finite optimal policy exists.
	Then the local geometry and convergence results of this paper remain valid with the corresponding local constants for \(f\).
\end{proposition}

Qualifying \(f\) functions include forward KL, reverse \(\chi^2\) with \(f(x)=(1-x)^2/x\), and reverse KL combined with a positive forward KL barrier.
In contrast, pure reverse KL violates \(\lim_{x\to0^+}f(x)=\infty\) and is not covered.

\section{Two Examples of Sampling Processes within the Unified Convergence Framework}
\label{sec:sampling-instances}

We now apply the framework of Section~\ref{sec:unified-framework} to two representative sampling regimes.
Random reshuffling reuses a fixed set of trajectory samples across complete passes and induces dependence across inner updates.
Fresh sampling draws new data at every inner step and produces martingale gradient noise. These two examples together show that our proposed unified framework covers common sampling strategies.

\subsection{Random reshuffling }
\label{subsec:complete-rr}

At outer iteration \(n\), conditional on the history \(\mathcal H_n\), we draw \(N_n\) independent trajectories and their advantage estimates under \(\pi_n\). Throughout the inner loop, these data are fixed.
Each sample \(i\in\{1,\ldots,N_n\}\) defines a sample generalized gradient \(h_{n,i}(\theta)\) of the frozen surrogate \(\mathcal L_n\).
Evaluated at the outer iterate \(\bar\theta_n\), these identically distributed samples share a common conditional mean \(m_n:=\E[h_{n,i}(\bar\theta_n) | \mathcal H_n]\), which approximates \(\bar g_n=\nabla\widetilde V(\bar\theta_n)\).
Let \(\beta_n^{(1)}\ge0\) be an \(\mathcal H_n\)-measurable bound on the advantage-estimation bias.
The following assumption specifies the local regularity and bias conditions for \(h_{n,i}\).

\begin{assumption}
	\label{as:stored-sample-map}
	For every \(\bar\theta_n\in\mathcal R_\delta\), \(\theta\in\mathcal B(\bar\theta_n,\rho_\delta)\), and \(i\in\{1,\ldots,N_n\}\), the gradient estimates satisfy 
	\begin{align*}
		\|h_{n,i}(\theta)\|\le H_\delta^{(1)},  \  
		\|h_{n,i}(\theta)-h_{n,i}(\bar\theta_n)\|\le L_\delta^{(1)}\|\theta-\bar\theta_n\|.
	\end{align*}
	The conditional mean satisfies \(\|m_n-\bar g_n\|\le C_{\beta,\delta}^{(1)}\beta_n^{(1)}\), where \(H_\delta^{(1)},L_\delta^{(1)},C_{\beta,\delta}^{(1)}>0\) are finite constants depending only on the problem parameters and \(\mathcal R_\delta\).
\end{assumption}

Assumption~\ref{as:stored-sample-map} controls each \(h_{n,i}\) only relative to \(\bar\theta_n\) and does not require pairwise Lipschitz continuity across clipping boundaries.
To give an example that satisfies this assumption, define the clipping indicator 
\[\mathbb I_\varepsilon(x,R):=\mathbb I\{x\ge0,\ R\le1+\varepsilon_h\}+\mathbb I\{x<0,\ R\ge1-\varepsilon_\ell\}\]
and the derivative 
\[\phi_\lambda(\theta;s):=\lambda\sum_{a'\in\mathcal A}\pi_{\rm ref}(a' | s)\psi_\theta(s,a')\]
of \(-\lambda D_F^{\pi_\theta}(s)\).
For a trajectory \(\tau=(s_t,a_t)_{t\ge0}\) generated under \(\pi_n\) with exact frozen advantage \(A_n\), the trajectory generalized gradient of \(\mathcal L_n\) is
\[
	\begin{aligned}
		g_n^\tau(\theta) & :=\sum_{t\ge0}\gamma^t\Bigl[\mathbb I_\varepsilon\bigl(A_n(s_t,a_t),R_n(\theta;s_t,a_t)\bigr) \\[-2pt]
		                 & \quad {}\cdot R_n(\theta;s_t,a_t)A_n(s_t,a_t)\psi_\theta(s_t,a_t)+\phi_\lambda(\theta;s_t)\Bigr].
	\end{aligned}
\]
The following lemma shows that \(g_n^\tau\) satisfies Assumption~\ref{as:stored-sample-map}.

\begin{lemma}
	\label{lem:rr-exact-trajectory}
	Under Assumption~\ref{as:basic-mdp}, for any \(\bar\theta_n\in\mathcal R_\delta\), the trajectory generalized gradient \(g_n^\tau\) satisfies \(\E[g_n^\tau(\bar\theta_n) | \mathcal H_n]=\nabla\mathcal L_n(\bar\theta_n)\) and satisfies Assumption~\ref{as:stored-sample-map} with \(\beta_n^{(1)}=0\).
\end{lemma}

Choose the mini batch size \(B_n\) such that \(B_n\) divides \(N_n\). Let \(E_n\ge1\) be the number of complete passes, and set \(K_n:=E_nN_n/B_n\) with equal step sizes \(\eta_{n,k}:=S_n/K_n\).
In each pass, we draw an independent uniform permutation of \(\{1,\ldots,N_n\}\) and partition it into \(N_n/B_n\) mini-batches of size \(B_n\).
Letting \(\mathcal I_{n,k}\) denote the mini-batch at inner step \(k\), the generalized gradient estimate is
\[
	\widehat g_{n,k}^{(1)}:=\frac{1}{B_n}\sum_{i\in\mathcal I_{n,k}}h_{n,i}(\theta_{n,k}).
\]
Fix \(\alpha\in(0,1)\) and define
\begin{align}
	\upsilon_n & :=c_1H_\delta^{(1)} \sqrt{d\log(4dT/\alpha)/N_n}, \label{eq:rr-center-new} \\
	\xi_n      & :=c_2H_\delta^{(1)}\frac{S_n}{E_n} \sqrt{1-\frac{B_n}{N_n}} \sqrt{\frac{d\log(8dE_nN_nT/\alpha)}{N_n}}. \label{eq:rr-partial-sum-new}
\end{align}
Here \(c_1,c_2>0\) are universal constants.
With high probability, \(\upsilon_n\) bounds the error between the full-batch average \(N_n^{-1}\sum_{i=1}^{N_n}h_{n,i}(\bar\theta_n)\) and \(m_n\). The quantity \(\xi_n\) bounds the largest weighted partial sum of centered reshuffling errors via sampling-without-replacement concentration \citep{hoeffding1963probability,serfling1974probability,bardenet2015concentration}.
Because equal step sizes assign every sample the same total weight over each complete pass, the centered error vanishes at the end of the inner loop.
Together with Assumption~\ref{as:stored-sample-map}, this matches the framework of Section~\ref{sec:unified-framework} with
\begin{equation}
	\Lambda_\delta=L_\delta^{(1)},\  a_n=C_{\beta,\delta}^{(1)}\beta_n^{(1)}+\upsilon_n,\  \bar U_n=\xi_n,\  \bar V_n=0.
	\label{eq:rr-unified-params}
\end{equation}
Let \(C_\delta^{(1)}\) denote the local constant from Lemma~\ref{lem:unified-outer-progress} with \(\Lambda_\delta=L_\delta^{(1)}\).
The error budget \eqref{eq:unified-error-budget} then becomes
\begin{equation}
	W_n^{(1)}:=C_\delta^{(1)}S_n\left[\bigl(C_{\beta,\delta}^{(1)}\beta_n^{(1)}+\upsilon_n\bigr)^2+\xi_n^2\right].
	\label{eq:rr-error-budget-new}
\end{equation}

The following theorem specializes Theorem~\ref{thm:unified-convergence} to random reshuffling. Here and throughout the paper, \(\widetilde O(\cdot)\) hides logarithmic factors and omitted local constants.

\begin{theorem}
	\label{thm:complete-pass-instance}
	Under Assumption~\ref{as:stored-sample-map}, suppose the conditions of Theorem~\ref{thm:unified-convergence} hold with the parameters in \eqref{eq:rr-unified-params} and \(W_n=W_n^{(1)}\) in \eqref{eq:rr-error-budget-new}.
	With probability at least \(1-\alpha\), \eqref{eq:unified-pl-recursion} holds with \(W_n=W_n^{(1)}\) for \(1\le n\le T\).
	If \(S_n=S\), \(N_n=N\), \(B_n=B\), \(E_n=E\), and \(\beta_n^{(1)}=\beta\) for all \(n\), then \(q_n=q:=\mu_\delta S/4\) and \(W_n^{(1)}=W^{(1)}\).
	The optimality gap satisfies 
	\[
	\Delta_{T+1}\le(1-q)^T\Delta_1+W^{(1)}/q,\]
	giving geometric convergence to a neighborhood of radius
\[
	\frac{W^{(1)}}{q}
	=\widetilde O \left(
	\frac{\beta^2}{\mu_\delta}
	+\frac{d}{\mu_\delta N}
	+\frac{S^2(1-B/N)d}{\mu_\delta E^2N}
	\right).
\]
\end{theorem}

The analysis in this paper focuses on actor-only methods.
In actor-critic implementations, Theorem~\ref{thm:complete-pass-instance} applies when a critic is fixed before collecting the \(N_n\) trajectories and stays frozen throughout the inner loop. 
Its estimation error then enters through \(\beta_n^{(1)}\).
In contrast, updating a critic on the reused data during the inner loop changes the advantage estimates across inner steps, so the sample gradients \(h_{n,i}\) are no longer fixed and fall outside this analysis.

\subsection{Fresh sampling}
\label{subsec:fresh-independent-estimates}

The second sampling strategy draws \(B_n\) fresh state-action pairs \((s,a)\) at each inner step \(k\) from the discounted occupancy \(d_u^{\pi_n}(s)\pi_n(a | s)\).
Here we consider two scenarios, using either two independent estimates or a single shared estimate.
Independent estimates remove the covariance between magnitude and branch selection and give tighter local constants, while a shared estimate matches standard PPO but has this covariance and leads to a larger local constant.
Let \(\mathcal H_{n,k}\) denote the history immediately before inner step \(k\).
For a sampled pair \((s,a)\), write \(R_{n,k}:=R_n(\theta_{n,k};s,a)\) and \(\psi_{n,k}:=\psi_{\theta_{n,k}}(s,a)\).
The advantage estimate for magnitude and branch-selection are defined as \(\widehat A_{n,k}^m\) and \(\widehat A_{n,k}^g\).

Using \(\mathbb I_\varepsilon\) and \(\phi_\lambda\) defined before, the sample gradient takes the form
\begin{equation}
	\begin{aligned}
		g_{n,k}^{(2)} & :=\frac{1}{1-\gamma}\Bigl[\mathbb I_\varepsilon(\widehat A_{n,k}^g,R_{n,k})R_{n,k}\widehat A_{n,k}^m\psi_{n,k} \\
		              & \qquad {}+\phi_\lambda(\theta_{n,k};s)\Bigr].
	\end{aligned}
	\label{eq:independent-estimate-sample-new}
\end{equation}
Averaging \(B_n\) conditionally independent samples \(g_{n,k}^{(2,b)}\) gives 
\[\widehat g_{n,k}^{(2)}:=\frac{1}{B_n}\sum_{b=1}^{B_n}g_{n,k}^{(2,b)}.\]
We first analyze the independent case and then treat the shared case.
For the independent case, we make the following assumption.

\begin{assumption}
	\label{as:fresh-sampling-conditions}
	Given \((s,a)\) and \(\mathcal H_{n,k}\), the estimates \(\widehat A_{n,k}^m\) and \(\widehat A_{n,k}^g\) are conditionally independent.
	For all \(\bar\theta_n\in\mathcal R_\delta\),
	\begin{equation}
		\begin{aligned}
			& \bigl|\E[\widehat A_{n,k}^m | s,a,\mathcal H_{n,k}]-A_n(s,a)\bigr| \le\beta_n^{(2)}, \\
			& |\widehat A_{n,k}^m| \le H_\delta^{(2)},
		\end{aligned}
		\label{eq:fresh-adv-bound}
	\end{equation}
	where \(\beta_n^{(2)}\ge0\) is \(\mathcal H_n\)-measurable and \(H_\delta^{(2)}>0\) is a finite constant depending only on the problem parameters and \(\mathcal R_\delta\).
\end{assumption}

Conditional independence removes the covariance between \(\widehat A_{n,k}^m\) and \(\mathbb I_\varepsilon(\widehat A_{n,k}^g,R_{n,k})\). Branch mismatch occurs only when \(R_{n,k}\notin[1-\varepsilon_\ell,1+\varepsilon_h]\).
As this mismatch is controlled by \(\|\theta_{n,k}-\bar\theta_n\|\) on \(\mathcal B(\bar\theta_n,\rho_\delta)\), noise in \(\widehat A_{n,k}^g\) enters only the local drift term in \eqref{eq:unified-decomposition} without enlarging the error \(a_n\).

Subtracting the conditional mean \(\E[\widehat g_{n,k}^{(2)} | \mathcal H_{n,k}]\) produces a martingale difference sequence.
Set \(\omega_n:=\sum_{k=0}^{K_n-1}\eta_{n,k}^2\), and define
\begin{equation}
	\bar\zeta_n :=c_3G_\delta^{(2)}\sqrt{d\,\omega_n\log(4dT/\alpha)/B_n}.
	\label{eq:fresh-radius-new}
\end{equation}
Here \(c_3>0\) is a numerical constant, and \(G_\delta^{(2)}>0\) bounds \(\|g_{n,k}^{(2)}\|\) on \(\mathcal B(\bar\theta_n,\rho_\delta)\).
By an exponential-supermartingale maximal inequality \citep{howard2020timeuniform}, \(\bar\zeta_n\) bounds \(\mathsf U_n\) with high probability, and also bounds \(\mathsf V_n\) when no exit occurs.
Together with Assumption~\ref{as:fresh-sampling-conditions}, this matches the framework of Section~\ref{sec:unified-framework} with
\begin{equation}
	\Lambda_\delta=\Lambda_i,\quad a_n=C_{\beta,\delta}^{(2)}\beta_n^{(2)},\quad \bar U_n=\bar V_n=\bar\zeta_n.
	\label{eq:fresh-unified-params}
\end{equation}
Here \(\Lambda_i,C_{\beta,\delta}^{(2)}>0\) are finite constants depending only on the problem parameters and \(\mathcal R_\delta\).
Since \(S_n\le1\), absorbing \(C_{\beta,\delta}^{(2)}\) and \(S_n\bar\zeta_n^2\le\bar\zeta_n^2/S_n\) into a local constant \(C_\delta^{(2)}>0\) bounds the error budget \eqref{eq:unified-error-budget} by
\begin{equation}
	W_n^{(2)}:=C_\delta^{(2)}\left[S_n\bigl(\beta_n^{(2)}\bigr)^2+\bar\zeta_n^2/S_n\right].
	\label{eq:fresh-budget-new}
\end{equation}
The following theorem specializes Theorem~\ref{thm:unified-convergence} to fresh sampling with independent estimates.

\begin{theorem}
	\label{thm:fresh-independent-estimates}
	Under Assumption~\ref{as:fresh-sampling-conditions}, suppose the conditions of Theorem~\ref{thm:unified-convergence} hold with the parameters in \eqref{eq:fresh-unified-params} and \(W_n=W_n^{(2)}\) in \eqref{eq:fresh-budget-new}.
	With probability at least \(1-\alpha\), \eqref{eq:unified-pl-recursion} holds with \(W_n=W_n^{(2)}\) for \(1\le n\le T\).
	If \(S_n=S\), \(B_n=B\), \(K_n=K\), \(\beta_n^{(2)}=\beta\), and \(\eta_{n,k}=S/K\) for all \(n\) and \(k\), it holds \(q_n=q:=\mu_\delta S/4\) and \(W_n^{(2)}=W^{(2)}\).
	The optimality gap satisfies \(\Delta_{T+1}\le(1-q)^T\Delta_1+W^{(2)}/q\), giving geometric convergence to a neighborhood of radius
	\[
		\frac{W^{(2)}}{q}
		=\widetilde O \left(
		\frac{\beta^2}{\mu_\delta}
		+\frac{\bigl(G_\delta^{(2)}\bigr)^2d}{\mu_\delta BK}
		\right).
	\]
\end{theorem}

We next consider a single shared estimate \(\widehat A_{n,k}:=\widehat A_{n,k}^m=\widehat A_{n,k}^g\) for both magnitude and clipping-branch selection.
The following lemma bounds the resulting conditional mean error for a single state-action pair.

\begin{lemma}
	\label{lem:shared-estimate-scalar}
	For all \(\bar\theta_n\in\mathcal R_\delta\), suppose \(\widehat A_{n,k}\) satisfies \eqref{eq:fresh-adv-bound} and \(\operatorname{Var}(\widehat A_{n,k} | s,a,\mathcal H_{n,k})\le\nu_n^2\).
	Then conditional on \((s,a,\mathcal H_{n,k})\), the mean error satisfies
	\begin{equation}
		\begin{aligned}
			 & \bigl|\E[\mathbb I_\varepsilon(\widehat A_{n,k},R_{n,k})\widehat A_{n,k}]-\mathbb I_\varepsilon(A_n,R_{n,k})A_n\bigr| \\
			 &  \le \beta_n^{(2)}+(\nu_n+|A_n|)\mathbb I\{R_{n,k}\notin[1-\varepsilon_\ell,1+\varepsilon_h]\}.
		\end{aligned}
		\label{eq:app-shared-estimate-scalar-new}
	\end{equation}
\end{lemma}

Because the selection covariance vanishes inside \([1-\varepsilon_\ell,1+\varepsilon_h]\) and is bounded by \(\nu_n\) outside, it increases only the local constant \(\Lambda_\delta\) without increasing \(a_n\).
Set \(\rho_\delta:=\log(2)/\sqrt2\) and \(c_\varepsilon:=\min\{\log(1+\varepsilon_h),-\log(1-\varepsilon_\ell)\}^{-1}\).
The next proposition extends Theorem~\ref{thm:fresh-independent-estimates} to the shared estimate.

\begin{proposition}
	\label{prop:app-shared-estimate-new}
	Under the conditions of Lemma~\ref{lem:shared-estimate-scalar} with \(\bar\nu:=\sup_n\nu_n<\infty\), the shared estimator matches the framework of Section~\ref{sec:unified-framework} with \(\Lambda_\delta=\Lambda_s:=\Lambda_i+4c_\varepsilon\bar\nu/(1-\gamma)\) and with \(a_n\), \(\bar U_n\), and \(\bar V_n\) as in \eqref{eq:fresh-unified-params}.
	Suppose the conditions of Theorem~\ref{thm:unified-convergence} hold with these parameters and the corresponding error budget \(W_n^{(2)}\) in \eqref{eq:fresh-budget-new}.
	Then with probability at least \(1-\alpha\), \eqref{eq:unified-pl-recursion} holds with \(W_n=W_n^{(2)}\) for \(1\le n\le T\).
	Under the constant-parameter setting of Theorem~\ref{thm:fresh-independent-estimates}, the neighborhood radius satisfies 	
	\[
		\frac{W^{(2)}}{q}
		=\widetilde O \left(
		\frac{\beta^2}{\mu_\delta}
		+\frac{\bigl(G_\delta^{(2)}\bigr)^2d}{\mu_\delta BK}
		\right).
	\]
\end{proposition}

Choosing between independent and shared advantage estimates changes only the local constants.
Specifically, replacing \(\Lambda_i\) by \(\Lambda_s\) in Lemma~\ref{lem:unified-outer-progress} reduces the step-size bound \(S_\delta^\circ\) to \([4(L_\delta+2\Lambda_s+1)]^{-1}\) and multiplies \(C_\delta\) by \([(2\Lambda_s+1)/(2\Lambda_i+1)]^2\), while keeping the \(\beta^2\) and \((BK)^{-1}\) orders unchanged.
In contrast, random reshuffling in Section~\ref{subsec:complete-rr} does not require conditional independence between magnitude and branch selection, because its analysis relies on Assumption~\ref{as:stored-sample-map} and complete-pass cancellation.

\subsection{Sample complexity with geometric-horizon rollouts}
\label{subsec:explicit-gh-guarantees}

Sections~\ref{subsec:complete-rr} and~\ref{subsec:fresh-independent-estimates} consider abstract advantage estimators. Here we construct them via geometric-horizon (GH) rollouts \citep{Zhang2019GlobalCO,agarwal2021theory}.
This requires a simulator that can restart independent rollouts from a given state.
Using the frozen regularized reward at \(\bar\theta_n\), these rollouts yield bounded unbiased estimates, giving \(\beta_n^{(1)}=\beta_n^{(2)}=0\).
We draw a frozen batch of GH estimates for random reshuffling, and either two independent copies or a single shared estimate per state-action pair for fresh sampling.
The detailed GH rollout algorithm and the derivations of the constants below are provided in Appendix~\ref{app:fresh-proof}.

The previous sections present an abstract convergence framework with implicit local constants.
To clarify the dependence of these constants on known problem parameters, we set \(\pi_1=\pi_{\rm ref}\) under Assumption~\ref{as:basic-mdp} and list explicit bounds for them.
Under this condition, we have  
\[\Delta_1+\delta\le b:=2\bar r/(1-\gamma)+\delta,\]
and the regularized stage reward on \(\mathcal R_\delta\) is bounded as \(r_{\max}:=\bar r+b/c_u\).
Consequently, the constants in Corollary~\ref{cor:fkl-superlevel-regularity} satisfy \(\underline p_\delta\ge p\), \(\mu_\delta\ge\mu\), and \(L_\delta\le L\), where
\begin{align*}
	p & :=\exp\bigl(-(b/(\lambda c_u)+\log|\mathcal A|)/c_{\rm ref}\bigr), \\
	\mu & :=2(1-\gamma)\lambda c_u^2c_{\rm ref}p^2, \\
	L & :=4[r_{\max}+\lambda(1+\log2)]/(1-\gamma)^3.
\end{align*}
We next bound the sampling and framework constants for the GH estimators.
Since the stage reward on \(\mathcal R_\delta\) is bounded by \(r_{\max}\), each GH advantage estimate has magnitude at most \(2r_{\max}/(1-\sqrt\gamma)\).
Consequently, \(\max\{G_\delta, H_\delta^{(1)}, G_\delta^{(2)}\}\le G\), \(\max\{L_\delta^{(1)}, \Lambda_i, \Lambda_s\}\le\Lambda\), and \(\max\{C_\delta^{(1)}, C_\delta^{(2)}\}\le C\), where
\begin{align*}
	G       & :=\frac{\sqrt2}{1-\gamma}\left(\frac{4r_{\max}}{1-\sqrt\gamma}+\lambda\right), \\
	\Lambda & :=\frac{1}{1-\gamma}\left(\frac{2r_{\max}(12c_\varepsilon+5)}{1-\sqrt\gamma}+\lambda\right), \\
	C       & :=8(2\Lambda+1)^2(1+L).
\end{align*}

Based on these explicit bounds and \(\rho_\delta=\log(2)/\sqrt2\), we choose a constant total step size
\begin{equation}
	S:=\min\left\{\frac{1}{4(L+2\Lambda+1)},\ \frac{\rho_\delta}{4(G+1)},\ \frac{1}{\mu}\right\}.
	\label{eq:explicit-gh-step}
\end{equation}
These constants and step size depend only on known problem parameters and are chosen uniformly to cover all three GH sampling schemes.
They can be tightened for each individual.

Fix a confidence level \(\alpha\in(0,1)\) and a target accuracy \(0<\epsilon\le2\delta\).
	Set the outer horizon
	\begin{equation}
		T:=\left\lceil{4\log(2+2b/\epsilon)}/{(\mu S)}\right\rceil.
		\label{eq:gh-complexity-T}
	\end{equation}
	Consider either frozen GH random reshuffling with \(E\ge1\) complete passes of \(M\ge1\) mini-batches so \(N_n=N\), \(B_n=N/M\), \(E_n=E\), \(K_n=EM\), and \(\eta_{n,k}=S/(EM)\), or fresh GH sampling with fixed \(K_n=K\ge1\), \(B_n=B\), and \(\eta_{n,k}=S/K\), using the respective sample sizes
	\begin{align}
		N & :=M\left\lceil(2\bar N/M)\log(2+16dET\bar N/\alpha)\right\rceil, \label{eq:gh-complexity-N} \\
		B & :=\left\lceil\bar N\log(4dT/\alpha)/(8K)\right\rceil, \label{eq:gh-complexity-B}
	\end{align}
	where \(\bar N:=16G^2d\max\{1,8C/(\mu\epsilon)\}\).
	The following corollary gives explicit sample and transition complexity bounds for reaching accuracy \(\epsilon\).

	\begin{corollary}
		\label{cor:gh-complexity}
		With the step size \eqref{eq:explicit-gh-step}, horizon \eqref{eq:gh-complexity-T}, and either sample size \eqref{eq:gh-complexity-N} or \eqref{eq:gh-complexity-B}, we have \(\Delta_{T+1}\le\epsilon\) with probability at least \(1-\alpha\).
		For fixed \(E,M,K\), the gradient-sample and expected transition complexities of both GH sampling strategies are
		\[
			\widetilde O \left(\frac{CG^2d}{\mu^2S\epsilon}\right)
			\quad\text{and}\quad
			\widetilde O \left(\frac{CG^2d}{\mu^2S\epsilon(1-\gamma)}\right).
		\]
		\end{corollary}

	Specifically, frozen GH random reshuffling draws \(TN\) samples across the \(T\) outer iterations and reuses these data across all \(E\) passes (giving \(TEN\) gradient-sample evaluations), with at most \(5/(1-\gamma)\) expected transitions per sample.
	Fresh GH sampling draws \(TKB\) samples, with at most \(9/(1-\gamma)\) expected transitions per sample.

The previous corollary gives finite-time complexity bounds for a fixed target accuracy \(\epsilon\).
	We next establish asymptotic convergence on a single high-probability event.
	Keeping the same step-size and inner-loop settings as in Corollary~\ref{cor:gh-complexity} with \(B_n=N_n/M\) for random reshuffling, we replace the fixed sample sizes \eqref{eq:gh-complexity-N}--\eqref{eq:gh-complexity-B} with the growing schedules
	\begin{align}
		N_n & :=M\left\lceil(2\bar N_n/M)\log(2+16dE\bar N_n/\alpha_n)\right\rceil, \label{eq:gh-infinite-rr} \\
		B_n & :=\left\lceil\bar N_n\log(4d/\alpha_n)/(8K)\right\rceil, \label{eq:gh-infinite-fresh}
	\end{align}
	for frozen GH random reshuffling and fresh GH sampling, respectively, where \(\alpha_n:=6\alpha/(\pi^2n^2)\) and \(\bar N_n:=16G^2dn^2\max\{1,8C/(\mu\delta)\}\).
	The following corollary establishes the resulting asymptotic convergence guarantee.

	\begin{corollary}
		\label{cor:gh-infinite-horizon}
		Under the step size \eqref{eq:explicit-gh-step} and either growing schedule \eqref{eq:gh-infinite-rr} or \eqref{eq:gh-infinite-fresh}, we have \(\Delta_n\to0\) with probability at least \(1-\alpha\).
	\end{corollary}

\section{Numerical Experiments}
\label{sec:experiments}

In this section, we conduct numerical experiments to examine the two stochastic PPO-Clip instances studied in Section~\ref{sec:sampling-instances}.
For random reshuffling, we verify the predicted scaling of the accumulated partial sum error and its exact cancellation at the end of each complete pass.
For fresh sampling, we examine whether independent magnitude and sign estimates suppress the branch selection covariance.
We also examine how predictable advantage bias affects the last iterate error.
We use finite MDPs so that the regularized objective, advantage, discounted occupancy, population generalized gradient, and optimum can all be computed exactly.
The complete experimental settings and additional results are provided in Appendix~\ref{app:experimental-details}.

\begin{figure}[hbt]
	\centering
	\begin{minipage}[t]{.48\columnwidth}\centering
	    \includegraphics[width=\linewidth]{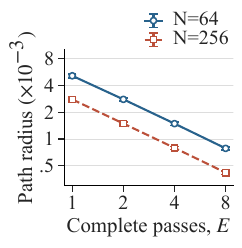}\par
	\end{minipage}\hfill
	\begin{minipage}[t]{.48\columnwidth}\centering
	    \includegraphics[width=\linewidth]{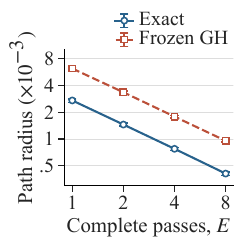}\par
	\end{minipage}
	\caption{Random reshuffling path radius \(\mathsf U_n\) at fixed total step size \(S\). Left: two sample sizes. Right: exact versus frozen GH estimates.
		Error bars use 2000 whole MDP bootstrap resamples.}
	\label{fig:main-random-reshuffling}
\end{figure}

\paragraph{Random reshuffling.}
We use 12 MDPs with eight nested seeds and eight outer iterations.
We vary \(N\) over 64 and 256, \(B\) over 16 and 32, and \(E\) over 1, 2, 4, and 8 while fixing \(S=0.08\).
Figure~\ref{fig:main-random-reshuffling} shows the predicted reduction with scale \(S E^{-1}\sqrt{(1-B/N)/N}\).
The fitted slope is \(0.930\), and the individual MDP slopes lie between \(0.922\) and \(0.938\).
The completed frozen GH estimate grid gives exponents \(-0.891\) in \(E\) and \(-0.447\) in \(N\), preserving the same qualitative scaling.
The largest complete pass endpoint error is below \(2.3\times10^{-16}\), whereas the sampling with replacement and fresh controls reach approximately \(1.8\times10^{-2}\).
The path scaling and endpoint cancellation support the two random reshuffling terms in Theorem~\ref{thm:complete-pass-instance}, although the inner-loop drift and center error need not vanish.

\begin{figure}[hbt]
	\centering
	\begin{minipage}[t]{.48\columnwidth}\centering
	    \includegraphics[width=\linewidth]{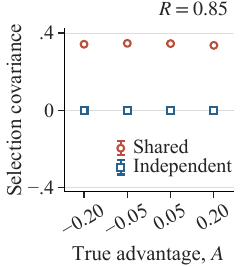}\par
	\end{minipage}\hfill
	\begin{minipage}[t]{.48\columnwidth}\centering
	    \includegraphics[width=\linewidth]{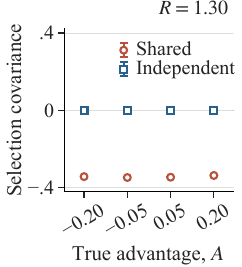}\par
	\end{minipage}
	\caption{Signed covariance between update magnitude and branch selection for eight fixed \((A,R)\) pairs outside the clipping interval.
		Points compare a shared estimate with independent estimates. Intervals report variation across four Monte Carlo seeds.}
	\label{fig:main-independent-estimates}
\end{figure}

\paragraph{Fresh sampling.}
Figure~\ref{fig:main-independent-estimates} uses 50000 draws in each of four seeds per fixed \((A,R)\) cell, with advantage estimation noise of standard deviation \(\sigma=0.8\), bias \(\beta=0.04\), and \((\varepsilon_\ell,\varepsilon_h)=(0.1,0.2)\).
A shared estimate gives mean absolute covariance \(0.3426\) between update magnitude and branch selection, while independent estimates reduce it to \(0.00184\), with every signed interval containing zero.
This fixed pair comparison checks the conditional independence mechanism in Theorem~\ref{thm:fresh-independent-estimates} and illustrates the selection covariance in Proposition~\ref{prop:app-shared-estimate-new}.

To test the effect of advantage bias, a separate sensitivity study under random reshuffling uses 30 MDPs, 20 paired seeds, 80 outer iterations, and controlled bias \(\beta=0.16\).
The bias increases the last iterate gap by \(0.2541\), with the same conclusion for the final \(20\%\) iterate average.

\section{Conclusion}
\label{sec:conclusion}

This paper establishes finite-horizon high-probability last-iterate convergence guarantees for stochastic PPO-Clip in discounted finite MDPs with tabular softmax policies under forward-KL and coercive \(f\)-divergence regularization.
The analysis combines local objective geometry with stochastic containment and separates predictable error from accumulated sampling error.
The framework covers random reshuffling over reused trajectory samples and fresh sampling with independent or shared advantage estimates.
For unbiased GH estimates, we further derive sample complexity bounds and establish exact convergence on a single high-probability event under growing sample sizes.
The numerical experiments support the main error mechanisms identified by the theory.
Future work includes extending this analysis to neural policies, noncoercive regularizers such as reverse KL, and actor-critic methods with jointly updated critics.

\section*{Acknowledgments}
This work was supported in part by the National Natural Science Foundation of China under the grant numbers 12331010, 12288101 and 12501418, and National Key Research and Development Program of China under the grant number 2024YFA1012900. We also thank the anonymous reviewers for their valuable feedback.

\bibliography{refs}

\clearpage
\onecolumn
\appendix
\large
\numberwithin{equation}{section}

\section{Common Inequalities}
\label{app:common-inequalities}

This section collects the deterministic and probabilistic inequalities used throughout the subsequent proofs.

\begin{lemma}
    \label{lem:app-softmax-ratio}
    For any \(\theta,\theta'\in\mathbb R^d\) and \((s,a)\in\mathcal S\times\mathcal A\),
    \[
        \Bigl|\log\frac{\pi_{\theta'}(a|s)}{\pi_\theta(a|s)}\Bigr|\le\sqrt2\|\theta'-\theta\|.
    \]
    Consequently, if \(\theta\in\mathcal X(c)\) and \(\|\theta'-\theta\|\le(\log 2)/\sqrt 2\), then \(\theta'\in\mathcal X(c/2)\).
\end{lemma}

\begin{proof}
    Set \(\theta_t:=\theta+t(\theta'-\theta)\) for \(t\in[0,1]\). Since the tabular softmax score satisfies \(\|\psi_{\theta_t}(s,a)\|\le\sqrt 2\), the fundamental theorem of calculus gives
    \begin{align*}
        \Bigl|\log\frac{\pi_{\theta'}(a|s)}{\pi_\theta(a|s)}\Bigr|
        & =\Bigl|\int_0^1\bigl\langle\psi_{\theta_t}(s,a),\theta'-\theta\bigr\rangle\,dt\Bigr|
        \le\int_0^1\|\psi_{\theta_t}(s,a)\|\|\theta'-\theta\|\,dt
        \le\sqrt 2\|\theta'-\theta\|.
    \end{align*}
    Exponentiating the lower side of this two-sided bound yields 
    \[\pi_{\theta'}(a|s)/\pi_\theta(a|s)\ge\exp(-\sqrt 2\|\theta'-\theta\|).\]
    When \(\|\theta'-\theta\|\le(\log 2)/\sqrt 2\) and \(\theta\in\mathcal X(c)\), we have \[\pi_{\theta'}(a|s)\ge e^{-\log 2}\pi_\theta(a|s)=\frac12\pi_\theta(a|s)\ge c/2.\]
    Taking the minimum over \((s,a)\) proves \(\theta'\in\mathcal X(c/2)\).
\end{proof}

The stochastic gradient uses \(\widehat A_{n,k}^g\) to select the sign-dependent clipping branch, so a sign error may select a wrong clipping side.
The following lemma shows that such disagreement can occur only outside the clipping interval and provides the bound.

\begin{lemma}
    \label{lem:app-branch-selection}
    For any \(x,y\in\mathbb R\) and \(R>0\),
    \[
        |\mathbb I_\varepsilon(x,R)-\mathbb I_\varepsilon(y,R)|
        \le\mathbb I\{R\notin[1-\varepsilon_\ell,1+\varepsilon_h]\}
        \le c_\varepsilon|\log R|,
    \]
    where \(c_\varepsilon:=\min\{\log(1+\varepsilon_h),-\log(1-\varepsilon_\ell)\}^{-1}\).
\end{lemma}

\begin{proof}
    If \(R\in[1-\varepsilon_\ell,1+\varepsilon_h]\), then we have \(\mathbb I_\varepsilon(x,R)=\mathbb I_\varepsilon(y,R)=1\) and \(|\mathbb I_\varepsilon(x,R)-\mathbb I_\varepsilon(y,R)|=0\).
    Otherwise, both indicators take values in \(\{0,1\}\) and their difference is at most \(1\).
    This proves the first inequality.

    For the second inequality, consider the two possible sides of the clipping interval.
    If \(R>1+\varepsilon_h\),
    \begin{align*}
        |\log R|
        =\log R
        \ge\log(1+\varepsilon_h).
    \end{align*}
    If \(R<1-\varepsilon_\ell\),
    \begin{align*}
        |\log R|
        =-\log R
        \ge-\log(1-\varepsilon_\ell).
    \end{align*}
    In either case, 
    \[|\log R|\ge\min\{\log(1+\varepsilon_h),-\log(1-\varepsilon_\ell)\}=c_\varepsilon^{-1},\]
    which implies \(\mathbb I\{R\notin[1-\varepsilon_\ell,1+\varepsilon_h]\}\le c_\varepsilon|\log R|\).
\end{proof}

The following standard vector bound follows by applying the scalar Hoeffding inequality coordinatewise and taking a union bound \citep{hoeffding1963probability}.

\begin{lemma}
    \label{lem:app-vector-hoeffding}
    Let \(X_1,\ldots,X_N\in\mathbb R^d\) be independent mean zero random vectors satisfying \(\|X_i\|_\infty\le H\) almost surely.
    For every \(0<\alpha<1\), with probability at least \(1-\alpha\),
    \[
        \Bigl\|\frac1N\sum_{i=1}^NX_i\Bigr\|\le H\sqrt{\frac{2d\log(2d/\alpha)}{N}}.
    \]
\end{lemma}

\begin{proof}
    Fix a coordinate \(j\in\{1,\ldots,d\}\). Since \(\E[X_{i,j}]=0\) and \(X_{i,j}\in[-H,H]\), Hoeffding's inequality \citep{hoeffding1963probability} gives, for every \(t>0\),
    \[
        \Prob\Bigl(\Bigl|\frac1N\sum_{i=1}^NX_{i,j}\Bigr|>t\Bigr)
        \le 2\exp\Bigl(-\frac{Nt^2}{2H^2}\Bigr).
    \]
    Setting \(t_\alpha:=H\sqrt{2\log(2d/\alpha)/N}\) yields \(\Prob(|\frac1N\sum_{i=1}^NX_{i,j}|>t_\alpha)\le 2\exp(-\log(2d/\alpha))=\alpha/d\).
    A union bound over \(1\le j\le d\) then gives
    \[
        \Prob \Bigl(\Bigl\|\frac1N\sum_{i=1}^NX_i\Bigr\|_\infty>t_\alpha\Bigr)
        \le\sum_{j=1}^d\Prob \Bigl(\Bigl|\frac1N\sum_{i=1}^NX_{i,j}\Bigr|>t_\alpha\Bigr)
        \le\alpha.
    \]
    On the complementary event, using \(\|x\|\le\sqrt d\|x\|_\infty\) gives \begin{align*}
        \Bigl\|\frac1N\sum_{i=1}^NX_i\Bigr\|
        & \le\sqrt d\,t_\alpha =H\sqrt{\frac{2d\log(2d/\alpha)}{N}}.
    \end{align*}
    
\end{proof}

\begin{lemma}
	\label{lem:app-vector-martingale}
	Let \(\{\mathcal F_k\}_{k=0}^K\) be a filtration, and suppose \(\zeta_k\in\mathbb R^d\) is \(\mathcal F_{k+1}\)-measurable.
	Let \(\eta_0,\ldots,\eta_{K-1}\) be deterministic weights, and suppose fixed scalars \(\sigma_k\ge 0\) satisfy
	\[
		\E[\exp(s\zeta_{k,j})|\mathcal F_k]\le\exp(s^2\sigma_k^2/2)
	\]
	for every coordinate \(j\in\{1,\ldots,d\}\), \(s\in\mathbb R\), and \(0\le k<K\).
	Then, for every \(\alpha\in(0,1)\), with probability at least \(1-\alpha\),
	\[
		\max_{0\le m\le K}\Bigl\|\sum_{k=0}^{m-1}\eta_k\zeta_k\Bigr\|\le\sqrt{2d\log(2d/\alpha)\sum_{k=0}^{K-1}\eta_k^2\sigma_k^2}.
	\]
	The same bound holds when each \(\zeta_k\) is multiplied by any \(\mathcal F_k\)-measurable indicator.
\end{lemma}

\begin{proof}
	Fix a coordinate \(j\) and a scalar \(s\in\mathbb R\). For \(0\le m\le K\), define
	\[
		M_{m,j}(s)
		:=\exp \Bigl(
		s\sum_{k=0}^{m-1}\eta_k\zeta_{k,j}
		-\frac{s^2}{2}\sum_{k=0}^{m-1}\eta_k^2\sigma_k^2
		\Bigr).
	\]
	By the conditional moment assumption,
	\[
		\E[M_{m+1,j}(s)|\mathcal F_m]
		=M_{m,j}(s)\E \Bigl[\exp \Bigl(s\eta_m\zeta_{m,j}-\frac{s^2\eta_m^2\sigma_m^2}{2}\Bigr)\Big|\mathcal F_m\Bigr]
		\le M_{m,j}(s).
	\]
	Thus \(\{M_{m,j}(s)\}_{m=0}^K\) is a nonnegative supermartingale with \(M_{0,j}(s)=1\).
	For any \(x>0\) and \(s>0\), the event \(\max_{0\le m\le K}\sum_{k=0}^{m-1}\eta_k\zeta_{k,j}\ge x\) implies \(\max_{0\le m\le K}M_{m,j}(s)\ge\exp(sx-\frac{s^2}{2}\sum_{k=0}^{K-1}\eta_k^2\sigma_k^2)\).
	Applying the maximal inequality for nonnegative supermartingales \citep{howard2020timeuniform} gives
	\[
		\Prob \Bigl(\max_{0\le m\le K}\sum_{k=0}^{m-1}\eta_k\zeta_{k,j}\ge x\Bigr)
		\le\exp \Bigl(-sx+\frac{s^2}{2}\sum_{k=0}^{K-1}\eta_k^2\sigma_k^2\Bigr).
	\]
	If \(\sum_{k=0}^{K-1}\eta_k^2\sigma_k^2=0\), the conditional moment assumption implies \(\eta_k\zeta_k=0\) almost surely for every \(k\), so the claim is immediate.
	Assuming \(\sum_{k=0}^{K-1}\eta_k^2\sigma_k^2>0\), minimizing the right-hand side at \(s=x/\sum_{k=0}^{K-1}\eta_k^2\sigma_k^2\) yields \(\Prob(\max_{0\le m\le K}\sum_{k=0}^{m-1}\eta_k\zeta_{k,j}\ge x)\le\exp(-x^2/(2\sum_{k=0}^{K-1}\eta_k^2\sigma_k^2))\).
	Applying the same argument to \(-\zeta_{k,j}\) gives
	\[
		\Prob \Bigl(\max_{0\le m\le K}\Bigl|\sum_{k=0}^{m-1}\eta_k\zeta_{k,j}\Bigr|\ge x\Bigr)
		\le 2\exp \Bigl(-\frac{x^2}{2\sum_{k=0}^{K-1}\eta_k^2\sigma_k^2}\Bigr).
	\]
	Setting \(x=\sqrt{2\log(2d/\alpha)\sum_{k=0}^{K-1}\eta_k^2\sigma_k^2}\) makes the right-hand side equal to \(\alpha/d\).
	A union bound over \(1\le j\le d\) together with \(\|v\|\le\sqrt d\|v\|_\infty\) shows that, with probability at least \(1-\alpha\),
	\[
		\max_{0\le m\le K}\Bigl\|\sum_{k=0}^{m-1}\eta_k\zeta_k\Bigr\|
		\le\sqrt d\max_{\substack{0\le m\le K\\1\le j\le d}}
		\Bigl|\sum_{k=0}^{m-1}\eta_k\zeta_{k,j}\Bigr|
		\le\sqrt{2d\log(2d/\alpha)\sum_{k=0}^{K-1}\eta_k^2\sigma_k^2}.
	\]
	Finally, if \(I_k\) is an \(\mathcal F_k\)-measurable indicator, then
	\[
		\E[\exp(sI_k\zeta_{k,j})|\mathcal F_k]
		=\mathbb I\{I_k=0\}+\mathbb I\{I_k=1\}\E[\exp(s\zeta_{k,j})|\mathcal F_k]
		\le\exp(s^2\sigma_k^2/2),
	\]
	so the same proof applies to the predictably stopped increments.
\end{proof}

\begin{lemma}
    \label{lem:app-without-replacement}
    Let \(x_1,\ldots,x_N\in\mathbb R^d\) satisfy \(\sum_{i=1}^Nx_i=0\) and \(\|x_i\|_\infty\le H\).
    If \(\sigma\) is a uniform random permutation of \(\{1,\ldots,N\}\), then for every \(\alpha\in(0,1)\), with probability at least \(1-\alpha\),
    \[
        \max_{0\le m\le N}\Bigl\|\sum_{i=1}^mx_{\sigma(i)}\Bigr\|\le H\sqrt{2Nd\log(2dN/\alpha)}.
    \]
\end{lemma}

\begin{proof}
    Fix a coordinate \(j\) and a partial sum length \(m\in\{1,\ldots,N\}\).
    Let \(Y_1,\ldots,Y_m\) be sampled independently and uniformly with replacement from the finite population \(\{x_{1,j},\ldots,x_{N,j}\}\).
    Since \(\sum_{i=1}^Nx_{i,j}=0\), each \(Y_i\) has mean zero and takes values in \([-H,H]\).
    For every \(\lambda\in\mathbb R\), Hoeffding's comparison theorem \citep[Theorem~4]{hoeffding1963probability} gives
    \begin{align*}
        \E\exp \Bigl(\lambda\sum_{i=1}^mx_{\sigma(i),j}\Bigr)
        & \le\E\exp \Bigl(\lambda\sum_{i=1}^mY_i\Bigr).
    \end{align*}
    Hoeffding's lemma and independence give
    \begin{align*}
        \E\exp \Bigl(\lambda\sum_{i=1}^mY_i\Bigr)
        & =\prod_{i=1}^m\E[e^{\lambda Y_i}]  \le\exp \Bigl(\frac{\lambda^2mH^2}{2}\Bigr)  \le\exp \Bigl(\frac{\lambda^2NH^2}{2}\Bigr).
    \end{align*}
    For every \(t>0\), the Chernoff bound applied to either sign yields
    \begin{align*}
        \Prob \Bigl(\Bigl|\sum_{i=1}^mx_{\sigma(i),j}\Bigr|>t\Bigr)
        & \le2\exp \Bigl(-\frac{t^2}{2NH^2}\Bigr).
    \end{align*}
    Set \(t_\alpha:=H\sqrt{2N\log(2dN/\alpha)}\).
    Then
    \begin{align*}
        \Prob \Bigl(\Bigl|\sum_{i=1}^mx_{\sigma(i),j}\Bigr|>t_\alpha\Bigr)
        & \le2\exp \Bigl(-\log\frac{2dN}{\alpha}\Bigr)  =\frac{\alpha}{dN}.
    \end{align*}
    A union bound over \(1\le j\le d\) and \(1\le m\le N\) shows that, with probability at least \(1-\alpha\),
    \begin{align*}
        \max_{0\le m\le N}\Bigl\|\sum_{i=1}^mx_{\sigma(i)}\Bigr\|
        & \le\sqrt d\max_{\substack{0\le m\le N\\1\le j\le d}}
        \Bigl|\sum_{i=1}^mx_{\sigma(i),j}\Bigr|  \le H\sqrt{2Nd\log(2dN/\alpha)}.
    \end{align*}
\end{proof}

\begin{lemma}
    \label{lem:app-stopped-union}
    Let \(\mathcal E_1,\ldots,\mathcal E_T\) be events, let \(\mathcal G_0\) denote the sure event, and define \(\mathcal G_n:=\bigcap_{j=1}^n\mathcal E_j\).
    Suppose that \(\mathcal G_{n-1}\in\mathcal H_n\) and \(\Prob(\mathcal E_n^c|\mathcal H_n)\le\alpha_n\) on \(\mathcal G_{n-1}\), where \(\alpha_n\ge 0\).
    Then
    \[
        \Prob(\mathcal G_T)\ge 1-\sum_{n=1}^T\alpha_n.
    \]
\end{lemma}

\begin{proof}
    Define the disjoint first-failure events \(\mathcal F_n:=\mathcal G_{n-1}\cap\mathcal E_n^c\) for \(1\le n\le T\), so that \(\mathcal G_T^c=\bigcup_{n=1}^T\mathcal F_n\).
    Since \(\mathcal G_{n-1}\in\mathcal H_n\), the tower property gives
    \[
        \Prob(\mathcal F_n)
        =\E\bigl[\mathbb I\{\mathcal G_{n-1}\}\mathbb I\{\mathcal E_n^c\}\bigr]
        =\E\bigl[\mathbb I\{\mathcal G_{n-1}\}\Prob(\mathcal E_n^c|\mathcal H_n)\bigr]
        \le\alpha_n\Prob(\mathcal G_{n-1})
        \le\alpha_n.
    \]
    Summing over \(n=1,\ldots,T\) yields \(\Prob(\mathcal G_T^c)=\sum_{n=1}^T\Prob(\mathcal F_n)\le\sum_{n=1}^T\alpha_n\), which proves the claim.
\end{proof}

\section{Forward KL Geometry Proofs}
\label{app-fkl-geometry-proof}

This section proves the geometric statements summarized in Section~\ref{subsec:deterministic-geometry}.
The main results in this section were established by \citet{liu2025non} and are included here for completeness.
In the rest part, we define
\begin{align*}
    \widetilde r_\lambda^\pi(s,a)  := r(s,a)-\lambda D_F^\pi(s), \quad 
    \widetilde A_\lambda^\pi(s,a)  := \widetilde Q_\lambda^\pi(s,a)-\widetilde V_\lambda^\pi(s),
\end{align*}
where \(\widetilde Q_\lambda^\pi\) and \(\widetilde V_\lambda^\pi\) are the action value and value functions induced by \(\widetilde r_\lambda^\pi\) and \(\pi\) is a fixed policy.

\subsection{Proof of Proposition~\ref{prop:fkl-optimum-exists}}
\label{app-fkl-optimum-existence}

\begin{proof}
    Let \(\mathcal P\) be the Cartesian product of the statewise policy simplices.
    Since \(d_u^\pi(s)\ge(1-\gamma)u(s)\ge(1-\gamma)c_u\) and \(D_F^\pi\ge 0\), we have
    \[
        \E_{u,\pi}\Bigl[\sum_{t\ge 0}\gamma^t D_F^\pi(s_t)\Bigr]
        =\frac{1}{1-\gamma}\sum_{s'} d_u^\pi(s')D_F^\pi(s')
        \ge c_u D_F^\pi(s)
    \]
    for every \(s\in\mathcal S\). Using \(|r(s,a)|\le\bar r\), it follows that
    \begin{equation}
        \widetilde V_\lambda^\pi(u) \le \frac{\bar r}{1-\gamma}-\lambda c_u D_F^\pi(s). \label{eq:app-optimum-barrier-new}
    \end{equation}
    Set the finite baseline \(V^0:=\widetilde V_\lambda^{\pi_{\rm ref}}(u)\), and take a maximizing sequence of policies with objective value at least \(V^0-1\).
    By \eqref{eq:app-optimum-barrier-new}, \(D_F^\pi(s)\) is uniformly bounded along this sequence.
    Moreover, since \(\sum_{a'}q_s(a')\log q_s(a')\ge-\log|\mathcal A|\) and \(-q_s(a')\log\pi(a'|s)\ge 0\) for all \(a'\), we have
    \[
        D_F^\pi(s)
        =\sum_{a'}q_s(a')\log q_s(a')-\sum_{a'}q_s(a')\log\pi(a'|s)
        \ge -\log|\mathcal A|-c_{\rm ref}\log\pi(a|s)
    \]
    for every \((s,a)\).
    Hence every policy in the maximizing sequence satisfies a uniform lower bound \(\pi(a|s)\ge c>0\), and the sequence stays inside the compact set \(\mathcal P_c:=\{\pi\in\mathcal P | \min_{s,a}\pi(a|s)\ge c\}\).

    On \(\mathcal P_c\), the transition matrix, discounted occupancy, forward KL penalty, and objective are all continuous.
    A convergent subsequence therefore attains the supremum at an interior policy \(\pi^\star\in\mathcal P_c\), which is represented by the finite softmax parameter \(\theta_{s,a}^\star=\log\pi^\star(a|s)\).
\end{proof}

\subsection{Proof of Theorem~\ref{thm:fkl-policy-gradient-geometry}}

\begin{proof}
    Write \(p_s:=\pi_\theta(\cdot|s)\) and recall \(q_s=\pi_{\rm ref}(\cdot|s)\).
    Let \(\widetilde V_\theta(s)\) and \(\widetilde Q_\theta(s,a)\) denote the value and \(Q\)-functions for the one-step reward \(\widetilde r_\lambda^{\pi_\theta}(s,a)\).
    Differentiating the Bellman equation gives
    \begin{equation}
        \nabla_\theta\widetilde V_\theta(s)
        =\sum_a\nabla_\theta p_s(a)\widetilde Q_\theta(s,a)
        -\lambda\nabla_\theta D_F^{\pi_\theta}(s)
        +\gamma\sum_{a,s'}p_s(a)P(s'|s,a)\nabla_\theta\widetilde V_\theta(s').
        \label{eq:app-bellman-gradient-new}
    \end{equation}
    Unrolling \eqref{eq:app-bellman-gradient-new} along the discounted occupancy yields
    \begin{equation}
        \nabla\widetilde V(\theta)
        =\frac{1}{1-\gamma}\sum_s d_u^{\pi_\theta}(s)
        \Bigl[\sum_a\nabla p_s(a)\widetilde Q_\theta(s,a)-\lambda\nabla D_F^{\pi_\theta}(s)\Bigr].
        \label{eq:app-unrolled-gradient-new}
    \end{equation}
    Because \(\sum_a\nabla p_s(a)=0\), we may replace \(\widetilde Q_\theta\) by \(\widetilde A_\lambda^{\pi_\theta}\).
    Furthermore,
    \[
        -\nabla D_F^{\pi_\theta}(s)
        =\sum_a q_s(a)\nabla\log p_s(a)
        =\sum_a p_s(a)\frac{q_s(a)}{p_s(a)}\nabla\log p_s(a).
    \]
    Substituting these identities into \eqref{eq:app-unrolled-gradient-new} and using \(\nabla p_s(a)=p_s(a)\psi_\theta(s,a)\) proves \eqref{eq:main-pg-identity}.

    Next, fix \(c>0\). On \(\mathcal X(c)\), we have
    \[
        0\le D_F^{\pi_\theta}(s)\le\log(1/c),
        \qquad
        0\le \frac{q_s(a)}{p_s(a)}\le\frac{1}{c}.
    \]
    The regularized reward, value functions, advantages, and the factor multiplying \(\psi_\theta(s,a)\) in \eqref{eq:main-pg-identity} are uniformly bounded.
    Together with \(\|\psi_\theta(s,a)\|\le\sqrt 2\), this gives a finite bound \(\|\nabla\widetilde V(\theta)\|\le G(c)\).
    For local smoothness, note that
    \[
        D_F^{\pi_\theta}(s)
        =\sum_a q_s(a)\log q_s(a)-\sum_a q_s(a)\theta_{s,a}+\log\sum_a e^{\theta_{s,a}},
    \]
    whose gradient and Hessian with respect to \(\theta_s\) are \(p_s-q_s\) and \(\mathbf H_s:=\operatorname{diag}(p_s)-p_s p_s^\top\).
    On a sufficiently small ball around any point in \(\mathcal X(c)\), all action probabilities remain at least \(c/2\) and the softmax derivatives are uniformly bounded.
    Let \(\mathbf P_\theta\) be the transition matrix induced by \(\pi_\theta\), \(\mathbf I\) the identity matrix, \(\widetilde{\mathbf V}_\theta:=(\widetilde V_\theta(s))_{s\in\mathcal S}\), and \(\widetilde{\mathbf r}_\theta:=(\sum_a\pi_\theta(a|s)\widetilde r_\lambda^{\pi_\theta}(s,a))_{s\in\mathcal S}\).
    Differentiating \(\widetilde{\mathbf V}_\theta=(\mathbf I-\gamma\mathbf P_\theta)^{-1}\widetilde{\mathbf r}_\theta\) twice and using \(\|(\mathbf I-\gamma\mathbf P_\theta)^{-1}\|_\infty\le(1-\gamma)^{-1}\) yields a uniform Hessian bound, and hence a finite local smoothness constant \(L(c)\).

    It remains to prove the nonuniform PL inequality \eqref{eq:main-nonuniform-pl}.
    For policies \(\pi\) and \(\pi'\), define
    \[
        F_s^\pi(p) := p^\top\widetilde Q_\lambda^\pi(s,\cdot)-\lambda D_{\rm KL}(q_s\|p).
    \]
    Applying the standard performance-difference lemma to the frozen reward \(\widetilde r_\lambda^\pi\) and adjusting the statewise KL penalty gives
    \begin{equation}
        \widetilde V_\lambda^{\pi'}(u)-\widetilde V_\lambda^\pi(u)
        =\frac{1}{1-\gamma}\sum_s d_u^{\pi'}(s)\bigl[F_s^\pi(\pi'(\cdot|s))-F_s^\pi(\pi(\cdot|s))\bigr].
        \label{eq:app-regularized-pd-new}
    \end{equation}
    Set \(\pi=\pi_\theta\), let \(\mathcal T:=\mathbf 1^\perp\) be the simplex tangent space, and define \(z_s:=\operatorname{Proj}_{\mathcal T}\nabla F_s^{\pi_\theta}(p_s)\).
    Since
    \[
        \nabla^2 F_s^{\pi_\theta}(p)
        =-\lambda\operatorname{diag}\Bigl(\Bigl(\frac{q_s(a)}{p(a)^2}\Bigr)_{a\in\mathcal A}\Bigr)
        \preceq -\lambda c_{\rm ref}\mathbf I
    \]
    on \(\mathcal T\), strong concavity gives
    \begin{equation}
        \max_{p\in\mathcal P_{\mathcal A}} F_s^{\pi_\theta}(p)-F_s^{\pi_\theta}(p_s)
        \le \frac{\|z_s\|^2}{2\lambda c_{\rm ref}}.
        \label{eq:app-state-gap-new}
    \end{equation}
    Combining \eqref{eq:app-regularized-pd-new} with \(\pi'=\pi^\star\) and \eqref{eq:app-state-gap-new} yields
    \begin{equation}
        \Delta(\theta)
        \le \frac{\|d_u^{\pi^\star}/d_u^{\pi_\theta}\|_\infty}{2\lambda c_{\rm ref}(1-\gamma)}
        \sum_s d_u^{\pi_\theta}(s)\|z_s\|^2.
        \label{eq:app-gap-projected-new}
    \end{equation}
    On the other hand, the state block of the policy gradient satisfies
    \begin{equation}
        \nabla_{\theta_s}\widetilde V(\theta)
        =\frac{d_u^{\pi_\theta}(s)}{1-\gamma}\mathbf H_s z_s.
        \label{eq:app-gradient-block-new}
    \end{equation}
    Because \(\|\mathbf H_s v\|\ge(\min_a p_s(a))\|v\|\) for every \(v\in\mathcal T\), setting \(c_\theta:=\min_{s,a}\pi_\theta(a|s)\) and using \(d_u^{\pi_\theta}(s)\ge(1-\gamma)c_u\) together with \eqref{eq:app-gap-projected-new} gives
    \[
        \|\nabla\widetilde V(\theta)\|^2
        \ge \frac{c_\theta^2}{(1-\gamma)^2}\sum_s d_u^{\pi_\theta}(s)^2\|z_s\|^2
        \ge 2\lambda c_u c_{\rm ref} c_\theta^2 \|d_u^{\pi^\star}/d_u^{\pi_\theta}\|_\infty^{-1}\Delta(\theta).
    \]
    Finally, using \(\|d_u^{\pi^\star}/d_u^{\pi_\theta}\|_\infty \le (1-\gamma)^{-1}\|d_u^{\pi^\star}/u\|_\infty\) yields \eqref{eq:main-nonuniform-pl}.
\end{proof}

\subsection{Proof of Corollary~\ref{cor:fkl-superlevel-regularity}}
\label{app-fkl-superlevel-proof}

\begin{proof}
    Set \(\underline V_\delta:=\widetilde V(\theta_1)-\delta\) and
    \begin{equation}
        \bar D_\delta := \frac{\bar r/(1-\gamma)-\underline V_\delta}{\lambda c_u}.
        \label{eq:app-superlevel-kl-constant}
    \end{equation}
    For every \(\theta\in\mathcal R_\delta\), nonnegativity of forward KL and bounded rewards imply
    \[
        \lambda\E_{u,\pi_\theta}\Bigl[\sum_{t\ge 0}\gamma^t D_F^{\pi_\theta}(s_t)\Bigr]
        \le \frac{\bar r}{1-\gamma}-\underline V_\delta.
    \]
    By the occupancy lower bound \(d_u^{\pi_\theta}(s)\ge(1-\gamma)c_u\), we have \(D_F^{\pi_\theta}(s)\le\bar D_\delta\) for each state \(s\).
    As in the proof of Proposition~\ref{prop:fkl-optimum-exists}, every action satisfies \(\bar D_\delta\ge-\log|\mathcal A|-c_{\rm ref}\log\pi_\theta(a|s)\), giving \(\pi_\theta(a|s)\ge\underline p_\delta\) with
    \begin{equation}
        \underline p_\delta := \exp\Bigl(-\frac{\bar D_\delta+\log|\mathcal A|}{c_{\rm ref}}\Bigr)>0.
        \label{eq:app-superlevel-probability}
    \end{equation}

    With \(\bar r_\delta:=\bar r+\lambda\bar D_\delta\), the one-step regularized reward is bounded by \(\bar r_\delta\), and every regularized advantage is bounded by \(\bar A_\delta:=2\bar r_\delta/(1-\gamma)\).
    Theorem~\ref{thm:fkl-policy-gradient-geometry} yields \(G_\delta:=G(\underline p_\delta)\), and substituting \(\min_{s,a}\pi_\theta(a|s)\ge\underline p_\delta\) into \eqref{eq:main-nonuniform-pl} gives the local PL inequality with \(\mu_\delta\) in \eqref{eq:superlevel-pl-constant}.
    Moreover, by Lemma~\ref{lem:app-softmax-ratio},
    \[
        \Bigl|\log\frac{\pi_{\theta'}(a|s)}{\pi_\theta(a|s)}\Bigr|\le\sqrt 2\|\theta'-\theta\|.
    \]
    Taking \(\rho_\delta:=(\log 2)/\sqrt2\) ensures that all action probabilities remain at least \(\underline p_\delta/2\) whenever \(\|\theta'-\theta\|\leq\rho_\delta\).
Theorem~\ref{thm:fkl-policy-gradient-geometry} therefore allows us to take \(L_\delta:=L(\underline p_\delta/2)\).

    To obtain an explicit smoothness bound, fix \(\theta\in\mathcal R_\delta\) and \(\theta'\in\mathcal B(\theta,\rho_\delta)\).
    By Lemma~\ref{lem:app-softmax-ratio}, we have
    \[
        D_F^{\pi_{\theta'}}(s)\le\bar D_\delta+\log 2,
        \qquad
        \|\widetilde{\mathbf r}_{\theta'}\|_\infty\le\bar r+\lambda(\bar D_\delta+\log 2).
    \]
    Along \(\theta_t:=\theta'+tv\) with \(\|v\|=1\), write \(p_s:=\pi_{\theta_t}(\cdot|s)\), \(\mathbf P_t:=\mathbf P_{\theta_t}\), \(\widetilde{\mathbf r}_t:=\widetilde{\mathbf r}_{\theta_t}\), and \(\widetilde{\mathbf V}_t:=\widetilde{\mathbf V}_{\theta_t}\).
    The softmax derivative formulas and \(\|\mathbf H_s\|_{\rm op}\le 1/2\) yield
    \[
        \|\dot{\mathbf P}_t\|_\infty\le\frac{1}{\sqrt 2},
        \qquad
        \|\ddot{\mathbf P}_t\|_\infty\le 1.
    \]
    Using \(\nabla_{\theta_s}D_F^{\pi_{\theta_t}}(s)=p_s-q_s\) (with \(\|p_s-q_s\|\le\sqrt 2\)) and \(\nabla_{\theta_s}^2 D_F^{\pi_{\theta_t}}(s)=\mathbf H_s\), we similarly obtain
    \[
        \|\dot{\widetilde{\mathbf r}}_t\|_\infty\le\frac{\bar r}{\sqrt 2}+\sqrt 2\,\lambda,
        \qquad
        \|\ddot{\widetilde{\mathbf r}}_t\|_\infty\le\bar r+\frac{\lambda}{2}.
    \]
    Differentiating the Bellman equation \((\mathbf I-\gamma\mathbf P_t)\widetilde{\mathbf V}_t=\widetilde{\mathbf r}_t\) twice gives
    \begin{align*}
        (\mathbf I-\gamma\mathbf P_t)\dot{\widetilde{\mathbf V}}_t
        & = \dot{\widetilde{\mathbf r}}_t+\gamma\dot{\mathbf P}_t\widetilde{\mathbf V}_t, \\
        (\mathbf I-\gamma\mathbf P_t)\ddot{\widetilde{\mathbf V}}_t
        & = \ddot{\widetilde{\mathbf r}}_t+\gamma\ddot{\mathbf P}_t\widetilde{\mathbf V}_t+2\gamma\dot{\mathbf P}_t\dot{\widetilde{\mathbf V}}_t.
    \end{align*}
    Applying \(\|(\mathbf I-\gamma\mathbf P_t)^{-1}\|_\infty\le(1-\gamma)^{-1}\) at \(t=0\), together with \(\|\widetilde{\mathbf V}_0\|_\infty\le\|\widetilde{\mathbf r}_0\|_\infty/(1-\gamma)\), yields
    \begin{align*}
        \|\ddot{\widetilde{\mathbf V}}_0\|_\infty
        & \le \frac{\bar r+\lambda/2}{1-\gamma}
        +\frac{\bar r+2\lambda}{(1-\gamma)^2}
        +\frac{2[\bar r+\lambda(\bar D_\delta+\log 2)]}{(1-\gamma)^3} \\
        & \le \frac{4[\bar r+\lambda(\bar D_\delta+1+\log 2)]}{(1-\gamma)^3}.
    \end{align*}
    Since \(|v^\top\nabla^2\widetilde V(\theta')v|=|u^\top\ddot{\widetilde{\mathbf V}}_0|\le\|\ddot{\widetilde{\mathbf V}}_0\|_\infty\), this bounds \(L_\delta\) without inverse dependence on \(\underline p_\delta\).
\end{proof}

\section{Proof of the Unified Outer Iteration Framework}
\label{app:unified-framework-proof}
\subsection{Proof of Lemma~\ref{lem:unified-outer-progress}}

\begin{proof}
    Fix an outer iteration \(n\) with \(\bar\theta_n\in\mathcal R_\delta\), and work on \(\mathcal E_n\).
    For \(0\le m\le\bar\kappa_n\), set \(x_{n,m}:=\theta_{n,m}-\bar\theta_n\) and \(y_{n,m}:=\sum_{k=0}^{m-1}\eta_{n,k}w_{n,k}\), and define
    \[
        X_n:=\max_{0\le m\le\bar\kappa_n}\|x_{n,m}\|.
    \]
    Every increment entering \(x_{n,m}\) occurs before the local exit.
    By \eqref{eq:unified-decomposition}, we obtain
    \begin{align*}
        x_{n,m}
        =\sum_{k=0}^{m-1}\eta_{n,k}\widehat g_{n,k}
        =\Bigl(\sum_{k=0}^{m-1}\eta_{n,k}\Bigr)\bar g_n
        +\sum_{k=0}^{m-1}\eta_{n,k}b_{n,k}
        +y_{n,m}.
    \end{align*}
    Using the bound on \(\|b_{n,k}\|\) in \eqref{eq:unified-decomposition}, the nonnegativity of \(\eta_{n,k}\), and \(\|y_{n,m}\|\le\mathsf U_n\le\bar U_n\) on \(\mathcal E_n\) yields
    \begin{align*}
        \|x_{n,m}\|
        & \le\Bigl(\sum_{k=0}^{m-1}\eta_{n,k}\Bigr)\|\bar g_n\|
        +\sum_{k=0}^{m-1}\eta_{n,k}\|b_{n,k}\|
        +\|y_{n,m}\| \\
        & \le S_n\|\bar g_n\|
        +\Lambda_\delta\sum_{k=0}^{m-1}\eta_{n,k}\|x_{n,k}\|
        +S_na_n+\|y_{n,m}\| \\
        & \le S_n(\|\bar g_n\|+a_n)
        +\Lambda_\delta S_nX_n+\bar U_n.
    \end{align*}
    Taking the maximum over \(0\le m\le\bar\kappa_n\) gives
    \begin{equation}
        X_n\le S_n(\|\bar g_n\|+a_n)+\Lambda_\delta S_nX_n+\bar U_n. \label{eq:app-stopped-displacement-new}
    \end{equation}

    By the choice \(S_\delta^\circ=[4(L_\delta+2\Lambda_\delta+1)]^{-1}\), the condition \(S_n\le S_\delta^\circ\) implies \(S_n\le 1/4\le 1\) and \(\Lambda_\delta S_n\le 1/8\le 1/2\).
    Rearranging \eqref{eq:app-stopped-displacement-new} gives
    \begin{equation}
        X_n
        \le\frac{S_n(\|\bar g_n\|+a_n)+\bar U_n}{1-\Lambda_\delta S_n}
        \le 2\bigl(S_n(\|\bar g_n\|+a_n)+\bar U_n\bigr). \label{eq:app-displacement-new}
    \end{equation}
    Since \(\|\bar g_n\|\le G_\delta\), condition \eqref{eq:unified-local-conditions} yields
    \[
        X_n\le 2\bigl(S_n(G_\delta+a_n)+\bar U_n\bigr)\le\rho_\delta.
    \]
    Any early exit would force \(X_n>\rho_\delta\); therefore, every inner iterate remains in \(\mathcal B(\bar\theta_n,\rho_\delta)\), giving \(\kappa_n=K_n+1\) and \(\mathsf V_n\le\bar V_n\) on \(\mathcal E_n\).

    We next bound the outer-iteration progress at the endpoint.
    Define \(U_n:=\sum_{k=0}^{K_n-1}\eta_{n,k}b_{n,k}\) and \(v_n:=U_n+y_{n,K_n}\).
    Without stopping, the outer update satisfies
    \begin{equation}
        \theta_{n+1,0}-\bar\theta_n = S_n\bar g_n+v_n, \qquad \|y_{n,K_n}\|=\mathsf V_n\le\bar V_n. \label{eq:app-endpoint-new}
    \end{equation}
    Combining \eqref{eq:unified-decomposition}, \eqref{eq:app-displacement-new}, and \(S_n\le 1\) gives
    \begin{align*}
        \|U_n\|
        & \le\sum_{k=0}^{K_n-1}\eta_{n,k}\bigl(\Lambda_\delta\|\theta_{n,k}-\bar\theta_n\|+a_n\bigr) \\
        & \le\Lambda_\delta S_nX_n+S_na_n \\
        & \le 2\Lambda_\delta S_n\bigl(S_n(\|\bar g_n\|+a_n)+\bar U_n\bigr)+S_na_n \\
        & \le (2\Lambda_\delta+1)\bigl(S_n^2\|\bar g_n\|+S_na_n+S_n\bar U_n\bigr).
    \end{align*}
    Adding \(\|y_{n,K_n}\|\le\bar V_n\) yields
    \begin{equation}
        \|v_n\|
        \le\|U_n\|+\|y_{n,K_n}\|
        \le(2\Lambda_\delta+1)\bigl(S_n^2\|\bar g_n\|+S_na_n+S_n\bar U_n+\bar V_n\bigr). \label{eq:app-total-residual-new}
    \end{equation}

    Because the segment from \(\bar\theta_n\) to \(\theta_{n+1,0}\) lies in \(\mathcal B(\bar\theta_n,\rho_\delta)\), local \(L_\delta\)-smoothness together with \eqref{eq:app-endpoint-new} and \(\|x+y\|^2\le 2\|x\|^2+2\|y\|^2\) gives
    \begin{align}
        \widetilde V(\theta_{n+1,0})-\widetilde V(\bar\theta_n)
        & \ge\bigl\langle\bar g_n,S_n\bar g_n+v_n\bigr\rangle
        -\frac{L_\delta}{2}\|S_n\bar g_n+v_n\|^2 \notag \\
        & \ge S_n\|\bar g_n\|^2-\|\bar g_n\|\|v_n\|
        -L_\delta S_n^2\|\bar g_n\|^2-L_\delta\|v_n\|^2. \label{eq:app-smooth-progress-new}
    \end{align}
    Applying \((z_1+z_2+z_3+z_4)^2\le 4\sum_{i=1}^4 z_i^2\) and \(S_n\le 1\) to \eqref{eq:app-total-residual-new} yields
    \begin{align*}
        \|v_n\|^2
        & \le 4(2\Lambda_\delta+1)^2\bigl(S_n^4\|\bar g_n\|^2+S_n^2a_n^2+S_n^2\bar U_n^2+\bar V_n^2\bigr) \\
        & \le 4(2\Lambda_\delta+1)^2\Bigl(S_n^4\|\bar g_n\|^2+S_na_n^2+S_n\bar U_n^2+\frac{\bar V_n^2}{S_n}\Bigr).
    \end{align*}
    Similarly, applying Young's inequality \(xy\le x^2/16+4y^2\) to the last three terms of \(\|\bar g_n\|\|v_n\|\) gives
    \begin{align*}
        \|\bar g_n\|\|v_n\|
        & \le(2\Lambda_\delta+1)\bigl(S_n^2\|\bar g_n\|^2+S_n\|\bar g_n\|a_n+S_n\|\bar g_n\|\bar U_n+\|\bar g_n\|\bar V_n\bigr) \\
        & \le\Bigl((2\Lambda_\delta+1)S_n^2+\frac{3S_n}{16}\Bigr)\|\bar g_n\|^2
        +4(2\Lambda_\delta+1)^2\Bigl(S_na_n^2+S_n\bar U_n^2+\frac{\bar V_n^2}{S_n}\Bigr).
    \end{align*}
    Substituting the preceding two displays into \eqref{eq:app-smooth-progress-new} and recalling \(C_\delta=4(2\Lambda_\delta+1)^2(1+L_\delta)\), we obtain
    \begin{align*}
        \widetilde V(\theta_{n+1,0})-\widetilde V(\bar\theta_n)
        & \ge S_n\Bigl[\frac{13}{16}-(L_\delta+2\Lambda_\delta+1)S_n-4L_\delta(2\Lambda_\delta+1)^2S_n^3\Bigr]\|\bar g_n\|^2 - W_n.
    \end{align*}
    Since \(S_n\le S_\delta^\circ=[4(L_\delta+2\Lambda_\delta+1)]^{-1}\), we have \((L_\delta+2\Lambda_\delta+1)S_n\le 1/4\) and
    \[
        4L_\delta(2\Lambda_\delta+1)^2S_n^3
        \le 4(L_\delta+2\Lambda_\delta+1)^3S_n^3
        \le \frac{1}{16}.
    \]
    The bracketed coefficient is therefore at least \(1/4\).
    Using \(\Delta_{n+1}-\Delta_n=-(\widetilde V(\theta_{n+1,0})-\widetilde V(\bar\theta_n))\) yields \eqref{eq:unified-outer-progress}.
\end{proof}

\subsection{Proof of Theorem~\ref{thm:unified-convergence}}

\begin{proof}
    Whenever \(\bar\theta_n\in\mathcal R_\delta\), Corollary~\ref{cor:fkl-superlevel-regularity} gives \(\|\bar g_n\|^2\ge\mu_\delta\Delta_n\).
    Combining this bound with Lemma~\ref{lem:unified-outer-progress} yields
    \[
        \Delta_{n+1}
        \le\Delta_n-\frac{S_n}{4}\|\bar g_n\|^2+W_n
        \le\Bigl(1-\frac{\mu_\delta S_n}{4}\Bigr)\Delta_n+W_n
        =(1-q_n)\Delta_n+W_n,
    \]
    which is \eqref{eq:unified-pl-recursion}.
    Note that \(\bar\theta_n\in\mathcal R_\delta\) is equivalent to \(\Delta_n\le\Delta_1+\delta\).
    This bound holds trivially at \(n=1\).
    Assuming it holds at outer iteration \(n\), the conditions \(0<q_n\le 1\) and \(W_n\le q_n(\Delta_1+\delta)\) give
    \[
        \Delta_{n+1}
        \le(1-q_n)\Delta_n+W_n
        \le(1-q_n)(\Delta_1+\delta)+q_n(\Delta_1+\delta)
        =\Delta_1+\delta.
    \]
    By induction, both \(\bar\theta_n\in\mathcal R_\delta\) and \eqref{eq:unified-pl-recursion} hold on \(\mathcal G_T\) for \(1\le n\le T\).

    Suppose further that \(\max_{1\le n\le T} W_n/q_n\le\epsilon/2\) and \(\sum_{n=1}^T q_n\ge\log(2\Delta_1/\epsilon)\).
    Subtracting \(\epsilon/2\) from \eqref{eq:unified-pl-recursion} yields
    \[
        \Delta_{n+1}-\frac{\epsilon}{2}
        \le(1-q_n)\Delta_n+\frac{\epsilon q_n}{2}-\frac{\epsilon}{2}
        =(1-q_n)\Bigl(\Delta_n-\frac{\epsilon}{2}\Bigr).
    \]
    Iterating this relation and applying \(1-x\le e^{-x}\) gives
    \[
        \Delta_{T+1}-\frac{\epsilon}{2}
        \le\Bigl(\prod_{n=1}^T(1-q_n)\Bigr)\Bigl(\Delta_1-\frac{\epsilon}{2}\Bigr)
        \le\exp\Bigl(-\sum_{n=1}^T q_n\Bigr)\Delta_1
        \le\frac{\epsilon}{2},
    \]
    where \(1-x\le e^{-x}\) and \(\sum_{n=1}^Tq_n\ge\log(2\Delta_1/\epsilon)\) are used.
    Therefore \(\Delta_{T+1}\le\epsilon\).
    Because every step holds deterministically on \(\mathcal G_T\), the theorem follows.
\end{proof}

\subsection{Proof of Corollary~\ref{cor:unified-asymptotic}}

\begin{proof}
    Fix \(\epsilon>0\).
    Since \(W_n/q_n\to 0\), there exists \(n_\epsilon\ge 1\) such that \(W_n\le\epsilon q_n\) for all \(n\ge n_\epsilon\).
    For every \(n\ge n_\epsilon\), \eqref{eq:unified-pl-recursion} implies
    \[
        \Delta_{n+1}-\epsilon
        \le(1-q_n)\Delta_n+\epsilon q_n-\epsilon
        =(1-q_n)(\Delta_n-\epsilon).
    \]
    Since \(0\le 1-q_n\le 1\), taking positive parts gives \((\Delta_{n+1}-\epsilon)_+\le(1-q_n)(\Delta_n-\epsilon)_+\).
    Iterating from \(n_\epsilon\) to \(m\ge n_\epsilon\) yields
    \[
        (\Delta_{m+1}-\epsilon)_+
        \le\Bigl(\prod_{n=n_\epsilon}^m(1-q_n)\Bigr)(\Delta_{n_\epsilon}-\epsilon)_+
        \le\exp\Bigl(-\sum_{n=n_\epsilon}^m q_n\Bigr)(\Delta_{n_\epsilon}-\epsilon)_+.
    \]
    Because \(\sum_{n=1}^\infty q_n=\infty\), the right-hand side vanishes as \(m\to\infty\), giving \(\limsup_{n\to\infty}\Delta_n\le\epsilon\).
    Letting \(\epsilon\downarrow 0\) proves \(\Delta_n\to 0\).

    Moreover, by \eqref{eq:unified-error-budget} and \(q_n=\mu_\delta S_n/4\),
    \[
        \frac{W_n}{q_n}
        =\frac{4C_\delta}{\mu_\delta}\Bigl[a_n^2+\bar U_n^2+\Bigl(\frac{\bar V_n}{S_n}\Bigr)^2\Bigr].
    \]
    Thus \(a_n\to 0\), \(\bar U_n\to 0\), and \(\bar V_n/S_n\to 0\) imply \(W_n/q_n\to 0\), while \(\sum_n S_n=\infty\) implies \(\sum_n q_n=\infty\), verifying the assumptions of the corollary.
\end{proof}

\subsection{Finite horizon convergence rate to stationarity}

We can also establish a finite-horizon stationarity guarantee when the objective does not satisfy a PL inequality.

\begin{corollary}
    \label{cor:unified-stationarity}
    Suppose the assumptions of Lemma~\ref{lem:unified-outer-progress} hold for \(1\le n\le T\) whenever \(\bar\theta_n\in\mathcal R_\delta\), and \(\sum_{n=1}^T W_n\le\delta\).
    Then, on \(\mathcal G_T\),
    \[
        \min_{1\le n\le T}\|\bar g_n\|^2 \le \frac{4\Delta_1+4\sum_{n=1}^T W_n}{\sum_{n=1}^T S_n}.
    \]
\end{corollary}

\begin{proof}
    By \eqref{eq:unified-outer-progress}, \(\Delta_{n+1}\le\Delta_n+W_n\), which iterates to
    \[
        \Delta_{m+1}\le\Delta_1+\sum_{n=1}^m W_n\le\Delta_1+\delta.
    \]
    Every outer iterate therefore remains in \(\mathcal R_\delta\), and \eqref{eq:unified-outer-progress} remains valid for \(1\le n\le T\).
    Rearranging and summing \eqref{eq:unified-outer-progress} gives
    \[
        \sum_{n=1}^T\frac{S_n}{4}\|\bar g_n\|^2
        \le\sum_{n=1}^T(\Delta_n-\Delta_{n+1})+\sum_{n=1}^T W_n
        =\Delta_1-\Delta_{T+1}+\sum_{n=1}^T W_n
        \le\Delta_1+\sum_{n=1}^T W_n.
    \]
    Using \(\sum_{n=1}^T S_n\min_{1\le j\le T}\|\bar g_j\|^2\le\sum_{n=1}^T S_n\|\bar g_n\|^2\) and dividing by \(\sum_{n=1}^T S_n\) completes the proof.
\end{proof}

\section{Random Reshuffling Proofs}
\label{app:rr-proof}

\begin{algorithm}[htbp]
    \caption{PPO-Clip with random reshuffling}
    \label{alg:app-rr-new}
    \begin{algorithmic}[1]
        \REQUIRE Outer iterate $\bar\theta_n$, sample set size $N_n$, mini-batch size $B_n$ that divides $N_n$,
        passes $E_n$, aggregate step size $S_n$
        \STATE Draw $N_n$ independent samples under $\pi_{\bar\theta_n}$
        \STATE Freeze all itemwise stochastic ingredients and maps $h_{n,i}$
        \STATE Set \(M_n\gets N_n/B_n\), \(K_n\gets E_nM_n\), and
		\(\eta_{n,k}\gets S_n/K_n\) for \(0\leq k<K_n\)
        \STATE Set $\theta_{n,0}\gets\bar\theta_n$
        \FOR{$e=1,\ldots,E_n$}
		\STATE Draw a fresh uniform permutation \(\sigma_{n,e}\) of \(\{1,\ldots,N_n\}\)
        \FOR{\(j=1,\ldots,M_n\)}
        \STATE Set \(k\gets(e-1)M_n+j-1\)
		\STATE Let \(\mathcal I_{n,k}\) be the next \(B_n\) permuted indices
		\STATE \(\widehat g_{n,k}^{(1)}\gets B_n^{-1}\sum_{i\in\mathcal I_{n,k}}h_{n,i}(\theta_{n,k})\)
		\STATE \(\theta_{n,k+1}\gets\theta_{n,k}+\eta_{n,k}\widehat g_{n,k}^{(1)}\)
        \ENDFOR
        \ENDFOR
        \STATE Set $\theta_{n+1,0}\gets\theta_{n,K_n}$
    \end{algorithmic}
\end{algorithm}

\subsection{Proof of Lemma~\ref{lem:rr-exact-trajectory}}

\begin{proof}
Recall the trajectory generalized gradient \(g_n^\tau(\theta)\) defined in Section~\ref{subsec:complete-rr}.
	Fix an outer iteration \(n\) with \(\bar\theta_n\in\mathcal R_\delta\).
    At $\bar\theta_n$, we have $R_n(\bar\theta_n;s,a)=1$, so the unclipped branch is selected for either advantage sign.
    Therefore,
    \begin{align*}
        g_n^\tau(\bar\theta_n)
        & =\sum_{t\ge0}\gamma^t
        \Bigl[
        A_n(s_t,a_t)\psi_{\bar\theta_n}(s_t,a_t)
        +\phi_\lambda(\bar\theta_n;s_t)
        \Bigr].
    \end{align*}
    Taking conditional expectation and using the discounted occupancy identity gives
    \begin{align*}
        \E[g_n^\tau(\bar\theta_n)\mid\mathcal H_n]
        & =\frac1{1-\gamma}
        \E_{\substack{s\sim d_u^{\pi_n}\\a\sim\pi_n(\cdot|s)}}
        \Bigl[
        A_n(s,a)\psi_{\bar\theta_n}(s,a)
        +\phi_\lambda(\bar\theta_n;s)
        \Bigr] \\
        & =\E_{u,\pi_n}^{\gamma}
        \Bigl[
        A_n(s,a)\psi_{\bar\theta_n}(s,a)
        +\phi_\lambda(\bar\theta_n;s)
        \Bigr].
    \end{align*}
    Since \(\phi_\lambda(\bar\theta_n;s)
        =\lambda\sum_{a'}\pi_{\rm ref}(a'|s)
        \psi_{\bar\theta_n}(s,a'),\)
	the outer-iterate gradient identity follows from \eqref{eq:main-pg-identity} as
	\[
		\E[g_n^\tau(\bar\theta_n)|\mathcal H_n] =\nabla\mathcal L_n(\bar\theta_n)=\nabla\widetilde V(\bar\theta_n).
	\]

	For the sample regularity relative to the outer iterate, let \(\|\theta-\bar\theta_n\|\le\rho_\delta\).
    Corollary \ref{cor:fkl-superlevel-regularity} provides the bound of $A_n$ and keeps all probabilities under $\pi_{\bar\theta_n}$ uniformly positive.
    Denote \(\Delta\theta:=\theta-\bar\theta_n\) and \(R_n:=R_n(\theta;s,a)\) within this proof.
    On the local ball Lemma~\ref{lem:app-softmax-ratio} gives \(e^{-\sqrt2\rho_\delta}
         \le R_n\le e^{\sqrt2\rho_\delta}\) and  \(|\log R_n|
         \le\sqrt2\|\Delta\theta\|\).
    The inequality \(|e^z-1|\le e^{|z|}|z|\) also gives
    \begin{align*}
        |R_n-1|
        & \le e^{\sqrt2\rho_\delta}|\log R_n| \le\sqrt2e^{\sqrt2\rho_\delta}\|\Delta\theta\|.
    \end{align*}
    If the selected clipping branch differs from its value at \(\bar\theta_n\), then the ratio lies outside the clipping interval, and therefore
    \begin{align*}
        |\mathbb I_\varepsilon(A_n,R_n)-1|
        & \le c_\varepsilon|\log R_n|  \le\sqrt2c_\varepsilon\|\Delta\theta\|.
    \end{align*}
    The softmax score and its derivative satisfy
    \begin{align*}
        \|\psi_\theta(s,a)\|
         \le\sqrt2,  \quad 
        \|\psi_\theta(s,a)-\psi_{\bar\theta_n}(s,a)\|
         \le\|\Delta\theta\|.
    \end{align*}
    Consequently,
    \begin{align*}
        \|\phi_\lambda(\theta;s)\|
        & \le\lambda\sum_{a'}\pi_{\rm ref}(a'|s)
        \|\psi_\theta(s,a')\|\le\sqrt2\lambda,
    \end{align*}
    and
    \begin{align*}
        \|\phi_\lambda(\theta;s)-\phi_\lambda(\bar\theta_n;s)\|
        & \le\lambda\sum_{a'}\pi_{\rm ref}(a'|s)
        \|\psi_\theta(s,a')-\psi_{\bar\theta_n}(s,a')\|  \le\lambda\|\Delta\theta\|.
    \end{align*}
    Using \(|A_n(s,a)|\le\bar A_\delta\), we have
    \begin{align*}
        \Bigl\|
        \mathbb I_\varepsilon(A_n,R_n)R_nA_n\psi_\theta+\phi_\lambda(\theta;s)
        \Bigr\|
        & \le\sqrt2e^{\sqrt2\rho_\delta}\bar A_\delta+\sqrt2\lambda.
    \end{align*}
    It also holds
    \begin{align*}
        & \Bigl\|
        \mathbb I_\varepsilon(A_n,R_n)R_nA_n\psi_\theta
        -A_n\psi_{\bar\theta_n}
        \Bigr\| \\
        & \le |A_n|
        \Bigl[
        |\mathbb I_\varepsilon(A_n,R_n)-1|R_n\|\psi_\theta\|
        +|R_n-1|\|\psi_\theta\|
        +\|\psi_\theta-\psi_{\bar\theta_n}\|
        \Bigr] \\
        & \le \bar A_\delta
        \Bigl[
        2c_\varepsilon e^{\sqrt2\rho_\delta}
        +2e^{\sqrt2\rho_\delta}+1
        \Bigr]\|\Delta\theta\|.
    \end{align*}
    Adding the bound for the difference of \(\phi_\lambda\) shows that the difference of one summand is at most \((
        \bar A_\delta
        [
        2c_\varepsilon e^{\sqrt2\rho_\delta}
        +2e^{\sqrt2\rho_\delta}+1
        ]
        +\lambda
        )\|\Delta\theta\|.\)
    Summing the geometric series over \(t\ge 0\) yields
    \begin{align*}
        \|g_n^\tau(\theta)\|
        & \le
        \frac{\sqrt 2 e^{\sqrt 2\rho_\delta}\bar A_\delta+\sqrt 2\,\lambda}{1-\gamma}, \\
        \|g_n^\tau(\theta)-g_n^\tau(\bar\theta_n)\|
        & \le
        \frac{\bar A_\delta\bigl(2c_\varepsilon e^{\sqrt 2\rho_\delta}+2e^{\sqrt 2\rho_\delta}+1\bigr)+\lambda}{1-\gamma}\|\Delta\theta\|.
    \end{align*}
    These two right-hand sides define admissible finite constants \(H_\delta^{(1)}\) and \(L_\delta^{(1)}\); in particular, the second inequality controls \(g_n^\tau(\theta)\) relative to \(\bar\theta_n\) without requiring pairwise Lipschitz continuity across clipping boundaries.
    Together with \(\E[g_n^\tau(\bar\theta_n)|\mathcal H_n]=\nabla\mathcal L_n(\bar\theta_n)=\bar g_n\), these bounds verify Assumption~\ref{as:stored-sample-map} with \(\beta_n^{(1)}=0\).
    \end{proof}

\subsection{Center and random reshuffling partial sum concentration}

Let \(h_{n,i}(\theta)\) denote the stored stochastic gradient map for sample \(i\) under Assumption~\ref{as:stored-sample-map}, and write \(\overline h_n^0:=N_n^{-1}\sum_{i=1}^{N_n}h_{n,i}(\bar\theta_n)\) for the empirical center.
The next lemma bounds \(\|\overline h_n^0-\bar g_n\|\) in terms of the estimation bias and sampling error.

\begin{lemma}
    \label{lem:app-center-new}
    Under Assumption~\ref{as:stored-sample-map}, with conditional probability at least \(1-\alpha/(2T)\),
    \begin{equation}
        \|\overline h_n^0-\bar g_n\| \le C_{\beta,\delta}^{(1)}\beta_n^{(1)}+\upsilon_n,
        \label{eq:app-center-total-new}
    \end{equation}
    where \(\upsilon_n\) is defined in \eqref{eq:rr-center-new}.
\end{lemma}

\begin{proof}
    Conditional on \(\mathcal H_n\), set \(X_{n,i}:=h_{n,i}(\bar\theta_n)-m_n\).
    These vectors are independent and satisfy \(\E[X_{n,i}|\mathcal H_n]=0\).
    By Assumption~\ref{as:stored-sample-map} and Jensen's inequality,
    \[
        \|m_n\|
        =\bigl\|\E[h_{n,i}(\bar\theta_n)|\mathcal H_n]\bigr\|
        \le\E[\|h_{n,i}(\bar\theta_n)\||\mathcal H_n]
        \le H_\delta^{(1)},
    \]
    which implies \(\|X_{n,i}\|_\infty\le\|X_{n,i}\|\le\|h_{n,i}(\bar\theta_n)\|+\|m_n\|\le 2H_\delta^{(1)}\).
    Applying Lemma~\ref{lem:app-vector-hoeffding} conditionally with failure probability \(\alpha/(2T)\) and \(c_1\ge 2\sqrt 2\) gives
    \[
        \|\overline h_n^0-m_n\|
        =\Bigl\|\frac{1}{N_n}\sum_{i=1}^{N_n}X_{n,i}\Bigr\|
        \le 2H_\delta^{(1)}\sqrt{\frac{2d\log(4dT/\alpha)}{N_n}}
        \le\upsilon_n.
    \]
    Combining this bound with \(\|m_n-\bar g_n\|\le C_{\beta,\delta}^{(1)}\beta_n^{(1)}\) from Assumption~\ref{as:stored-sample-map} yields \eqref{eq:app-center-total-new}.
\end{proof}

With \(M_n=N_n/B_n\) and \(k=(e-1)M_n+j-1\) as in Algorithm~\ref{alg:app-rr-new}, define the centered mini-batch fluctuation
\[
    w_{n,k}:=\frac{1}{B_n}\sum_{i\in\mathcal I_{n,k}}h_{n,i}(\bar\theta_n)-\overline h_n^0.
\]
Because each complete pass uses every stored sample exactly once with equal step sizes, we have
\begin{equation}
    \sum_{j=1}^{M_n}w_{n,(e-1)M_n+j-1}=0,
    \qquad
    \sum_{k=0}^{K_n-1}\eta_{n,k}w_{n,k}=0.
    \label{eq:app-pass-zero-new}
\end{equation}
The next lemma controls the maximal partial-sum error across the complete passes.

\begin{lemma}
    \label{lem:app-partial-sum-new}
    Conditional on the fixed sample set, with probability at least \(1-\alpha/(2T)\),
    \begin{equation}
        \max_{0\le m\le K_n}\Bigl\|\sum_{k=0}^{m-1}\eta_{n,k}w_{n,k}\Bigr\|\le\xi_n,
        \label{eq:app-partial-sum-event-new}
    \end{equation}
    where \(\xi_n\) is defined in \eqref{eq:rr-partial-sum-new}.
\end{lemma}

\begin{proof}
    When \(B_n=N_n\), each pass has a single block with \(w_{n,(e-1)M_n}=0\), and the centered partial-sum error vanishes identically.
    Assume now that \(B_n<N_n\), and set \(x_i:=h_{n,i}(\bar\theta_n)-\overline h_n^0\).
    We have \(\sum_{i=1}^{N_n}x_i=0\) and \[\|x_i\|_\infty\le\|x_i\|\le\|h_{n,i}(\bar\theta_n)\|+\|\overline h_n^0\|\le 2H_\delta^{(1)}.\]
    Since \(\eta_{n,k}=S_n/(E_nM_n)=S_nB_n/(E_nN_n)\), the weighted partial sum through mini-batch \(j\) of pass \(e\) is
    \begin{align*}
        \sum_{r=1}^j\eta_{n,(e-1)M_n+r-1}w_{n,(e-1)M_n+r-1}
        & =\frac{S_nB_n}{E_nN_n}\sum_{r=1}^j\frac{1}{B_n}\sum_{i=(r-1)B_n+1}^{rB_n}x_{\sigma_{n,e}(i)} \\
        & =\frac{S_n}{E_nN_n}\sum_{i=1}^{jB_n}x_{\sigma_{n,e}(i)}.
    \end{align*}
    Because \(B_n\) divides \(N_n\) and \(B_n<N_n\), we have \(B_n/N_n\le 1/2\), which implies \(1\le\sqrt 2\sqrt{1-B_n/N_n}\).
    Applying Lemma~\ref{lem:app-without-replacement} to pass \(e\) with failure probability \(\alpha/(2E_nT)\) yields
    \begin{align*}
        \max_{0\le j\le M_n}\Bigl\|\frac{S_n}{E_nN_n}\sum_{i=1}^{jB_n}x_{\sigma_{n,e}(i)}\Bigr\|
        & \le 2H_\delta^{(1)}\frac{S_n}{E_nN_n}\sqrt{2N_nd\log\frac{4dE_nN_nT}{\alpha}} \\
        & \le 4H_\delta^{(1)}\frac{S_n}{E_n}\sqrt{1-\frac{B_n}{N_n}}\sqrt{\frac{d\log(8dE_nN_nT/\alpha)}{N_n}},
    \end{align*}
    verifying that \(c_2=4\) suffices for \(\xi_n\).
    Taking a union bound over \(e=1,\ldots,E_n\) gives this bound simultaneously across all passes with conditional probability at least \(1-\alpha/(2T)\).

    Finally, for every pass \(e\),
    \[
        \sum_{j=1}^{M_n}w_{n,(e-1)M_n+j-1}
        =\frac{1}{B_n}\sum_{i=1}^{N_n}h_{n,i}(\bar\theta_n)-M_n\overline h_n^0
        =\frac{N_n}{B_n}\overline h_n^0-\frac{N_n}{B_n}\overline h_n^0=0.
    \]
    Completed passes therefore contribute zero to every subsequent partial sum.
    The global partial sum at any mini-batch boundary coincides with the within-pass sum bounded above by \(\xi_n\), and the endpoint sum at \(m=K_n\) vanishes deterministically.
\end{proof}

\subsection{Proof of Theorem~\ref{thm:complete-pass-instance}}

\begin{proof}
    Let \(\mathcal E_n^{(1)}\) be the intersection of the center event in Lemma~\ref{lem:app-center-new} and the partial-sum event in Lemma~\ref{lem:app-partial-sum-new}.
    By a conditional union bound, \(\Prob((\mathcal E_n^{(1)})^c|\mathcal H_n)\le\alpha/(2T)+\alpha/(2T)=\alpha/T\).

    At inner step \(k=(e-1)M_n+j-1\), adding and subtracting the mini-batch average at \(\bar\theta_n\) and the empirical center gives
    \begin{align*}
        \widehat g_{n,k}^{(1)}
        & =\frac{1}{B_n}\sum_{i\in\mathcal I_{n,k}}h_{n,i}(\theta_{n,k}) \\
        & =\bar g_n+(\overline h_n^0-\bar g_n)
        +\frac{1}{B_n}\sum_{i\in\mathcal I_{n,k}}\bigl(h_{n,i}(\theta_{n,k})-h_{n,i}(\bar\theta_n)\bigr)
        +\Bigl(\frac{1}{B_n}\sum_{i\in\mathcal I_{n,k}}h_{n,i}(\bar\theta_n)-\overline h_n^0\Bigr) \\
        & =\bar g_n+b_{n,k}^{(1)}+w_{n,k},
    \end{align*}
    where
    \[
        b_{n,k}^{(1)}:=(\overline h_n^0-\bar g_n)+\frac{1}{B_n}\sum_{i\in\mathcal I_{n,k}}\bigl(h_{n,i}(\theta_{n,k})-h_{n,i}(\bar\theta_n)\bigr).
    \]
    On \(\mathcal E_n^{(1)}\), Assumption~\ref{as:stored-sample-map} and Lemma~\ref{lem:app-center-new} give
    \begin{align*}
        \|b_{n,k}^{(1)}\|
        & \le \|\overline h_n^0-\bar g_n\|
        +\frac{1}{B_n}\sum_{i\in\mathcal I_{n,k}}\|h_{n,i}(\theta_{n,k})-h_{n,i}(\bar\theta_n)\| \\
        & \le L_\delta^{(1)}\|\theta_{n,k}-\bar\theta_n\|+C_{\beta,\delta}^{(1)}\beta_n^{(1)}+\upsilon_n.
    \end{align*}
    Moreover, Lemma~\ref{lem:app-partial-sum-new} gives \(\mathsf U_n\le\xi_n\), while \eqref{eq:app-pass-zero-new} gives \(\mathsf V_n=0\).
    The unified decomposition \eqref{eq:unified-decomposition} therefore holds with \(\Lambda_\delta=L_\delta^{(1)}\), \(a_n=C_{\beta,\delta}^{(1)}\beta_n^{(1)}+\upsilon_n\), \(\bar U_n=\xi_n\), and \(\bar V_n=0\).
    Substituting these parameters into \eqref{eq:unified-error-budget} with \(C_\delta=C_\delta^{(1)}\) yields the error budget \(W_n^{(1)}\) in \eqref{eq:rr-error-budget-new}.

    Let \(\mathcal G_0^{(1)}\) denote the sure event and set \(\mathcal G_n^{(1)}:=\mathcal G_{n-1}^{(1)}\cap\mathcal E_n^{(1)}\).
    On \(\mathcal G_{n-1}^{(1)}\), the preceding applications of Lemma~\ref{lem:unified-outer-progress} keep \(\bar\theta_n\in\mathcal R_\delta\), validating the conditional failure bound \(\alpha/T\) at iteration \(n\).
    Applying Lemma~\ref{lem:app-stopped-union} with \(\alpha_n=\alpha/T\) gives \(\Prob(\mathcal G_T^{(1)})\ge 1-\alpha\), and Theorem~\ref{thm:unified-convergence} establishes the stated containment and recursion on \(\mathcal G_T^{(1)}\).

    For constant parameters, using \((x+y)^2\le 2x^2+2y^2\) and \(q=\mu_\delta S/4\) yields
    \[
        \frac{W^{(1)}}{q}
        \le\frac{4C_\delta^{(1)}}{\mu_\delta}\Bigl[2\bigl(C_{\beta,\delta}^{(1)}\bigr)^2\beta^2+2\upsilon^2+\xi^2\Bigr],
    \]
    where
    \[
        \upsilon^2=c_1^2\bigl(H_\delta^{(1)}\bigr)^2\frac{d\log(4dT/\alpha)}{N},
        \qquad
        \xi^2=c_2^2\bigl(H_\delta^{(1)}\bigr)^2\frac{S^2}{E^2}\Bigl(1-\frac{B}{N}\Bigr)\frac{d\log(8dENT/\alpha)}{N}.
    \]
    Absorbing localized constants and logarithmic factors gives the stated neighborhood scaling.
\end{proof}

\subsection{Remarks on step sizes and frozen critics}
\paragraph{Nonuniform step sizes and endpoint errors.}
Exact endpoint cancellation of the centered reshuffling error requires uniform step sizes within each pass.
If pass \(e\) uses step sizes \(\eta_{n,e,j}\) with average \(\bar\eta_{n,e}:=M_n^{-1}\sum_{j=1}^{M_n}\eta_{n,e,j}\), the cancellation identity \eqref{eq:app-pass-zero-new} gives
\[
    \sum_{j=1}^{M_n}\eta_{n,e,j}w_{n,(e-1)M_n+j-1}
    =\sum_{j=1}^{M_n}(\eta_{n,e,j}-\bar\eta_{n,e})w_{n,(e-1)M_n+j-1}.
\]
Nonuniform step sizes or incomplete passes therefore leave a nonzero endpoint error, which enters the unified error budget through \(\bar V_n^2/S_n\).
When \(N_n\) is not divisible by \(B_n\), weighting the smaller final mini-batch by its sample count preserves the exact average over the pass.

\paragraph{Frozen-critic oracle bias.}
Let \(V_n\) be the value function for the frozen regularized reward, and suppose a critic \(\check V_n:=V_n+e_n\) with \(\|e_n\|_\infty\le\varepsilon_n^V\) is fixed before constructing the actor sample set.
The one-step TD estimator
\[
    \widehat A_n^{(1)}(s,a,s'):=\widetilde r_\lambda^{\pi_n}(s,a)+\gamma\check V_n(s')-\check V_n(s)
\]
has conditional bias at most \((1+\gamma)\varepsilon_n^V\).
The resulting stored-gradient oracle satisfies Assumption~\ref{as:stored-sample-map} with \(\beta_n^{(1)}=(1+\gamma)\varepsilon_n^V\), allowing Theorem~\ref{thm:complete-pass-instance} to apply directly.
Updating the critic on the reused actor samples during the inner loop would make the stored maps iterate-dependent and fall outside this analysis.

\section{Fresh Sampling Proofs}
\label{app:fresh-proof}

\begin{algorithm}[htbp]
    \caption{PPO-Clip with fresh sampling and independent advantage estimates}
    \label{alg:app-independent-estimates-new}
    \begin{algorithmic}[1]
        \REQUIRE Outer iterate \(\bar\theta_n\), inner length \(K_n\), mini-batch size \(B_n\),
        step sizes \(\eta_{n,0},\ldots,\eta_{n,K_n-1}\)
        \STATE Set $\theta_{n,0}\gets\bar\theta_n$
        \FOR{\(k=0,\ldots,K_n-1\)}
        \FOR{$b=1,\ldots,B_n$}
        \STATE Sample $(s_b,a_b)\sim d_u^{\pi_{\bar\theta_n}} \pi_{\bar\theta_n}$
        \STATE Independently sample magnitude estimate \(\widehat A_{n,k}^{m,(b)}\) and sign estimate \(\widehat A_{n,k}^{g,(b)}\)
        \STATE Form \(g_{n,k}^{(2,b)}\) by
        \eqref{eq:independent-estimate-sample-new}
        \ENDFOR
        \STATE \(\widehat g_{n,k}^{(2)}\gets B_n^{-1}\sum_{b=1}^{B_n} g_{n,k}^{(2,b)}\)
        \STATE \(\theta_{n,k+1}\gets\theta_{n,k}+\eta_{n,k}\widehat g_{n,k}^{(2)}\)
        \ENDFOR
        \STATE Set \(\theta_{n+1,0}\gets\theta_{n,K_n}\)
    \end{algorithmic}
\end{algorithm}

\subsection{Conditional mean and branch selection control}

For the frozen surrogate \(\mathcal L_n\), its selected generalized gradient at \(\theta_{n,k}\) is
\begin{equation}
    \nabla\mathcal L_n(\theta_{n,k})
    =\E_{u,\pi_n}^{\gamma}\bigl[\mathbb I_\varepsilon(A_n,R_{n,k})R_{n,k}A_n\psi_{n,k}+\phi_\lambda(\theta_{n,k};s)\bigr].
    \label{eq:app-frozen-gradient-new}
\end{equation}
At \(\bar\theta_n\), the gradient identity gives \(\nabla\mathcal L_n(\bar\theta_n)=\bar g_n\).
For \(\|\theta-\bar\theta_n\|\le\rho_\delta\), the same outer-relative argument as in the proof of Lemma~\ref{lem:rr-exact-trajectory} yields
\begin{equation}
    \|\nabla\mathcal L_n(\theta)-\bar g_n\|\le L_\delta^{(2)}\|\theta-\bar\theta_n\|.
    \label{eq:app-frozen-variation-new}
\end{equation}

\begin{lemma}
    \label{lem:app-gate-new}
    Under Assumption~\ref{as:fresh-sampling-conditions}, there exist finite localized constants \(C_{\beta,\delta}^{(2)}\) and \(C_{\varepsilon,\delta}\) such that
    \begin{equation}
        \bigl\|\E[g_{n,k}^{(2)}|\mathcal H_{n,k}]-\nabla\mathcal L_n(\theta_{n,k})\bigr\|
        \le C_{\beta,\delta}^{(2)}\beta_n^{(2)}+C_{\varepsilon,\delta}\|\theta_{n,k}-\bar\theta_n\|.
        \label{eq:app-independent-estimate-mean-new}
    \end{equation}
\end{lemma}

\begin{proof}
    Applying Lemma~\ref{lem:app-branch-selection} with \(x=\widehat A_{n,k}^g\), \(y=A_n(s,a)\), and \(R=R_{n,k}\) gives
    \[
        |\mathbb I_\varepsilon(\widehat A_{n,k}^g,R_{n,k})-\mathbb I_\varepsilon(A_n,R_{n,k})|
        \le\mathbb I\{R_{n,k}\notin[1-\varepsilon_\ell,1+\varepsilon_h]\}
        \le c_\varepsilon|\log R_{n,k}|.
    \]
    Write \(\widehat{\mathbb I}_{n,k}:=\mathbb I_\varepsilon(\widehat A_{n,k}^g,R_{n,k})\), \(\mathbb I_{n,k}^0:=\mathbb I_\varepsilon(A_n,R_{n,k})\), and
    \[
        e_{n,k}^A(s,a):=\E[\widehat A_{n,k}^m|s,a,\mathcal H_{n,k}]-A_n(s,a).
    \]
    By conditional independence of \(\widehat A_{n,k}^m\) and \(\widehat A_{n,k}^g\),
    \begin{align*}
        \E[\widehat{\mathbb I}_{n,k}\widehat A_{n,k}^m|s,a,\mathcal H_{n,k}]
        & =\E[\widehat{\mathbb I}_{n,k}|s,a,\mathcal H_{n,k}]\E[\widehat A_{n,k}^m|s,a,\mathcal H_{n,k}] \\
        & =\E[\widehat{\mathbb I}_{n,k}|s,a,\mathcal H_{n,k}]\bigl(A_n(s,a)+e_{n,k}^A(s,a)\bigr).
    \end{align*}
    Subtracting \(\mathbb I_{n,k}^0 A_n(s,a)\) and applying Assumption~\ref{as:fresh-sampling-conditions} yields
    \begin{align*}
        \bigl|\E[\widehat{\mathbb I}_{n,k}\widehat A_{n,k}^m|s,a,\mathcal H_{n,k}]-\mathbb I_{n,k}^0 A_n(s,a)\bigr|
        & \le \E[\widehat{\mathbb I}_{n,k}|s,a,\mathcal H_{n,k}]|e_{n,k}^A(s,a)|
        +|A_n(s,a)|\bigl|\E[\widehat{\mathbb I}_{n,k}|s,a,\mathcal H_{n,k}]-\mathbb I_{n,k}^0\bigr| \\
        & \le \beta_n^{(2)}+|A_n(s,a)|\mathbb I\{R_{n,k}\notin[1-\varepsilon_\ell,1+\varepsilon_h]\}.
    \end{align*}

    Because \(\phi_\lambda(\theta_{n,k};s)\) cancels between \(g_{n,k}^{(2)}\) and \(\nabla\mathcal L_n(\theta_{n,k})\), taking expectation over the base pair with \eqref{eq:independent-estimate-sample-new} and \eqref{eq:app-frozen-gradient-new} gives
    \[
        \bigl\|\E[g_{n,k}^{(2)}|\mathcal H_{n,k}]-\nabla\mathcal L_n(\theta_{n,k})\bigr\|
        \le\frac{1}{1-\gamma}\E\Bigl[R_{n,k}\|\psi_{n,k}\|\bigl(\beta_n^{(2)}+|A_n|c_\varepsilon|\log R_{n,k}|\bigr)\Big|\mathcal H_{n,k}\Bigr].
    \]
    On \(\mathcal B(\bar\theta_n,\rho_\delta)\), we have \(\|\psi_{n,k}\|\le\sqrt 2\), \(R_{n,k}\le e^{\sqrt 2\rho_\delta}\), \(|\log R_{n,k}|\le\sqrt 2\|\theta_{n,k}-\bar\theta_n\|\), and \(|A_n|\le\bar A_\delta\).
    Substituting these bounds yields
    \[
        \bigl\|\E[g_{n,k}^{(2)}|\mathcal H_{n,k}]-\nabla\mathcal L_n(\theta_{n,k})\bigr\|
        \le\frac{\sqrt 2 e^{\sqrt 2\rho_\delta}}{1-\gamma}\beta_n^{(2)}
        +\frac{2c_\varepsilon e^{\sqrt 2\rho_\delta}\bar A_\delta}{1-\gamma}\|\theta_{n,k}-\bar\theta_n\|.
    \]
    These two coefficients define admissible constants \(C_{\beta,\delta}^{(2)}\) and \(C_{\varepsilon,\delta}\), proving \eqref{eq:app-independent-estimate-mean-new}.
\end{proof}

\subsection{Martingale accumulation}

Recall \(\widehat g_{n,k}^{(2)}\) from Section~\ref{subsec:fresh-independent-estimates}, and set
\[
    \check g_{n,k}:=\E[\widehat g_{n,k}^{(2)}|\mathcal H_{n,k}],
    \qquad
    \zeta_{n,k}:=\widehat g_{n,k}^{(2)}-\check g_{n,k},
    \qquad
    \zeta_{n,k}^{\kappa}:=\mathbb I\{k<\kappa_n\}\zeta_{n,k}.
\]
In the decomposition \eqref{eq:unified-decomposition}, we have \(w_{n,k}=\zeta_{n,k}\), and on \(\mathcal B(\bar\theta_n,\rho_\delta)\) each sample vector is bounded by \(G_\delta^{(2)}\).
The next lemma controls the maximal weighted accumulation of these centered fresh-sampling errors.

\begin{lemma}
    \label{lem:app-fresh-martingale-new}
    With \(\bar\zeta_n\) defined in \eqref{eq:fresh-radius-new}, consider the stopped martingale event
    \[
        \mathcal E_n^{(2)}:=\Bigl\{\max_{0\le m\le K_n}\Bigl\|\sum_{k=0}^{m-1}\eta_{n,k}\zeta_{n,k}^{\kappa}\Bigr\|\le\bar\zeta_n\Bigr\}.
    \]
    Conditional on \(\mathcal H_n\), \(\Prob(\mathcal E_n^{(2)}|\mathcal H_n)\ge 1-\alpha/T\).
    On \(\mathcal E_n^{(2)}\), we have \(\mathsf U_n\le\bar\zeta_n\). Also \(\kappa_n=K_n+1\) implies \(\mathsf V_n\le\bar\zeta_n\).
\end{lemma}

\begin{proof}
    The indicator \(\mathbb I\{k<\kappa_n\}\) is \(\mathcal H_{n,k}\)-measurable.
    For each coordinate \(j\in\{1,\ldots,d\}\), the \(B_n\) entries \(g_{n,k,j}^{(2,b)}\) are conditionally independent given \(\mathcal H_{n,k}\) and lie in \([-G_\delta^{(2)},G_\delta^{(2)}]\).
    For every \(s\in\mathbb R\), Hoeffding's lemma gives
    \[
        \E\Bigl[\exp\Bigl(\frac{s}{B_n}\bigl(g_{n,k,j}^{(2,b)}-\E[g_{n,k,j}^{(2,b)}|\mathcal H_{n,k}]\bigr)\Bigr)\Big|\mathcal H_{n,k}\Bigr]
        \le\exp\Bigl(\frac{s^2\bigl(G_\delta^{(2)}\bigr)^2}{2B_n^2}\Bigr).
    \]
    Multiplying over \(b=1,\ldots,B_n\) yields
    \[
        \E\bigl[\exp(s\zeta_{n,k,j})|\mathcal H_{n,k}\bigr]
        \le\exp\Bigl(\frac{s^2\bigl(G_\delta^{(2)}\bigr)^2}{2B_n}\Bigr),
    \]
    giving conditional sub-Gaussian variance proxy \(\sigma_{n,k}^2:=(G_\delta^{(2)})^2/B_n\).

    For deterministic step sizes \(\eta_{n,k}\), the accumulated variance parameter in Lemma~\ref{lem:app-vector-martingale} is
    \[
        \sum_{k=0}^{K_n-1}\eta_{n,k}^2\sigma_{n,k}^2
        =\frac{\bigl(G_\delta^{(2)}\bigr)^2}{B_n}\sum_{k=0}^{K_n-1}\eta_{n,k}^2
        =\frac{\bigl(G_\delta^{(2)}\bigr)^2\omega_n}{B_n}.
    \]
    Applying Lemma~\ref{lem:app-vector-martingale} conditionally on \(\mathcal H_n\) to the predictably stopped increments \(\zeta_{n,k}^\kappa\) with failure probability \(\alpha/T\) yields, with probability at least \(1-\alpha/T\),
    \[
        \max_{0\le m\le K_n}\Bigl\|\sum_{k=0}^{m-1}\eta_{n,k}\zeta_{n,k}^{\kappa}\Bigr\|
        \le G_\delta^{(2)}\sqrt{\frac{2d\omega_n\log(2dT/\alpha)}{B_n}}
        \le\bar\zeta_n,
    \]
    which holds with \(c_3=\sqrt 2\) in \eqref{eq:fresh-radius-new} since \(\log(2dT/\alpha)\le\log(4dT/\alpha)\).
    This gives \(\mathsf U_n\le\bar\zeta_n\) on \(\mathcal E_n^{(2)}\).
    When \(\kappa_n=K_n+1\), we have \(\zeta_{n,k}^{\kappa}=\zeta_{n,k}\) for all \(0\le k<K_n\), and evaluating the maximum at \(m=K_n\) yields \(\mathsf V_n\le\bar\zeta_n\).
\end{proof}

\subsection{Proof of Theorem~\ref{thm:fresh-independent-estimates}}

\begin{proof}
    Adding and subtracting \(\check g_{n,k}\) and \(\nabla\mathcal L_n(\theta_{n,k})\) yields
    \begin{align*}
        \widehat g_{n,k}^{(2)}
        & =\bar g_n+\bigl(\nabla\mathcal L_n(\theta_{n,k})-\bar g_n\bigr)
        +\bigl(\check g_{n,k}-\nabla\mathcal L_n(\theta_{n,k})\bigr)
        +\bigl(\widehat g_{n,k}^{(2)}-\check g_{n,k}\bigr) \\
        & =\bar g_n+b_{n,k}^{(2)}+\zeta_{n,k}.
    \end{align*}
    By \eqref{eq:app-frozen-variation-new} and \eqref{eq:app-independent-estimate-mean-new},
    \begin{align*}
        \|b_{n,k}^{(2)}\|
        & \le \|\nabla\mathcal L_n(\theta_{n,k})-\bar g_n\|
        +\|\check g_{n,k}-\nabla\mathcal L_n(\theta_{n,k})\| \\
        & \le \bigl(L_\delta^{(2)}+C_{\varepsilon,\delta}\bigr)\|\theta_{n,k}-\bar\theta_n\|
        +C_{\beta,\delta}^{(2)}\beta_n^{(2)}.
    \end{align*}
    Together with Lemma~\ref{lem:app-fresh-martingale-new}, this verifies \eqref{eq:unified-decomposition} with 
    \[\Lambda_\delta=\Lambda_i:=L_\delta^{(2)}+C_{\varepsilon,\delta}, \quad a_n:=C_{\beta,\delta}^{(2)}\beta_n^{(2)},\quad  \text{and} \quad \bar U_n=\bar V_n=\bar\zeta_n,\]
     matching \eqref{eq:fresh-unified-params}.
    Substituting into \eqref{eq:unified-error-budget} and using \(S_n\le 1\) gives
    \[
        W_n
        =C_\delta\Bigl[S_n\bigl(C_{\beta,\delta}^{(2)}\beta_n^{(2)}\bigr)^2+S_n\bar\zeta_n^2+\frac{\bar\zeta_n^2}{S_n}\Bigr]
        \le C_\delta^{(2)}\Bigl[S_n\bigl(\beta_n^{(2)}\bigr)^2+\frac{\bar\zeta_n^2}{S_n}\Bigr],
    \]
    where localized constants are absorbed into \(C_\delta^{(2)}\).

    Let \(\mathcal G_0^{(2)}\) denote the sure event and define \(\mathcal G_n^{(2)}:=\mathcal G_{n-1}^{(2)}\cap\mathcal E_n^{(2)}\).
    On \(\mathcal G_{n-1}^{(2)}\), earlier outer iterates remain in \(\mathcal R_\delta\), validating the conditional failure bound \(\Prob((\mathcal E_n^{(2)})^c|\mathcal H_n)\le\alpha/T\) from Lemma~\ref{lem:app-fresh-martingale-new}.
    Applying Lemma~\ref{lem:app-stopped-union} yields \(\Prob(\mathcal G_T^{(2)})\ge 1-\alpha\), and Theorem~\ref{thm:unified-convergence} establishes all finite-horizon conclusions on \(\mathcal G_T^{(2)}\).

    For constant parameters with equal inner step sizes \(\eta_{n,k}=S/K\), we have \(\omega_n=S^2/K\), and \eqref{eq:fresh-radius-new} gives
    \[
        \bar\zeta^2=c_3^2\bigl(G_\delta^{(2)}\bigr)^2\frac{dS^2\log(4dT/\alpha)}{BK}.
    \]
    Dividing \(W^{(2)}\) by \(q=\mu_\delta S/4\) yields
    \[
        \frac{W^{(2)}}{q}
        \le\frac{4C_\delta^{(2)}}{\mu_\delta}\Bigl(\beta^2+\frac{\bar\zeta^2}{S^2}\Bigr)
        =\widetilde O\Bigl(\frac{\beta^2}{\mu_\delta}+\frac{\bigl(G_\delta^{(2)}\bigr)^2 d}{\mu_\delta BK}\Bigr),
    \]
    which proves the stated neighborhood scaling.
\end{proof}

\subsection{Proofs of Lemma~\ref{lem:shared-estimate-scalar} and Proposition~\ref{prop:app-shared-estimate-new}}

\begin{proof}[Proof of Lemma~\ref{lem:shared-estimate-scalar}]
    Conditional on \((s,a,\mathcal H_{n,k})\), define \(\bar A_{n,k}:=\E[\widehat A_{n,k}|s,a,\mathcal H_{n,k}]\) and \(\vartheta_{n,k}:=\widehat A_{n,k}-\bar A_{n,k}\).
    All expectations below are taken under this conditioning, and we write \(A_n:=A_n(s,a)\), \(\widehat{\mathbb I}_{n,k}:=\mathbb I_\varepsilon(\widehat A_{n,k},R_{n,k})\), and \(\mathbb I_{n,k}^0:=\mathbb I_\varepsilon(A_n,R_{n,k})\).
    Substituting \(\widehat A_{n,k}=\bar A_{n,k}+\vartheta_{n,k}\) gives
    \begin{align*}
        \E[\widehat{\mathbb I}_{n,k}\widehat A_{n,k}]-\mathbb I_{n,k}^0 A_n
        & =\E[\widehat{\mathbb I}_{n,k}\vartheta_{n,k}]
        +\E[\widehat{\mathbb I}_{n,k}]\bar A_{n,k}-\mathbb I_{n,k}^0 A_n \\
        & =\E[\widehat{\mathbb I}_{n,k}\vartheta_{n,k}]
        +\E[\widehat{\mathbb I}_{n,k}](\bar A_{n,k}-A_n)
        +\bigl(\E[\widehat{\mathbb I}_{n,k}]-\mathbb I_{n,k}^0\bigr)A_n.
    \end{align*}

    For the first term, when \(R_{n,k}\in[1-\varepsilon_\ell,1+\varepsilon_h]\), we have \(\widehat{\mathbb I}_{n,k}=\mathbb I_{n,k}^0=1\) and \(\E[\widehat{\mathbb I}_{n,k}\vartheta_{n,k}]=\E[\vartheta_{n,k}]=0\).
    Outside this interval, the Cauchy--Schwarz inequality gives
    \[
        |\E[\widehat{\mathbb I}_{n,k}\vartheta_{n,k}]|
        \le\E[|\vartheta_{n,k}|]
        \le\sqrt{\E[\vartheta_{n,k}^2]}
        \le\nu_n.
    \]
    Combining both cases yields
    \[
        |\E[\widehat{\mathbb I}_{n,k}\vartheta_{n,k}]|
        \le\nu_n\mathbb I\{R_{n,k}\notin[1-\varepsilon_\ell,1+\varepsilon_h]\}.
    \]
    The remaining two terms satisfy \(|\E[\widehat{\mathbb I}_{n,k}](\bar A_{n,k}-A_n)|\le\beta_n^{(2)}\) and
    \[
        \bigl|(\E[\widehat{\mathbb I}_{n,k}]-\mathbb I_{n,k}^0)A_n\bigr|
        \le |A_n|\mathbb I\{R_{n,k}\notin[1-\varepsilon_\ell,1+\varepsilon_h]\}.
    \]
    Summing the three bounds proves \eqref{eq:app-shared-estimate-scalar-new}.
\end{proof}

\begin{proof}[Proof of Proposition~\ref{prop:app-shared-estimate-new}]
    On \(\mathcal B(\bar\theta_n,\rho_\delta)\), Lemmas~\ref{lem:app-softmax-ratio} and~\ref{lem:app-branch-selection} yield
    \[
        \mathbb I\{R_{n,k}\notin[1-\varepsilon_\ell,1+\varepsilon_h]\}
        \le c_\varepsilon|\log R_{n,k}|
        \le \sqrt 2 c_\varepsilon\|\theta_{n,k}-\bar\theta_n\|.
    \]
    Relative to the independent-estimate bound in Lemma~\ref{lem:app-gate-new}, Lemma~\ref{lem:shared-estimate-scalar} preserves the bias term \(\beta_n^{(2)}\) and adds the selection-covariance contribution \(\nu_n\mathbb I\{R_{n,k}\notin[1-\varepsilon_\ell,1+\varepsilon_h]\}\le\sqrt 2 c_\varepsilon\bar\nu\|\theta_{n,k}-\bar\theta_n\|\).
    Multiplying by the local factor bound \(\|R_{n,k}\psi_{n,k}/(1-\gamma)\|\le\sqrt 2 e^{\sqrt 2\rho_\delta}/(1-\gamma)\) adds \(2c_\varepsilon e^{\sqrt 2\rho_\delta}\bar\nu/(1-\gamma)\) to the variation constant \(\Lambda_i\), giving
    \[
        \Lambda_s = \Lambda_i + \frac{2c_\varepsilon e^{\sqrt 2\rho_\delta}\bar\nu}{1-\gamma}.
    \]
    With \(\rho_\delta=(\log 2)/\sqrt 2\), this simplifies to \(\Lambda_s=\Lambda_i+4c_\varepsilon\bar\nu/(1-\gamma)\).
    Substituting \(\Lambda_s\) into Lemma~\ref{lem:unified-outer-progress} yields \(S_\delta^\circ=[4(L_\delta+2\Lambda_s+1)]^{-1}\) and increases \(C_\delta=4(2\Lambda_\delta+1)^2(1+L_\delta)\) by at most \([(2\Lambda_s+1)/(2\Lambda_i+1)]^2\), while leaving the \(\beta^2\) and \((BK)^{-1}\) neighborhood orders unchanged.
\end{proof}

\subsection{Geometric horizon construction}

\begin{algorithm}[htbp]
    \caption{Geometric-horizon (GH) advantage oracle}
    \label{alg:app-gh-oracle}
    \begin{algorithmic}[1]
        \REQUIRE Behavior policy \(\pi_n=\pi_{\bar\theta_n}\), initial distribution \(u\), discount \(\gamma\), reference \(\pi_{\rm ref}\), weight \(\lambda\), number of copies \(m\in\{1,2\}\)
        \STATE Define frozen stage reward \(\bar r_n(s,a):=r(s,a)-\lambda D_F^{\pi_n}(s)\)
        \STATE Draw \(H_0\sim{\rm Geom}(1-\gamma)\); simulate \(\pi_n\) from \(s_0\sim u\) for \(H_0\) steps and set \((s,a)\gets(s_{H_0},a_{H_0})\)
        \FOR{\(j=1,\ldots,m\)}
        \STATE Draw \(H_Q,H_V\sim{\rm Geom}(1-\sqrt\gamma)\) independently
        \STATE Simulate \(\pi_n\) from \((s_0^Q,a_0^Q)=(s,a)\) for \(H_Q\) steps; set \(\widehat Q^{(j)}\gets\sum_{t=0}^{H_Q}\gamma^{t/2}\bar r_n(s_t^Q,a_t^Q)\)
        \STATE Simulate \(\pi_n\) from \(s_0^V=s\) with \(a_0^V\sim\pi_n(\cdot|s)\) for \(H_V\) steps; set \(\widehat V^{(j)}\gets\sum_{t=0}^{H_V}\gamma^{t/2}\bar r_n(s_t^V,a_t^V)\)
        \STATE Set \(\widehat A^{(j)}\gets\widehat Q^{(j)}-\widehat V^{(j)}\)
        \ENDFOR
        \STATE \textbf{Return} \((s,a)\) and \(\{\widehat A^{(j)}\}_{j=1}^m\)
    \end{algorithmic}
\end{algorithm}

To realize the abstract advantage-oracle assumptions using finite random rollouts, Algorithm~\ref{alg:app-gh-oracle} constructs a geometric-horizon (GH) estimator for the discounted advantage \citep{Zhang2019GlobalCO,agarwal2021theory}.
Here \(H\sim{\rm Geom}(p)\) denotes the geometric distribution with \(\Prob(H=t)=(1-p)^t p\) for \(t\ge 0\).
Under this convention, the base pair \((s,a)=(s_{H_0},a_{H_0})\) has joint distribution 
\[\Prob(s_{H_0}=s,a_{H_0}=a)=d_u^{\pi_n}(s)\pi_n(a|s).\]
Setting \(m=1\) yields a single advantage estimate for shared fresh sampling or frozen GH random reshuffling, while \(m=2\) produces two conditionally independent estimates for Theorem~\ref{thm:fresh-independent-estimates}.
Write \(\widehat A_{n,k}^\gamma(s,a):=\widehat Q_{n,k}(s,a)-\widehat V_{n,k}(s)\) for one output copy of Algorithm~\ref{alg:app-gh-oracle} at step \((n,k)\).

\begin{lemma}
    \label{lem:app-gh-new}
    For every base pair \((s,a)\), the GH estimator is conditionally unbiased and almost surely bounded as
    \[
        \E[\widehat A_{n,k}^\gamma(s,a)|s,a,\mathcal H_{n,k}]=A_n(s,a),
        \qquad
        |\widehat A_{n,k}^\gamma(s,a)|\le H_{\delta,\gamma}:=\frac{2\bar r_\delta}{1-\sqrt\gamma}.
    \]
\end{lemma}

\begin{proof}
    Since \(|\bar r_n|\le\bar r_\delta\) and \(\Prob(H_Q\ge t)=\gamma^{t/2}\), we have
    \begin{align*}
        & \sum_{t\ge 0}\E\Bigl[\bigl|\mathbb I\{H_Q\ge t\}\gamma^{t/2}\bar r_n(s_t^Q,a_t^Q)\bigr|\Big|s,a,\mathcal H_{n,k}\Bigr]\\
        & \le\bar r_\delta\sum_{t\ge 0}\gamma^{t/2}\Prob(H_Q\ge t)  =\bar r_\delta\sum_{t\ge 0}\gamma^t
        =\frac{\bar r_\delta}{1-\gamma}<\infty.
    \end{align*}
    By Fubini's theorem, exchanging expectation and summation gives
    \begin{align*}
        \E[\widehat Q_{n,k}(s,a)|s,a,\mathcal H_{n,k}]
        & =\sum_{t\ge 0}\gamma^{t/2}\Prob(H_Q\ge t)\E[\bar r_n(s_t^Q,a_t^Q)|s,a] \\
        & =\sum_{t\ge 0}\gamma^t\E[\bar r_n(s_t^Q,a_t^Q)|s,a]
        =\widetilde Q_\lambda^{\pi_n}(s,a).
    \end{align*}
    The same calculation for the independent \(V\)-rollout yields \(\E[\widehat V_{n,k}(s)|s,a,\mathcal H_{n,k}]=\widetilde V_\lambda^{\pi_n}(s)\).
    Subtracting the two identities gives \(\E[\widehat A_{n,k}^\gamma(s,a)|s,a,\mathcal H_{n,k}]=A_n(s,a)\).

    For the almost-sure envelope, summing the geometric series gives
    \[
        |\widehat Q_{n,k}(s,a)|\le\bar r_\delta\sum_{t=0}^{H_Q}\gamma^{t/2}\le\frac{\bar r_\delta}{1-\sqrt\gamma},
    \]
    and the same bound holds for \(|\widehat V_{n,k}(s)|\).
    By the triangle inequality, 
    \[|\widehat A_{n,k}^\gamma(s,a)|\le|\widehat Q_{n,k}(s,a)|+|\widehat V_{n,k}(s)|\le 2\bar r_\delta/(1-\sqrt\gamma)=H_{\delta,\gamma}.\] 
\end{proof}

At each fresh-sampling oracle call, drawing two GH estimates with independent rollout randomness supplies conditionally independent \(\widehat A_{n,k}^m\) and \(\widehat A_{n,k}^g\) satisfying Assumption~\ref{as:fresh-sampling-conditions} with \(\beta_n^{(2)}=0\) and \(H_\delta^{(2)}=H_{\delta,\gamma}\).
Using \(\|\phi_\lambda(\theta;s)\|\le\sqrt 2\,\lambda\), the per-sample gradient norm satisfies
\[
    G_\delta^{(2)}\le\frac{1}{1-\gamma}\bigl(\sqrt 2 e^{\sqrt 2\rho_\delta}H_{\delta,\gamma}+\sqrt 2\,\lambda\bigr).
\]
For constant \(K_n=K\), \(B_n=B\), and equal steps \(\eta_{n,k}=S/K\), we have \(\omega_n=S^2/K\).
Substituting into \eqref{eq:fresh-radius-new} and dividing by \(q=\mu_\delta S/4\) yields the finite-horizon residual
\begin{equation}
    \widetilde O\Bigl(\frac{\bigl(G_\delta^{(2)}\bigr)^2 d}{\mu_\delta BK}\Bigr).
    \label{eq:gh-main-residual}
\end{equation}
One base-pair rollout has expected length \(O((1-\gamma)^{-1})\), and the four \(Q/V\)-rollouts used by two independent estimates have total expected length \(O((1-\sqrt\gamma)^{-1})\).
Over \(T\) outer iterations, the expected transition cost is
\[
    O\Bigl(TKB\Bigl(\frac{1}{1-\gamma}+\frac{1}{1-\sqrt\gamma}\Bigr)\Bigr).
\]

The same GH construction also instantiates random reshuffling by drawing the base pairs and GH estimates once per outer iteration and freezing them across complete passes.
The boundedness and outer-relative variation arguments verify Assumption~\ref{as:stored-sample-map} with \(\beta_n^{(1)}=0\), allowing Theorem~\ref{thm:complete-pass-instance} to apply without extra transition samples during reuse.

\subsection{Explicit constants and proofs of the GH corollaries}
\label{app:gh-explicit-proofs}

We first verify the explicit constants in Section~\ref{subsec:explicit-gh-guarantees} under Assumption~\ref{as:basic-mdp} and \(\pi_1=\pi_{\rm ref}\).
Recall \(b:=2\bar r/(1-\gamma)+\delta\) and \(r_{\max}:=\bar r+b/c_u\).
Since \(D_F^{\pi_1}(s)=0\), we have \(\widetilde V(\theta_1)\ge-\bar r/(1-\gamma)\) and \(\Delta_1\le 2\bar r/(1-\gamma)\le b\).
By \eqref{eq:app-superlevel-kl-constant}--\eqref{eq:app-superlevel-probability},
\[
    \bar D_\delta
    =\frac{\bar r/(1-\gamma)-\widetilde V(\theta_1)+\delta}{\lambda c_u}
    \le\frac{b}{\lambda c_u},
    \qquad
    \underline p_\delta
    \ge p:=\exp\Bigl(-\frac{b/(\lambda c_u)+\log|\mathcal A|}{c_{\rm ref}}\Bigr).
\]
Consequently, on \(\mathcal R_\delta\) the regularized reward satisfies \(\bar r_\delta=\bar r+\lambda\bar D_\delta\le r_{\max}\), and by Lemma~\ref{lem:app-gh-new} both exact advantages and GH estimates are bounded by
\[
    \bar A_\delta\le\frac{2r_{\max}}{1-\gamma}\le H:=\frac{2r_{\max}}{1-\sqrt\gamma}.
\]

Using \(\|d_u^{\pi^\star}/u\|_\infty\le 1/c_u\) in \eqref{eq:superlevel-pl-constant} gives \(\mu_\delta\ge\mu:=2(1-\gamma)\lambda c_u^2 c_{\rm ref}p^2\).
With \(\rho_\delta:=(\log 2)/\sqrt 2\) (which gives \(e^{\sqrt 2\rho_\delta}=2\)), the gradient identity and the bounds in the proofs of Lemmas~\ref{lem:rr-exact-trajectory}, \ref{lem:app-gate-new}, and Proposition~\ref{prop:app-shared-estimate-new} (together with \(\bar\nu\le H\)) yield
\begin{align*}
    G_\delta, G_\delta^{(2)}, H_\delta^{(1)}
    & \le G:=\frac{\sqrt 2(2H+\lambda)}{1-\gamma}, \\
    \Lambda_\delta
    & \le \frac{H(4c_\varepsilon+5)+\lambda}{1-\gamma}+\frac{4c_\varepsilon H}{1-\gamma}+\frac{4c_\varepsilon H}{1-\gamma}
    =\frac{H(12c_\varepsilon+5)+\lambda}{1-\gamma}=:\Lambda.
\end{align*}
From Appendix~\ref{app-fkl-superlevel-proof}, we also have \(L_\delta\le L:=4[r_{\max}+\lambda(1+\log 2)]/(1-\gamma)^3\).
For every sampling construction, Lemma~\ref{lem:unified-outer-progress} gives \(C_\delta\le 4(2\Lambda+1)^2(1+L)=C/2\).
Also, \eqref{eq:explicit-gh-step} ensures \(S\le S_\delta^\circ\), \(S\le 1\), \(S(G+1)\le\rho_\delta/4\), and \(q:=\mu S/4\le 1/4\).

\begin{proof}[Proof of Corollary~\ref{cor:gh-complexity}]
    Set \(r^2:=\min\{1,\mu\epsilon/(8C)\}\), for which \(\bar N=16G^2 d/r^2\) in \eqref{eq:gh-complexity-N}.
    We first verify the sample size \(N\) for mini-batch RR.
    Write \(D:=8dET/\alpha\), \(\ell:=\log(2+2D\bar N)\), and \(\widehat N:=2\bar N\ell\).
    Using \(\log(2D\bar N)\le\ell\) and \(\log\ell\le\ell\), we obtain
    \[
        \log(D\widehat N)=\log(2D\bar N)+\log\ell\le 2\ell=\frac{\widehat N}{\bar N}.
    \]
    Since \(2\log 2>1\), we have \(\widehat N>\bar N\), and \(x/\bar N-\log(Dx)\) is increasing for \(x>\bar N\).
    Rounding \(\widehat N\) upward to a multiple of \(M\) yields
    \begin{equation}
        N=M\lceil\widehat N/M\rceil\ge\bar N\log(DN).
        \label{eq:gh-minibatch-sample-bound}
    \end{equation}
    The same argument holds for any \(\bar N,D>0\).

    Conditional on \(\mathcal H_n\) with \(\bar\theta_n\in\mathcal R_\delta\), apply Lemmas~\ref{lem:app-center-new} and~\ref{lem:app-partial-sum-new} with failure probability \(\alpha/(2T)\) each, taking \(c_1=2\sqrt 2\) and \(c_2=4\).
    Using \(H_\delta^{(1)}\le G\), \(B_n/N_n=1/M\), \(\beta_n^{(1)}=0\), \eqref{eq:gh-minibatch-sample-bound}, \(E\ge 1\), and \(\log(4dT/\alpha)\le\log(DN)\), their intersection holds with conditional probability at least \(1-\alpha/T\) and satisfies
    \begin{align*}
        \upsilon_n^2
        & \le\frac{8G^2 d\log(4dT/\alpha)}{N}\le r^2, \\
        \xi_n^2
        & \le\frac{16G^2 d S^2}{E^2 N}\Bigl(1-\frac{1}{M}\Bigr)\log(DN)\le S^2 r^2.
    \end{align*}
    With complete passes (\(\bar V_n=0\), \(a_n=\upsilon_n\), \(\bar U_n=\xi_n\)) and \(S\le 1\), we obtain
    \[
        W_n\le\frac{C}{2}S(\upsilon_n^2+\xi_n^2)\le\frac{C}{2}S(1+S^2)r^2\le CSr^2.
    \]

    For either fresh GH construction, Lemma~\ref{lem:app-fresh-martingale-new} with \(c_3=\sqrt 2\), \(\omega_n=S^2/K\), and \eqref{eq:gh-complexity-B} gives \(a_n=0\) and \(\bar U_n=\bar V_n\le Sr\) with conditional failure probability at most \(\alpha/T\).
    Using \(S\le 1\), this again yields \(W_n\le(C/2)(S+1/S)S^2 r^2\le CSr^2\).

    In all regimes, \(a_n\le r\), \(\bar U_n\le Sr\), and \(r\le 1\) imply
    \begin{align*}
        S(G+a_n)+\bar U_n
        & \le S(G+2r)\le 2S(G+1)\le\frac{\rho_\delta}{2}, \\
        \frac{W_n}{q}
        & \le\frac{4Cr^2}{\mu}\le\frac{\epsilon}{2}\le\delta\le\Delta_1+\delta.
    \end{align*}
    Lemma~\ref{lem:unified-outer-progress}, Theorem~\ref{thm:unified-convergence}, and Lemma~\ref{lem:app-stopped-union} preserve containment and \(\bar\theta_n\in\mathcal R_\delta\) on an event of probability at least \(1-\alpha\).
    On this event, \(\Delta_1\le b\) and the choice of \(T\) give
    \[
        \Delta_{T+1}\le(1-q)^T\Delta_1+\frac{CSr^2}{q}\le e^{-qT}b+\frac{\epsilon}{2}\le\epsilon.
    \]

  Substituting the prescribed choices of \(T\), \(N\), and \(B\) into the sample and transition counts in Section~\ref{subsec:explicit-gh-guarantees} yields the stated complexity orders for fixed \(M,E,K\).
\end{proof}

\begin{proof}[Proof of Corollary~\ref{cor:gh-infinite-horizon}]
    Recall \(\alpha_n=6\alpha/(\pi^2 n^2)\) satisfying \(\sum_{n=1}^\infty\alpha_n=\alpha\) and \(t^2:=\min\{1,\mu\delta/(8C)\}\).
    For mini-batch RR, applying the derivation of \eqref{eq:gh-minibatch-sample-bound} with \(\bar N_n=16G^2 d n^2/t^2\) and \(D_n=8dE/\alpha_n\) shows that \eqref{eq:gh-infinite-rr} satisfies \(N_n\ge\bar N_n\log(D_n N_n)\).
    Conditional on \(\mathcal H_n\) with \(\bar\theta_n\in\mathcal R_\delta\), applying Lemmas~\ref{lem:app-center-new} and~\ref{lem:app-partial-sum-new} at failure level \(\alpha_n/2\) each gives, with conditional probability at least \(1-\alpha_n\),
    \begin{align*}
        \upsilon_n^2
        & \le\frac{8G^2 d\log(4d/\alpha_n)}{N_n}\le\frac{t^2}{n^2}, \\
        \xi_n^2
        & \le\frac{16G^2 d S^2}{E^2 N_n}\Bigl(1-\frac{1}{M}\Bigr)\log(D_n N_n)\le\frac{S^2 t^2}{n^2}.
    \end{align*}
    Complete-pass cancellation keeps \(\bar V_n=0\), yielding \(W_n\le(C/2)S(\upsilon_n^2+\xi_n^2)\le CSt^2/n^2\).
    For either fresh GH construction under \eqref{eq:gh-infinite-fresh}, Lemma~\ref{lem:app-fresh-martingale-new} gives \(a_n=0\) and \(\bar U_n=\bar V_n\le St/n\) with conditional failure probability at most \(\alpha_n\), again yielding \(W_n\le CSt^2/n^2\).

    Denote the corresponding success event by \(\mathcal E_n\), let \(\mathcal G_0\) be the sure event, and set \(\mathcal G_n:=\bigcap_{j=1}^n\mathcal E_j\).
    Inductively, \(\bar\theta_n\in\mathcal R_\delta\) on \(\mathcal G_{n-1}\), which validates \(\Prob(\mathcal E_n^c|\mathcal H_n)\le\alpha_n\).
    On \(\mathcal G_n\), since \(t/n\le 1\),
    \begin{align*}
        S(G+a_n)+\bar U_n
        & \le S(G+2t/n)\le 2S(G+1)\le\frac{\rho_\delta}{2}, \\
        \frac{W_n}{q}
        & \le\frac{4Ct^2}{\mu n^2}\le\frac{\delta}{n^2}\le\Delta_1+\delta.
    \end{align*}
    Lemma~\ref{lem:unified-outer-progress} and Theorem~\ref{thm:unified-convergence} (with PL constant \(\mu\)) preserve containment and \(\bar\theta_n\in\mathcal R_\delta\), and Lemma~\ref{lem:app-stopped-union} gives \(\Prob(\mathcal G_T)\ge 1-\sum_{n=1}^T\alpha_n\) for every finite \(T\).
    Because the events \(\mathcal G_T\) are decreasing, continuity of probability yields
    \[
        \Prob\Bigl(\bigcap_{n=1}^\infty\mathcal E_n\Bigr)
        =\lim_{T\to\infty}\Prob(\mathcal G_T)
        \ge 1-\sum_{n=1}^\infty\alpha_n
        =1-\alpha.
    \]
    On this single event, \(\sum_{n=1}^\infty q=\infty\) and \(W_n/q\le\delta/n^2\to 0\). Corollary~\ref{cor:unified-asymptotic} gives \(\Delta_n\to 0\).
\end{proof}

\section{Generalization to Coercive $f$-Divergences}
\label{app:f-transfer}

This section proves Proposition~\ref{prop:f-divergence-extension}, which establishes sufficient conditions under which the stochastic convergence analysis applies to general coercive \(f\)-divergence regularizers.
For \(p\in\mathcal P_{\mathcal A}\), define \(D_f(p\|q_s):=\sum_{a\in\mathcal A}q_s(a)f(\frac{p(a)}{q_s(a)})\).
Throughout this section, \(\widetilde V_\lambda^\pi\), \(\widetilde V\), \(\widetilde V^\star\), \(\Delta\), \(\pi^\star\), and \(\mathcal R_\delta\) denote the corresponding quantities defined above with \(D_F\) replaced by \(D_f\).
Table~\ref{tab:f-divergence-coverage} lists representative generators covered by Proposition~\ref{prop:f-divergence-extension} alongside common divergences that remain finite at \(x=0\) and fail boundary coercivity.

\begin{table}[htbp]
    \centering
    \caption{Representative \(f\)-divergence regularizers covered by the stochastic convergence analysis.}
    \label{tab:f-divergence-coverage}
    \small
    \setlength{\tabcolsep}{5pt}
    \begin{tabular}{p{0.25\textwidth}p{0.48\textwidth}p{0.16\textwidth}}
        \toprule
        Regularizer              & Generator $f(x)$                          & Covered? \\
        \midrule
        Forward KL barrier       & $-\log x+x-1$                             & Yes      \\
        Power log barrier        & $(x^{-\zeta}-1)/\zeta+x-1$, $\zeta>0$     & Yes      \\
        Reverse $\chi^2$ barrier & $(1-x)^2/x$                               & Yes      \\
        RKL and FKL hybrid       & $x\log x-x+1+\tau(-\log x+x-1)$, $\tau>0$ & Yes      \\
        Pure reverse KL          & $x\log x-x+1$                             & No       \\
        Pearson $\chi^2$         & $(x-1)^2$                                 & No       \\
        Hellinger                & $(\sqrt x-1)^2$                           & No       \\
        \bottomrule
    \end{tabular}
\end{table}

\subsection{Superlevel Regularity with Parameter $\delta$}

For \(M>0\), define \(\ell_f(M):=\inf\{x\in(0,1/c_{\rm ref}] | f(x)\le M\}\), which is strictly positive by boundary coercivity whenever the set is nonempty.
Set
\[
    \bar D_\delta^f:=\frac{\bar r/(1-\gamma)-(\widetilde V(\theta_1)-\delta)}{\lambda c_u},
    \qquad
    \underline p_\delta^f:=c_{\rm ref}\ell_f(\bar D_\delta^f/c_{\rm ref}).
\]
The next lemma shows that \(\bar D_\delta^f\) uniformly bounds the statewise divergence, while \(\underline p_\delta^f\) gives the resulting lower bound on the action probabilities and establishes localized regularity.

\begin{lemma}
    \label{lem:f-superlevel-new}
    Every \(\theta\in\mathcal R_\delta\) satisfies \(D_f(\pi_\theta(\cdot|s)\|q_s)\le\bar D_\delta^f\) and \(\pi_\theta(a|s)\ge\underline p_\delta^f\).
    Consequently, there exist finite constants \(G_\delta^f,L_\delta^f,\rho_\delta^f>0\) and a uniform advantage bound on \(\mathcal R_\delta\).
\end{lemma}

\begin{proof}
    Fix \(\theta\in\mathcal R_\delta\).
    By the superlevel condition and bounded rewards,
    \[
        \widetilde V(\theta_1)-\delta
        \le\widetilde V(\theta)
        \le\frac{\bar r}{1-\gamma}-\lambda\E_{u,\pi_\theta}\Bigl[\sum_{t\ge 0}\gamma^t D_f(\pi_\theta(\cdot|s_t)\|q_{s_t})\Bigr].
    \]
    Since \(D_f\ge 0\) and \(d_u^{\pi_\theta}(s)\ge(1-\gamma)u(s)\ge(1-\gamma)c_u\), we also have
    \[
        \E_{u,\pi_\theta}\Bigl[\sum_{t\ge 0}\gamma^t D_f(\pi_\theta(\cdot|s_t)\|q_{s_t})\Bigr]
        =\frac{1}{1-\gamma}\sum_{s'} d_u^{\pi_\theta}(s')D_f(\pi_\theta(\cdot|s')\|q_{s'})
        \ge c_u D_f(\pi_\theta(\cdot|s)\|q_s).
    \]
    Combining the preceding two inequalities yields \(D_f(\pi_\theta(\cdot|s)\|q_s)\le\bar D_\delta^f\).
    Using \(q_s(a)\ge c_{\rm ref}\) and nonnegativity of \(f\) gives \(f(\pi_\theta(a|s)/q_s(a))\le\bar D_\delta^f/c_{\rm ref}\).
    Because \(\pi_\theta(a|s)/q_s(a)\in(0,1/c_{\rm ref}]\), the definition of \(\ell_f\) implies \(\pi_\theta(a|s)\ge c_{\rm ref}\ell_f(\bar D_\delta^f/c_{\rm ref})=\underline p_\delta^f\).

    It follows that the one-step regularized reward satisfies \(|r(s,a)-\lambda D_f(\pi_\theta(\cdot|s)\|q_s)|\le\bar r+\lambda\bar D_\delta^f\), bounding the value functions by \((\bar r+\lambda\bar D_\delta^f)/(1-\gamma)\) and the advantages by twice this value.
    Choose \(\rho_\delta^f\le(\log 2)/\sqrt 2\).
    By Lemma~\ref{lem:app-softmax-ratio}, every \(\theta'\in\mathcal B(\theta,\rho_\delta^f)\) satisfies \(\pi_{\theta'}(a|s)\ge\underline p_\delta^f/2\), placing every local ratio \(\pi_{\theta'}(a|s)/q_s(a)\) inside the compact interval \([\underline p_\delta^f/2,1/c_{\rm ref}]\).

    To bound the derivatives, fix a direction \(v\in\mathbb R^d\) and set \(p_t:=\pi_{\theta'+tv}(\cdot|s)\) and \(x_{t,a}:=p_t(a)/q_s(a)\).
    Differentiating twice gives
    \begin{align*}
        \frac{d}{dt}D_f(p_t\|q_s)
        & =\sum_a f'(x_{t,a})\frac{d}{dt}p_t(a), \\
        \frac{d^2}{dt^2}D_f(p_t\|q_s)
        & =\sum_a\Bigl[\frac{f''(x_{t,a})}{q_s(a)}\Bigl(\frac{d}{dt}p_t(a)\Bigr)^2+f'(x_{t,a})\frac{d^2}{dt^2}p_t(a)\Bigr].
    \end{align*}
    Because \(f'\) and \(f''\) are bounded on \([\underline p_\delta^f/2,1/c_{\rm ref}]\), \(q_s(a)\ge c_{\rm ref}\), and the first two softmax derivatives are uniformly bounded, there exist finite constants \(C_{\delta,1}^f,C_{\delta,2}^f\) such that
    \[
        \Bigl|\frac{d}{dt}D_f(p_t\|q_s)\Bigr|\le C_{\delta,1}^f\|v\|,
        \qquad
        \Bigl|\frac{d^2}{dt^2}D_f(p_t\|q_s)\Bigr|\le C_{\delta,2}^f\|v\|^2.
    \]
    Differentiating the Bellman representation \(\widetilde{\mathbf V}_{\theta'}=(\mathbf I-\gamma\mathbf P_{\theta'})^{-1}\widetilde{\mathbf r}_{\theta'}\) once and twice with \(\|(\mathbf I-\gamma\mathbf P_{\theta'})^{-1}\|_\infty\le(1-\gamma)^{-1}\) yields finite local constants \(G_\delta^f\) and \(L_\delta^f\) on \(\mathcal B(\theta,\rho_\delta^f)\).
\end{proof}

\subsection{Nonuniform and Superlevel PL Inequalities with Parameter $\delta$}

\begin{lemma}
    \label{lem:f-pl-new}
    For every \(\theta\in\mathbb R^d\), it holds
    \begin{equation}
        \|\nabla\widetilde V(\theta)\|^2
        \ge 2(1-\gamma)\lambda c_u\sigma_f\Bigl(\min_{s,a}\pi_\theta(a|s)\Bigr)^2
        \Bigl\|\frac{d_u^{\pi^\star}}{u}\Bigr\|_\infty^{-1}\Delta(\theta).
        \label{eq:f-nonuniform-pl-new}
    \end{equation}
    On \(\mathcal R_\delta\), this gives a uniform PL inequality with \(\mu_\delta^f:=2(1-\gamma)\lambda c_u\sigma_f(\underline p_\delta^f)^2\|d_u^{\pi^\star}/u\|_\infty^{-1}\).
\end{lemma}

\begin{proof}
    Set \(\pi=\pi_\theta\), write \(p_s:=\pi_\theta(\cdot|s)\), and define
    \[
        F_{s,f}(p):=p^\top\widetilde Q_\lambda^\pi(s,\cdot)-\lambda D_f(p\|q_s),
        \qquad
        z_{s,f}:=\operatorname{Proj}_{\mathbf 1^\perp}\nabla F_{s,f}(p_s).
    \]
    Because \(F_{s,f}\) is \(\lambda\sigma_f\)-strongly concave on \(\mathbf 1^\perp\), we have \(\max_{p\in\mathcal P_{\mathcal A}}F_{s,f}(p)-F_{s,f}(p_s)\le\|z_{s,f}\|^2/(2\lambda\sigma_f)\).
    Applying the frozen-reward performance-difference identity as in \eqref{eq:app-regularized-pd-new} with \(\pi'=\pi^\star\) and changing the occupancy measure gives
    \[
        \Delta(\theta)
        \le\frac{\|d_u^{\pi^\star}/d_u^{\pi_\theta}\|_\infty}{2\lambda\sigma_f(1-\gamma)}
        \sum_s d_u^{\pi_\theta}(s)\|z_{s,f}\|^2.
    \]

    The statewise gradient block is \(\nabla_{\theta_s}\widetilde V(\theta)=d_u^{\pi_\theta}(s)\mathbf H_s z_{s,f}/(1-\gamma)\).
    Using \(\|\mathbf H_s v\|\ge(\min_a\pi_\theta(a|s))\|v\|\) for \(v\in\mathbf 1^\perp\) together with \(d_u^{\pi_\theta}(s)\ge(1-\gamma)c_u\) yields
    \begin{align*}
        \|\nabla\widetilde V(\theta)\|^2
        & \ge\frac{(\min_{s,a}\pi_\theta(a|s))^2}{(1-\gamma)^2}\sum_s\bigl(d_u^{\pi_\theta}(s)\bigr)^2\|z_{s,f}\|^2 \\
        & \ge 2\lambda c_u\sigma_f\Bigl(\min_{s,a}\pi_\theta(a|s)\Bigr)^2\|d_u^{\pi^\star}/d_u^{\pi_\theta}\|_\infty^{-1}\Delta(\theta).
    \end{align*}
    Applying \(\|d_u^{\pi^\star}/d_u^{\pi_\theta}\|_\infty\le(1-\gamma)^{-1}\|d_u^{\pi^\star}/u\|_\infty\) proves \eqref{eq:f-nonuniform-pl-new}.
    On \(\mathcal R_\delta\), substituting \(\min_{s,a}\pi_\theta(a|s)\ge\underline p_\delta^f\) from Lemma~\ref{lem:f-superlevel-new} gives the uniform constant \(\mu_\delta^f\).
\end{proof}

\subsection{Proof of Proposition~\ref{prop:f-divergence-extension}}

\begin{proof}
    Lemmas~\ref{lem:f-superlevel-new} and~\ref{lem:f-pl-new} supply the local constants \((G_\delta^f,L_\delta^f,\rho_\delta^f,\mu_\delta^f)\) on \(\mathcal R_\delta\), transferring Lemma~\ref{lem:unified-outer-progress}, Theorem~\ref{thm:unified-convergence}, and Corollary~\ref{cor:unified-asymptotic} directly.
    It remains to verify the sampler conditions in Section~\ref{sec:sampling-instances}.

    Under \(D_f\), the direct regularizer contribution to the frozen surrogate gradient is
    \[
        -\lambda\E_{u,\pi_n}^{\gamma}\Bigl[\psi_\theta(s,a)R_n(\theta;s,a)f'\Bigl(\frac{\pi_\theta(a|s)}{\pi_{\rm ref}(a|s)}\Bigr)\Bigr].
    \]
    Define \(x_\theta(s,a):=\pi_\theta(a|s)/\pi_{\rm ref}(a|s)\).
    Whenever \(\bar\theta_n\in\mathcal R_\delta\) and \(\theta\in\mathcal B(\bar\theta_n,\rho_\delta^f)\), Lemma~\ref{lem:f-superlevel-new} and Lemma~\ref{lem:app-softmax-ratio} keep \(x_\theta(s,a)\) in a compact interval \([\underline x_\delta,\overline x_\delta]\subset(0,\infty)\).
    Set \(M_{\delta,j}^f:=\sup_{x\in[\underline x_\delta,\overline x_\delta]}|f^{(j+1)}(x)|\) for \(j\in\{0,1\}\), and define
    \[
        T_{n,f}(\theta;s,a):=-\lambda\psi_\theta(s,a)R_n(\theta;s,a)f'(x_\theta(s,a)).
    \]
    Then \(\|T_{n,f}(\theta;s,a)\|\le\lambda\sqrt 2 e^{\sqrt 2\rho_\delta^f}M_{\delta,0}^f\).
    Writing \(\bar x_n:=x_{\bar\theta_n}(s,a)\), \(R_n:=R_n(\theta;s,a)\), and \(\Delta\theta:=\theta-\bar\theta_n\), we decompose
    \[
        R_n f'(x_\theta)\psi_\theta-f'(\bar x_n)\psi_{\bar\theta_n}
        =(R_n-1)f'(x_\theta)\psi_\theta+\bigl(f'(x_\theta)-f'(\bar x_n)\bigr)\psi_\theta+f'(\bar x_n)(\psi_\theta-\psi_{\bar\theta_n}).
    \]
    Using \(|R_n-1|\le\sqrt 2 e^{\sqrt 2\rho_\delta^f}\|\Delta\theta\|\), \(|x_\theta-\bar x_n|\le\sqrt 2\|\Delta\theta\|/c_{\rm ref}\), \(\|\psi_\theta-\psi_{\bar\theta_n}\|\le\|\Delta\theta\|\), and the mean value theorem yields
    \[
        \|T_{n,f}(\theta;s,a)-T_{n,f}(\bar\theta_n;s,a)\|
        \le\lambda\Bigl(2e^{\sqrt 2\rho_\delta^f}M_{\delta,0}^f+\frac{2M_{\delta,1}^f}{c_{\rm ref}}+M_{\delta,0}^f\Bigr)\|\Delta\theta\|.
    \]

    For random reshuffling, combining these regularizer bounds with the bounded frozen advantage and Lemma~\ref{lem:app-branch-selection} gives finite constants \(H_{\delta,f}^{(1)}\) and \(L_{\delta,f}^{(1)}\) such that the stored map \(h_{n,i}^f\) satisfies
    \[
        \|h_{n,i}^f(\theta)\|\le H_{\delta,f}^{(1)},
        \qquad
        \|h_{n,i}^f(\theta)-h_{n,i}^f(\bar\theta_n)\|\le L_{\delta,f}^{(1)}\|\theta-\bar\theta_n\|,
    \]
    verifying Assumption~\ref{as:stored-sample-map}.
    Complete-pass cancellation \eqref{eq:app-pass-zero-new} holds unchanged because each stored map appears once per pass.

    For fresh sampling, let \(\zeta_{n,k}^f\) denote the centered mini-batch error and \(G_{\delta,f}^{(2)}\) a uniform per-sample norm bound.
    The same conditional Hoeffding argument gives, for every \(s\in\mathbb R\),
    \[
        \E[\exp(s\zeta_{n,k,j}^f)|\mathcal H_{n,k}]\le\exp\Bigl(\frac{s^2\bigl(G_{\delta,f}^{(2)}\bigr)^2}{2B_n}\Bigr).
    \]
    The branch-selection bounds for independent and shared estimates depend only on bounded frozen advantages and Lemmas~\ref{lem:app-softmax-ratio}--\ref{lem:app-branch-selection}, preserving the bias and displacement orders.
    Finally, since Lemma~\ref{lem:f-superlevel-new} bounds the frozen one-step reward, the proof of Lemma~\ref{lem:app-gh-new} yields bounded unbiased GH estimates for the \(f\)-regularized advantage, verifying every sampler hypothesis.
\end{proof}

\section{Experimental Details}
\label{app:experimental-details}

This appendix provides complete settings and additional numerical results examining the error terms in Theorems~\ref{thm:complete-pass-instance} and~\ref{thm:fresh-independent-estimates}.
On finite MDPs, where value functions, occupancies, and population gradients can be evaluated exactly, On finite MDPs, we evaluate the stochastic error mechanisms in Theorems~\ref{thm:complete-pass-instance} and~\ref{thm:fresh-independent-estimates} together with frozen-critic bias propagation.
We also test low-ratio mass and complete-pass cancellation on Atari games with neural-network policies.

All experiments are run on a Slurm cluster equipped with NVIDIA GeForce RTX 4090 GPUs and Intel Xeon Gold 6138 processors (2.00 GHz).
Each job is allocated one GPU, eight CPU cores, and 8 GB of host memory.

\subsection{Finite MDP Setting}

We generate finite MDPs with 12 states and four actions.
Rewards are drawn independently from \({\rm Unif}[-1,1]\), transition rows are sampled from a symmetric Dirichlet distribution with concentration \(0.5\), and initial logits are drawn from \(N(0,0.05^2)\).
Both the initial state distribution and the reference policy are uniform.
Unless stated otherwise, we set \((\gamma,\lambda)=(0.9,0.1)\) and use symmetric clipping thresholds \(\varepsilon_\ell=\varepsilon_h=0.1\).

All exact quantities are computed by dynamic programming.
As a consistency check, solving 36 additional MDPs of sizes \((8,3)\), \((16,4)\), and \((32,4)\) from multiple initializations yields a maximum objective discrepancy of \(7.3\times 10^{-12}\).
Each MDP instance is treated as one independent statistical unit, with algorithm seeds, outer iterations, mini-batches, and GH estimates nested within it.
We report 95\% confidence intervals obtained from 2000 whole-MDP bootstrap resamples.
All parameter configurations for the finite-MDP experiments are collected in Table~\ref{tab:finite-experiment-parameters}.

\begin{table}[hbt]
    \centering
    \caption{Parameter choices for the finite MDP experiments.}
    \label{tab:finite-experiment-parameters}
    \small
    \setlength{\tabcolsep}{5pt}
    \renewcommand{\arraystretch}{1.1}
    \begin{tabular}{p{0.34\textwidth}p{0.57\textwidth}}
        \toprule
        Quantity in the analysis & Parameters \\
        \midrule
        Random reshuffling partial-sum bound \(\xi_n\) and empirical-center bound \(\upsilon_n\) &
        12 MDPs; eight seeds per MDP; eight outer iterations; \(N\in\{64,256\}\); \(B\in\{16,32\}\); \(E\in\{1,2,4,8\}\); one complete pass, multiple random reshuffling passes, sampling with replacement, and fresh sampling; fixed \(S=0.08\) or fixed \(\eta=0.0025\); exact and stored GH maps for all \(E\). \\
        Predictable advantage bias and last-iterate error &
        Gradient displacement with 12 MDPs, eight seeds per MDP, \(N=256\), \(B=32\), \(E=4\), \(S=0.08\), and \(\beta\in\{0,0.01,0.02,0.04,0.08,0.16\}\); last-iterate error with 30 MDPs, 20 paired seeds, and 80 outer iterations. \\
        Branch-selection covariance for shared and independent advantage estimates &
        Four Monte Carlo seeds; 50,000 samples per fixed \((A,R)\) pair; \(\sigma=0.8\); \(\beta=0.04\); \((\varepsilon_\ell,\varepsilon_h)=(0.1,0.2)\); \(A\in\{-0.2,-0.05,0.05,0.2\}\); \(R\in\{0.85,1,1.30\}\). \\
        Geometric horizon estimation error in the fresh-sampling bound and its transition cost &
        Four MDPs; four seeds per MDP; five outer iterations; \(\gamma\in\{0.8,0.9,0.95,0.98\}\); \(BK\in\{64,128,256,512,1024,2048\}\); 5,000 additional samples per \(\gamma\) for transition cost. \\
        Controlled frozen-critic error propagation from \(\varepsilon_n^V\) to the population gradient center &
        30 MDPs; 20 paired seeds; 80 outer iterations; exact, medium-error, and high-error critics; \((N,B,E,S)=(256,32,4,0.08)\); frozen critic; five perturbation levels at outer iterations 1, 20, and 60. \\
        Learned frozen-critic error propagation from independent critic samples &
        20 MDPs; 10 paired seeds; 40 outer iterations; \(N_V\in\{64,256,1024\}\); independent length-50 truncated returns; one-hot state features; ridge coefficient \(10^{-4}\); no terminal bootstrap; frozen critic; independent actor sample set; \((N,B,E,S)=(256,32,4,0.08)\). \\
        \bottomrule
    \end{tabular}
\end{table}

\subsection{Random Reshuffling Partial-Sum and Center Errors}

The quantities examined here are the empirical-center error \(\upsilon_n\) in \eqref{eq:rr-center-new} and the random reshuffling partial-sum error \(\xi_n\) in \eqref{eq:rr-partial-sum-new}.
Lemma~\ref{lem:app-center-new} gives the center concentration bound, Lemma~\ref{lem:app-partial-sum-new} gives the maximal partial-sum bound, and \eqref{eq:app-pass-zero-new} gives exact cancellation at the end of every complete pass.
The parameter choices are reported in Table~\ref{tab:finite-experiment-parameters}, the predicted and observed error scalings are summarized in Table~\ref{tab:rr-error-scalings}, and the corresponding figure is given in Section~\ref{sec:experiments}.

\begin{table}[htbp]
    \centering
    \caption{Predicted and observed random reshuffling errors and scalings.}
    \label{tab:rr-error-scalings}
    \small
    \setlength{\tabcolsep}{5pt}
    \renewcommand{\arraystretch}{1.15}
    \begin{tabular}{p{0.32\textwidth}p{0.15\textwidth}p{0.44\textwidth}}
        \toprule
        Quantity in the analysis & Prediction & Observed value \\
        \midrule
        Endpoint error after complete passes &
        \(0\) &
        One pass \(\quad 4.77\times10^{-17}\)\newline
        Multiple passes \(\quad 1.63\times10^{-16}\)\newline
        Sampling with replacement \(\quad 1.78\times10^{-2}\)\newline
        Fresh sampling \(\quad 1.70\times10^{-2}\) \\
        Partial-sum scale at fixed \(S\) &
        \(1\) &
        Fitted slope \(\quad 0.9296\,[0.9266,0.9327]\)\newline
        Individual-MDP range \(\quad [0.9218,0.9381]\) \\
        Fixed-\(S\) exponents in \((E,N)\) for exact maps &
        \((-1,-1/2)\) &
        \(E\) exponent \(\quad -0.9037\)\newline
        \(N\) exponent \(\quad -0.4498\) \\
        Fixed-\(S\) exponents in \((E,N)\) for stored GH maps &
        \((-1,-1/2)\) &
        \(E\) exponent \(\quad -0.8907\,[-0.8947,-0.8865]\)\newline
        \(N\) exponent \(\quad -0.4467\,[-0.4513,-0.4418]\) \\
        Fixed-\(\eta\) exponents in \((E,N,B)\) &
        \((0,1/2,-1)\) &
        \(E\) exponent \(\quad 0.0843\)\newline
        \(N\) exponent \(\quad 0.5378\)\newline
        \(B\) exponent \(\quad -1.0234\) \\
        Squared empirical-center error in \(N\) &
        \(-1\) &
        \(N\) exponent \(\quad -0.9676\,[-1.0335,-0.9080]\) for \(N\in\{64,256\}\) \\
        \bottomrule
    \end{tabular}
\end{table}

Complete passes reduce the centered endpoint error to machine precision (\(10^{-16}\)), confirming \eqref{eq:app-pass-zero-new}, whereas the overall nonlinear outer-iteration residual remains nonzero.
The fitted exponents match the predicted scaling in \((E,N,B)\), with the \(E^{-1}\) decay appearing specifically when the aggregate step size \(S\) is held fixed.

\subsection{Predictable Advantage Bias and Last-Iterate Error}

To examine the advantage-bias scale \(\beta_n^{(1)}\) in Assumption~\ref{as:stored-sample-map} and its effect on the last-iterate neighborhood \(\widetilde O(\beta^2/\mu_\delta)\) in Theorem~\ref{thm:complete-pass-instance}, we replace the exact advantage \(A\) with
\[
    \widehat A:=A-\beta\frac{A}{\|A\|_\infty},
\]
which satisfies \(\|\widehat A-A\|_\infty\le\beta\).
For each MDP and seed, the perturbed and exact gradient maps share the same trajectories and random draws.

At the first outer iterate, we measure the distance between the empirical centers of the perturbed and exact maps as the finite-sample analogue of \(\|m_n-\bar g_n\|\).
As shown in Table~\ref{tab:predictable-bias-difference}, this displacement grows almost proportionally with \(\beta\), with a 95\% confidence interval of \([0.10547,0.12010]\) at \(\beta=0.16\), supporting the linear bias bound in Assumption~\ref{as:stored-sample-map}.
At \(\beta=0.16\), the last-iterate optimality gap \(\Delta_{T+1}\) increases by \(0.2541\,[0.2350,0.2739]\), with the same behavior for the final 20\% iterate average.

\begin{table}[hbt]
    \centering
    \caption{Gradient-center difference under controlled advantage bias.}
    \label{tab:predictable-bias-difference}
    \small
    \setlength{\tabcolsep}{6pt}
    \begin{tabular}{c@{\qquad}ccccc}
        \toprule
        \(\beta\) & \(0.01\) & \(0.02\) & \(0.04\) & \(0.08\) & \(0.16\) \\
        \midrule
        Difference & \(0.00706\) & \(0.01411\) & \(0.02823\) & \(0.05645\) & \(0.11291\) \\
        \bottomrule
    \end{tabular}
\end{table}

\subsection{Branch-Selection Covariance under Shared and Independent Advantage Estimates}

This experiment tests the conditional-independence factorization in Assumption~\ref{as:fresh-sampling-conditions} and Lemma~\ref{lem:app-gate-new} against the shared-estimate covariance controlled in Proposition~\ref{prop:app-shared-estimate-new}.
For each fixed \((A,R)\) pair, we form advantage estimates with mean \(A+\beta\) and centered uniform noise of variance \(\sigma^2\).
The shared construction applies the same draw to both update magnitude and branch selection, whereas the independent construction uses two independent draws.

Inside the clipping interval, the branch indicator is constant and both schemes have zero covariance.
For the eight pairs outside the clipping interval, Table~\ref{tab:branch-selection-covariance} reports the mean absolute covariance alongside the signed values in Figure~\ref{fig:main-independent-estimates}.
Every signed interval for the independent scheme contains zero, confirming that independent estimates eliminate the branch-selection covariance.

\begin{table}[htbp]
    \centering
    \caption{Magnitude and branch-selection covariance outside the clipping interval.}
    \label{tab:branch-selection-covariance}
    \small
    \setlength{\tabcolsep}{8pt}
    \begin{tabular}{p{0.61\textwidth}c}
        \toprule
        Advantage estimates & Mean absolute covariance \\
        \midrule
        Shared estimate for magnitude and branch selection & \(0.3426\) \\
        Independent estimates for magnitude and branch selection & \(0.00184\) \\
        \bottomrule
    \end{tabular}
\end{table}

\subsection{Geometric Horizon Estimation Error and Transition Cost}

For equal inner step sizes, \eqref{eq:gh-main-residual} predicts that the squared gradient-estimation error of the independent GH oracle decays as \((BK)^{-1}\).
At \(\bar\theta_n\), we evaluate the squared distance between the average of \(BK\) complete gradient samples \eqref{eq:independent-estimate-sample-new} and the exact population generalized gradient.

\begin{figure}[htbp]
    \centering
    \begin{minipage}[t]{.3132\textwidth}\centering
        \includegraphics[width=\linewidth]{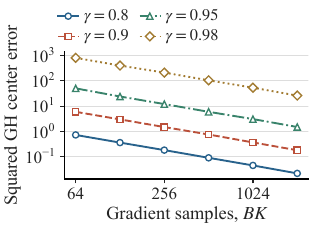}\par
    \end{minipage}\hspace{.03045\textwidth}%
    \begin{minipage}[t]{.3132\textwidth}\centering
        \includegraphics[width=\linewidth]{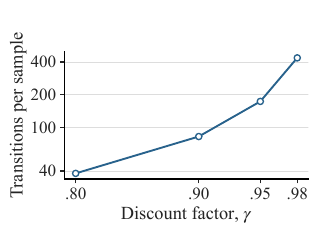}\par
    \end{minipage}
    \caption{Geometric-horizon estimation error across six sample sizes \(BK\) (left) and mean transition cost per complete gradient sample (right).}
    \label{fig:gh-scaling-0728}
\end{figure}

Table~\ref{tab:gh-error-scalings} and Figure~\ref{fig:gh-scaling-0728} (left) confirm the \((BK)^{-1}\) scaling across all four discount factors, with individual MDP exponents ranging from \(-1.027\) to \(-0.951\) across all 16 fits.
Each complete sample combines one base-pair rollout with four \(Q/V\)-rollouts for two independent advantage estimates.
Consistent with the expected-cost scaling in Appendix~\ref{app:fresh-proof}, the mean transition cost rises from \(38\) transitions at \(\gamma=0.80\) to \(436\) transitions at \(\gamma=0.98\) (Figure~\ref{fig:gh-scaling-0728}, right).

\begin{table}[htbp]
    \centering
    \caption{Predicted and observed exponents for the squared geometric horizon estimation error.}
    \label{tab:gh-error-scalings}
    \small
    \setlength{\tabcolsep}{10pt}
    \begin{tabular}{ccc}
        \toprule
        Discount factor \(\gamma\) & Prediction & Observed value \\
        \midrule
        \(0.80\) & \(-1\) & \(-1.007\) \\
        \(0.90\) & \(-1\) & \(-1.008\) \\
        \(0.95\) & \(-1\) & \(-1.007\) \\
        \(0.98\) & \(-1\) & \(-0.985\) \\
        \bottomrule
    \end{tabular}
\end{table}

\subsection{Frozen-Critic Error Propagation to the Population Gradient Center}
\label{app:critic-experiments}

By the frozen-critic discussion in Appendix~\ref{app:rr-proof}, a critic \(\check V_n=V_n+e_n\) with \(\|e_n\|_\infty\le\varepsilon_n^V\) induces an advantage-bias scale \(\beta_n^{(1)}=(1+\gamma)\varepsilon_n^V\) in Assumption~\ref{as:stored-sample-map}, entering the population-center term of \(W_n^{(1)}\) in Theorem~\ref{thm:complete-pass-instance}.
In both experiments below, the critic and all stored one-step TD advantages are fixed before constructing the actor sample set.

For a frozen critic \(\check V_n=V_n+e_n\), define the exact conditional TD bias
\[
    \beta_n^{\rm TD}:=\max_{s,a}\bigl|\gamma\E[e_n(s')|s,a]-e_n(s)\bigr|,
\]
and let \(m_n^{\rm TD}\) denote the resulting population generalized-gradient center.
We compare \(\beta_n^{\rm TD}\) against \((1+\gamma)\varepsilon_n^V\) and measure the center displacement \(\|m_n^{\rm TD}-\bar g_n\|_2\).

\paragraph{Controlled critic errors.}
At the selected outer iterates, we choose the critic-error direction to maximize \(\|m_n^{\rm TD}-\bar g_n\|_2\) over the \(2^{12}\) statewise sign vectors.
The medium- and high-error levels target initial relative center displacements of \(0.10\) and \(0.20\) under a fixed sup-norm bound, isolating the chain from \(\varepsilon_n^V\) through \(\beta_n^{\rm TD}\) to the population gradient center.

\paragraph{Critics estimated from independent samples.}
Each critic is fitted by ridge regression (regularization \(10^{-4}\)) of independent length-50 discounted returns on one-hot state features without terminal bootstrapping.
Each trajectory provides one equally weighted target for its starting state, with unvisited states assigned value zero.
After fitting, the critic is frozen and an independent actor sample set is drawn.

\begin{table}[htbp]
    \centering
    \caption{Mean errors for critics estimated from independent samples over 20 MDPs.}
    \label{tab:learned-critic-chain}
    \small
    \setlength{\tabcolsep}{8pt}
    \begin{tabular}{rccc}
        \toprule
        \(N_V\) & \(\varepsilon_n^V\) & \(\beta_n^{\rm TD}\) & \(\|m_n^{\rm TD}-\bar g_n\|_2\) \\
        \midrule
        \(64\) & \(1.31410\) & \(1.45062\) & \(0.24243\) \\
        \(256\) & \(0.57056\) & \(0.64072\) & \(0.11048\) \\
        \(1024\) & \(0.27862\) & \(0.31354\) & \(0.05452\) \\
        \bottomrule
    \end{tabular}
\end{table}

\begin{table}[htbp]
    \centering
    \caption{Reference and observed frozen-critic error relations.}
    \label{tab:critic-error-relations}
    \small
    \setlength{\tabcolsep}{5pt}
    \renewcommand{\arraystretch}{1.12}
    \begin{tabular}{p{0.47\textwidth}p{0.13\textwidth}p{0.31\textwidth}}
        \toprule
        Quantity in the analysis & Reference value & Observed value \\
        \midrule
        Controlled TD-bias ratio & \(\le 1\) & Maximum \(0.97954\) \\
        Controlled exponent from \(\beta_n^{\rm TD}\) to \(\|m_n^{\rm TD}-\bar g_n\|_2\) &
        \(1\) &
        \(1.00487\,[1.00053,1.00949]\) \\
        Controlled complete-pass endpoint error & \(0\) & Maximum \(1.32\times10^{-17}\) \\
        Exponent of \(\varepsilon_n^V\) in \(N_V\) &
        \(-1/2\) &
        \(-0.55933\,[-0.56275,-0.55603]\) \\
        Exponent of \(\beta_n^{\rm TD}\) in \(N_V\) &
        \(-1/2\) &
        \(-0.55237\,[-0.55596,-0.54887]\) \\
        Exponent of \(\|m_n^{\rm TD}-\bar g_n\|_2\) in \(N_V\) &
        \(-1/2\) &
        \(-0.53813\,[-0.54076,-0.53558]\) \\
        Independently estimated critic TD-bias ratio & \(\le 1\) & Maximum \(0.91312\) \\
        Independently estimated critic complete-pass endpoint error & \(0\) & Maximum \(1.56\times10^{-17}\) \\
        \bottomrule
    \end{tabular}
\end{table}

\begin{figure}[hbt]
    \centering
    \begin{minipage}[t]{.242\textwidth}\centering
        \includegraphics[width=\linewidth]{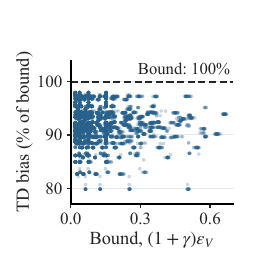}\par
    \end{minipage}\hfill
    \begin{minipage}[t]{.242\textwidth}\centering
        \includegraphics[width=\linewidth]{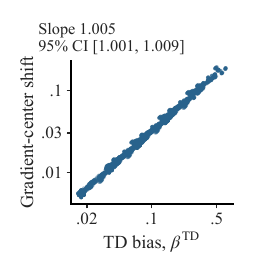}\par
    \end{minipage}\hfill
    \begin{minipage}[t]{.242\textwidth}\centering
        \includegraphics[width=\linewidth]{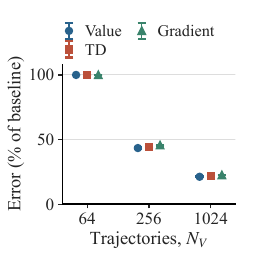}\par
    \end{minipage}\hfill
    \begin{minipage}[t]{.242\textwidth}\centering
        \includegraphics[width=\linewidth]{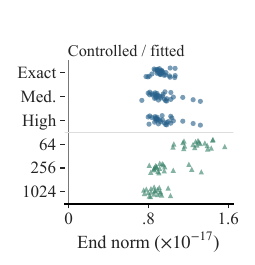}\par
    \end{minipage}
    \caption{Frozen-critic error propagation and complete-pass cancellation (left to right): observed TD bias relative to \((1+\gamma)\varepsilon_n^V\), gradient-center shift versus TD bias, mean errors for fitted critics normalized by their \(N_V=64\) values (95\% MDP-bootstrap intervals), and maximum complete-pass endpoint norms across seeds and cycles (all below \(1.6\times 10^{-17}\)).}
    \label{fig:critic-mechanisms-0728}
\end{figure}

Tables~\ref{tab:learned-critic-chain} and~\ref{tab:critic-error-relations} and Figure~\ref{fig:critic-mechanisms-0728} summarize the results.
In the controlled setting, \(\|m_n^{\rm TD}-\bar g_n\|_2\) scales linearly with \(\beta_n^{\rm TD}\), confirming the center-bias relation entering \(W_n^{(1)}\).
For independently fitted critics, all three error quantities decrease by roughly \(78\%\) as \(N_V\) increases from \(64\) to \(1024\), closely tracking the \(N_V^{-1/2}\) sampling scale, while complete-pass endpoint errors remain at machine precision (\(10^{-17}\)) under both constructions.
For finite-horizon last-iterate gaps, the 95\% confidence intervals for the pairwise contrasts across critic levels all contain zero, consistent with viewing critic error through the error budget in Theorem~\ref{thm:complete-pass-instance}.

\FloatBarrier
\subsection{Low-Ratio Mass and Complete-Pass Cancellation with Neural-Network Policies}
\label{app:atari-experiments}

To test whether reference regularization suppresses small policy-to-reference ratios and whether complete-pass cancellation \eqref{eq:app-pass-zero-new} persists under function approximation, we run convolutional actor--critic experiments on Pong, Breakout, and BeamRider.
This neural-network setting lies outside our tabular convergence theorem and serves as a practical check of these two mechanisms.
Within each game, five seeds form the independent units, and raw returns are compared only within the same game.

\paragraph{Reference policy and regularizers.}
For each game and seed, a shared PPO reference policy is trained for \(1{,}000{,}448\) environment decisions and frozen as \(\theta_{\rm ref}\).
We obtain a full-support reference by mixing with the uniform distribution:
\[
    q_s(a):=(1-\varepsilon_{\rm ref})\pi_{\theta_{\rm ref}}(a|s)+\frac{\varepsilon_{\rm ref}}{|\mathcal A|},
    \qquad \varepsilon_{\rm ref}:=0.02.
\]
All continuations for the same game and seed share this frozen reference and a fixed set of \(10{,}000\) reference states.

We compare reverse KL against the four coercive regularizers in Table~\ref{tab:f-divergence-coverage} (\(\zeta=1/2\) for the power barrier and \(\tau=1/2\) for the hybrid regularizer), each rescaled to satisfy \(f(1)=f'(1)=0\) and \(f''(1)=1\).
The rollout reward is
\[
    r_t^{\lambda,f}:=\operatorname{clip}(r_t^{\rm raw},-1,1)-\lambda D_f(\pi_{\rm old}(\cdot|s_t)\|q_{s_t}),
\]
and the actor update combines the PPO-Clip surrogate with the direct penalty \(\lambda D_f(\pi_\theta(\cdot|s_t)\|q_{s_t})\), matching Proposition~\ref{prop:f-divergence-extension}.

\paragraph{Penalty scale.}
Penalty weights are chosen prior to continuation without using return measurements.
After one preliminary PPO update from the common initialization to \(\theta_{\rm pre}\), we evaluate the unregularized actor gradient \(g_{\rm PPO}\) and unit penalty gradient \(g_f\) on a fixed \(1{,}024\)-transition batch, selecting the grid point closest to
\[
    \rho_f:=\frac{\lambda_f\|g_f\|_2}{\|g_{\rm PPO}\|_2}=0.1.
\]
Across all \(75\) regularized game--seed pairs, the realized ratios lie in \([0.0567,0.1817]\subset[0.05,0.20]\).
Table~\ref{tab:atari-lambda-0728} lists the resulting weights, which vary across generators because local gradient scales differ with \(f\).

\begin{table}[htbp]
    \centering
    \caption{Penalty weights across the 15 game--seed pairs.}
    \label{tab:atari-lambda-0728}
    \small
    \setlength{\tabcolsep}{8pt}
    \begin{tabular}{lccc}
        \toprule
        Regularizer & Minimum \(\lambda\) & Median \(\lambda\) & Maximum \(\lambda\) \\
        \midrule
        Reverse KL & \(1.0\times10^{-1}\) & \(3.0\times10^{-1}\) & \(3.0\) \\
        Forward KL & \(1.0\times10^{-1}\) & \(3.0\times10^{-1}\) & \(3.0\) \\
        Power \(f_{1/2}\) & \(1.0\times10^{-4}\) & \(1.0\times10^{-1}\) & \(3.0\) \\
        Hybrid \(\tau=1/2\) & \(1.0\times10^{-1}\) & \(3.0\times10^{-1}\) & \(3.0\) \\
        Reverse \(\chi^2\) & \(3.0\times10^{-10}\) & \(3.0\times10^{-3}\) & \(3.0\) \\
        \bottomrule
    \end{tabular}
\end{table}

\paragraph{Setting with neural-network policies.}
Table~\ref{tab:atari-protocol} summarizes the environment, network, optimization, and evaluation settings.
Within each game and seed, all methods share the frozen reference, continuation initialization, environment seeds, and mini-batch draws.

\begin{table}[htbp]
    \centering
    \caption{Parameters for the experiments with neural-network policies.}
    \label{tab:atari-protocol}
    \small
    \setlength{\tabcolsep}{5pt}
    \renewcommand{\arraystretch}{1.12}
    \begin{tabular}{p{0.25\textwidth}p{0.66\textwidth}}
        \toprule
        Quantity & Parameters \\
        \midrule
        Games and seeds &
        Pong, Breakout, and BeamRider; five seeds per game; six methods; 90 runs. \\
        Environment &
        \texttt{ALE/<Game>-v5}; sticky-action probability \(0.25\); minimal action set; at most 30 reset no-ops; action repeat four; \(84\times84\) grayscale observations; four-frame stacking. \\
        Actor and critic &
        Separate Nature-style encoders; convolutional layers \((32,8,4)\), \((64,4,2)\), and \((64,3,1)\); 512-unit ReLU layer. \\
        PPO update &
        Eight environments; 128 steps; \(1{,}024\) samples; four mini-batches; four epochs; \(\gamma=0.99\); \(\lambda_{\rm GAE}=0.95\); \(\epsilon_{\rm clip}=0.1\); \(c_V=0.5\). \\
        Optimization &
        Adam; learning rate \(2.5\times10^{-4}\); \(\epsilon_{\rm Adam}=10^{-5}\); linear annealing; gradient clipping at \(0.5\). \\
        Continuation and evaluation &
        \(5{,}001{,}216\) environment decisions; evaluation every \(250{,}880\) decisions and at the final iterate; 20 stochastic episodes with shared reset seeds. \\
        Rewards and termination &
        Training rewards clipped to \([-1,1]\); raw ALE evaluation rewards; no bootstrap at genuine terminations; bootstrap at time-limit truncations. \\
        \bottomrule
    \end{tabular}
\end{table}

Given evaluation checkpoints \(0=d_0<d_1<\cdots<d_K=D\) with mean raw episodic returns \(\bar R_k\) and the frozen reference-state set \(\mathcal S_{\rm ref}\), we measure normalized return area and final low-ratio mass by
\[
    \operatorname{AUC}_{\rm raw}:=\frac{1}{D}\sum_{k=1}^K(d_k-d_{k-1})\frac{\bar R_{k-1}+\bar R_k}{2},
    \qquad
    C_\tau(\pi):=\frac{1}{|\mathcal S_{\rm ref}|}\sum_{s\in\mathcal S_{\rm ref}}\sum_a q_s(a)\mathbb I\Bigl\{\frac{\pi(a|s)}{q_s(a)}<\tau\Bigr\}.
\]
We report \(C_{10^{-2}}\) at the final iterate and rank \(\operatorname{AUC}_{\rm raw}\) within each game and seed (rank one is largest).

\paragraph{Low-ratio mass and return results.}

\begin{figure}[hbt]
    \centering
    \begin{minipage}[t]{.324\textwidth}\centering
        \includegraphics[width=\linewidth]{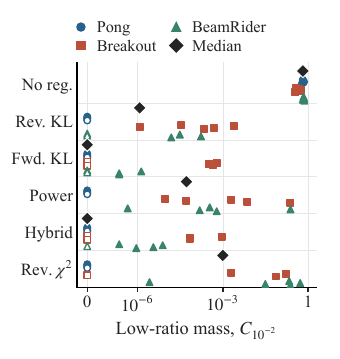}\par
    \end{minipage}\hfill
    \begin{minipage}[t]{.324\textwidth}\centering
        \includegraphics[width=\linewidth]{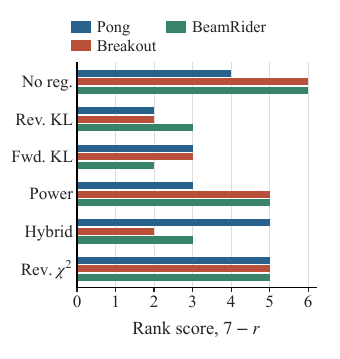}\par
    \end{minipage}\hfill
    \begin{minipage}[t]{.324\textwidth}\centering
        \includegraphics[width=\linewidth]{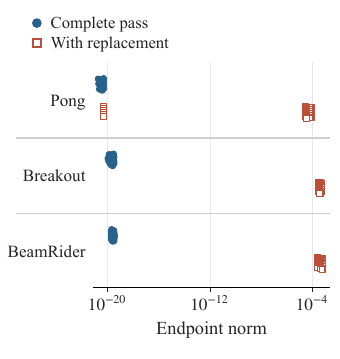}\par
    \end{minipage}
    \caption{Neural-policy results across 89 completed runs (Power uses \(f_{1/2}\), Hybrid uses \(\tau=1/2\)).
    Left: final \(C_{10^{-2}}\) (open markers denote exact zeros, black diamonds mark pooled medians).
    Center: rank scores \(7-r\) from within-game median AUC rank \(r\) (bars top to bottom: Pong, Breakout, BeamRider).
    Right: paired complete-pass (circles, top) and with-replacement (squares, bottom) endpoint norms.}
    \label{fig:atari-tradeoff-0728}
\end{figure}

Out of 90 runs, 89 completed, and every one of the 74 completed regularized comparisons attains a smaller \(C_{10^{-2}}\) than its unregularized counterpart (Tables~\ref{tab:atari-game-auc-0728} and~\ref{tab:atari-paired-0728}, Figure~\ref{fig:atari-tradeoff-0728}).
Regularization lowers the median low-ratio mass from \(0.6512\) to at most \(9.94\times 10^{-4}\).

Reverse KL also reduces \(C_{10^{-2}}\) in all 15 paired runs (median \(1.16\times 10^{-6}\)).
While regularization strongly suppresses low-ratio mass with a full-support reference, this finite-horizon comparison does not attribute the reduction solely to coercivity.
Moreover, raw-return AUC varies across games and regularizers, separating low-ratio suppression from raw-return ordering.

\begin{table}[hbt]
    \centering
    \caption{Median raw-return AUC within each game.}
    \label{tab:atari-game-auc-0728}
    \small
    \setlength{\tabcolsep}{9pt}
    \begin{tabular}{lrrr}
        \toprule
        Regularizer & Pong & Breakout & BeamRider \\
        \midrule
        No regularization & \(-20.016\) & \(13.798\) & \(623.9\) \\
        Reverse KL & \(-20.232\) & \(3.781\) & \(589.1\) \\
        Forward KL & \(-20.236\) & \(3.936\) & \(584.3\) \\
        Power \(f_{1/2}\) & \(-20.241\) & \(17.497\) & \(598.2\) \\
        Hybrid \(\tau=1/2\) & \(-20.205\) & \(3.871\) & \(588.7\) \\
        Reverse \(\chi^2\) & \(-20.039\) & \(27.037\) & \(615.3\) \\
        \bottomrule
    \end{tabular}
\end{table}

\begin{table}[hbt]
    \centering
    \caption{Paired raw-return AUC and low-ratio-mass results across the three games.}
    \label{tab:atari-paired-0728}
    \small
    \setlength{\tabcolsep}{5pt}
    \begin{tabular}{lccccc}
        \toprule
        Regularizer & Completed & AUC rank & \shortstack{Paired AUC\\improvements} & \shortstack{Paired reductions\\in \(C_{10^{-2}}\)} & Median \(C_{10^{-2}}\) \\
        \midrule
        No regularization & \(15/15\) & \(1\) & -- & -- & \(0.6512\) \\
        Reverse KL & \(15/15\) & \(5\) & \(2/15\) & \(15/15\) & \(1.16\times10^{-6}\) \\
        Forward KL & \(15/15\) & \(4\) & \(4/15\) & \(15/15\) & \(0\) \\
        Power \(f_{1/2}\) & \(15/15\) & \(3\) & \(5/15\) & \(15/15\) & \(5.18\times10^{-5}\) \\
        Hybrid \(\tau=1/2\) & \(15/15\) & \(4\) & \(3/15\) & \(15/15\) & \(0\) \\
        Reverse \(\chi^2\) & \(14/15\) & \(2\) & \(6/14\) & \(14/14\) & \(9.94\times10^{-4}\) \\
        \bottomrule
    \end{tabular}
\end{table}

\paragraph{Complete-pass cancellation.}

At the first continuation update, we evaluate all four mini-batch actor gradients (including the reference penalty) at the same outer iterate and compare one complete pass against four draws with replacement (Table~\ref{tab:atari-pass-cancellation}).
The with-replacement endpoint error exceeds \(10^{-12}\) in \(83\) of the \(89\) completed runs, while the remaining six draws happen to visit each mini-batch once and form a complete pass.
Across all runs, the median paired \(\log_{10}\) ratio of with-replacement to complete-pass endpoint norms is \(16.0\) on Pong, \(16.2\) on Breakout, and \(16.1\) on BeamRider, confirming that algebraic complete-pass cancellation persists with neural-network policies.

\begin{table}[hbt]
    \centering
    \caption{Endpoint errors in the experiments with neural-network policies.}
    \label{tab:atari-pass-cancellation}
    \small
    \setlength{\tabcolsep}{12pt}
    \begin{tabular}{lc}
        \toprule
        Sampling rule & Observed endpoint error \\
        \midrule
        One complete pass & Maximum \(3.35\times10^{-20}\) \\
        Four draws with replacement & Median \(3.03\times10^{-4}\) \\
        \bottomrule
    \end{tabular}
\end{table}

\end{document}